%% file: main.tex
\documentclass[10pt]{article}
\input{preamble}
\title{Physical Gym: Co-designing computation\\and control for physical systems}
\author{Kairui Feng$^{1,2}$\thanks{E-mail: \texttt{kelvinfkr@tongji.edu.cn}. Corresponding author.} \and Zihao Yuan$^{1}$\thanks{E-mail: \texttt{yuanzihao@sii.edu.cn}.} \and Bin He$^{2}$\thanks{E-mail: \texttt{hebin@tongji.edu.cn}.}}
\date{\vspace{-0.8em}{\normalsize $^{1}$Shanghai Innovation Institute \qquad $^{2}$Tongji University}\vspace{-1.2em}}

\newif\ifzh\zhfalse
\input{layout}
\input{en/methodstyle}
\hypersetup{pdfauthor={Kairui Feng, Zihao Yuan, Bin He},pdftitle={Physical Gym: Co-designing computation and control for physical systems}}
\begin{document}
\maketitle
\input{en/opening}
\clearpage
\input{en/related}
\input{en/method}
\input{en/platform}
\clearpage
\input{en/optics}
\clearpage
\input{en/battery}
\clearpage
\input{en/balloon}
\clearpage
\input{en/landing}
\input{en/plasma}
\input{en/frontier}
\input{en/program}

\input{matrix}
\input{en/comparison}
\input{en/replication}
\input{en/closing}
\clearpage
\setlength{\bibsep}{1pt plus 0.1pt}\setlength{\parskip}{0pt}\linespread{1.0}\small\urlstyle{same}\let\texttt\textrm
\pdfbookmark[1]{\refname}{references}
\bibliographystyle{unsrtnat}
\bibliography{refs}
\end{document}


\fancyhead[C]{\color{black!45}\small Physical Gym\quad Supplementary information}
\fancyfoot[C]{S\thepage}
\input{supplement}
\input{si_frontier}
\input{oldtests}
\input{transfer}
\input{physical_opt}
\input{battery_model}
\input{physical_batt}
\input{landing_tests}
\input{command_expiry}
\input{time_extra}
\input{astra_tests}
\input{pairs}
\input{cross}
\input{costs}

\input{industrial_extra}
\input{round4}

\setlength{\bibsep}{0pt plus 0pt}\footnotesize
\pdfbookmark[1]{\refname}{supprefs}
\bibliographystyle{unsrtnat}
\bibliography{refs}

%% file: preamble.tex
\usepackage[a4paper,margin=2.25cm]{geometry}
\usepackage{amsmath,amssymb}
\usepackage{graphicx,booktabs,array,longtable,xspace,xcolor}
\usepackage[numbers,sort&compress]{natbib}
\usepackage{placeins}
\usepackage{caption}
\usepackage[hidelinks,unicode]{hyperref}
\usepackage{fancyhdr}

\usepackage{fontspec}
\fancypagestyle{plain}{\fancyhf{}\fancyhead[C]{\color{black!45}\small 28 December 2026}\fancyfoot[C]{\thepage}}
\xspaceaddexceptions{]\,\%}

\makeatletter
\renewcommand{\paragraph}{\@startsection{paragraph}{4}{\z@}{1.3ex plus .4ex minus .2ex}{-1em}{\normalfont\normalsize\bfseries}}
\renewcommand{\section}{\@startsection{section}{1}{\z@}{-2.4ex plus -.6ex minus -.2ex}{1.3ex plus .2ex}{\normalfont\large\bfseries}}
\makeatother
\graphicspath{{figures/}}

%% file: layout.tex
\newcommand{\engdisplay}{\ifzh\linespread{1}\fontspec{lmroman10-regular.otf}[BoldFont=lmroman10-bold.otf,ItalicFont=lmroman10-italic.otf,BoldItalicFont=lmroman10-bolditalic.otf]\fi\zhfalse}

\newcommand{\C}{\,^{\circ}\mathrm{C}}
\newcommand{\lead}[1]{\paragraph{#1}}
\newcommand{\ct}[2][]{\par\medskip\begingroup\engdisplay\captionsetup{position=above,hypcap=false,font=small}\captionof{table}{#2}#1\par\endgroup\nopagebreak}
\newcommand{\tabstyle}{\small\setlength{\tabcolsep}{4pt}\renewcommand{\arraystretch}{1.19}}
\newcommand{\art}[2]{\par\medskip
  \noindent\begin{minipage}{\linewidth}\centering\engdisplay
  \includegraphics[width=\linewidth]{#1}
  \captionsetup{font=small,skip=4pt,hypcap=false}\captionof{figure}{#2}\label{fig:#1}
  \end{minipage}\par\medskip}
\newcommand{\plate}[3]{\begin{figure}[tbp]\centering\engdisplay
  \pdfbookmark[2]{#1}{plate:#2}
  \includegraphics[width=\platewidth]{#2}
  \captionsetup{font=small,skip=1.8pt}\caption{#3}\label{fig:#2}
  \end{figure}}
\AddToHook{env/tabular*/begin}{\engdisplay}

\newcommand{\platewidth}{\textwidth}

%% file: en/methodstyle.tex
\definecolor{linkink}{HTML}{005E57}
\newcommand{\site}[2]{\href{https://kelvinfkr.github.io/physical_gym/en/#1}{\textcolor{linkink}{#2}}}
\newcommand{\src}[2]{\href{https://github.com/kelvinfkr/physical_gym_v1/blob/f0861193fc4614807be23a75352dafadfcbb0bfc/#1}{\textcolor{linkink}{#2}}}
\newcommand{\mfig}[3]{\par\medskip\noindent\begin{minipage}{\linewidth}\centering
\includegraphics[width=.99\linewidth]{#2.pdf}\par\smallskip
\engdisplay\raggedright\small\textbf{Figure M#1\quad}#3\par\end{minipage}\par\medskip}
\newcommand{\mtab}[2]{\par\medskip\noindent{\engdisplay\small\bfseries Table M#1\quad #2\par}\smallskip\nopagebreak}
\newcommand{\mnote}[1]{\par\nobreak\smallskip\noindent{\engdisplay\footnotesize #1\par}\medskip}
\newcommand{\gridstart}[1]{\noindent\begingroup\engdisplay\fontsize{8.6}{10.2}\selectfont\renewcommand{\arraystretch}{1.18}\setlength{\tabcolsep}{3pt}\begin{tabular}{@{}#1@{}}\toprule}
\newcommand{\gridend}{\bottomrule\end{tabular}\endgroup\par}
\newcolumntype{L}[1]{>{\raggedright\arraybackslash}p{#1}}
\newcolumntype{Q}[1]{>{\raggedleft\arraybackslash}p{#1}}
\newcommand{\pgcode}[1]{\texttt{#1}}

%% file: en/opening.tex
\begin{abstract}
Where should a controller spend its time? We developed Physical Gym, a JAX framework that separates a scoring simulator from the digital twin available to the controller. In five systems we paired operating conditions and varied observations, solver budgets and command timing. In adaptive optics, retaining two earlier measurements improved return by 2.449 points. Increasing solver iterations from 40 to 400 gained 0.074. In rocket landing, keeping feedback active and discarding corrections older than 300 ms reduced failure from 23.83\% to 11.38\%. In charging, switching from path integral control to 16-iteration predictive control reduced the mean cost of collecting four episodes from 15.92 to 0.15 points. Across 30 methods, 62 of 147 evaluated combinations met their violation limits. The results support securing time-critical feedback first, then comparing the control gains from better estimates and additional solver iterations.
\end{abstract}

\section{Introduction}
In a tokamak, a controller adjusts coil voltages to maintain the shape of the plasma. In our simulation the voltages update every 100\,$\mu$s. Delaying them by just half a millisecond leads to plasma loss in 16 of 32 simulated discharges within the next 100\,ms (Fig.~1).

\input{displays/first}

Suppose an algorithm can compute a better voltage command but takes several control periods to do so. Should the coils wait? The controller could defer the entire update until the result arrives. Alternatively, it could keep responding to magnetic measurements and use the result to correct the voltage when it becomes available. The same algorithm can yield different trajectories under these two arrangements.

We study the joint choice of \emph{what to compute, when to apply the result and what controls the plant in the meantime}. We call this computation and control co-design. The relevant comparison for an added computation is the performance of the existing controller with and without it. Neither prediction error nor execution time alone measures this gain.

We study observation history in optics, electrode risk in charging, command delivery in balloon navigation and correction age in landing. We then return to the tokamak and ask which part of the command can wait. Finally, we compare controllers and measure how planning and device identification affect return over repeated episodes.

%% file: displays/first.tex
\art{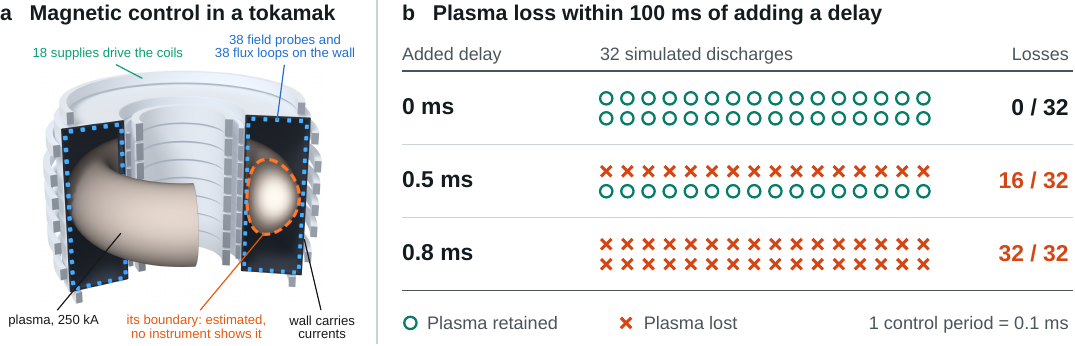}{\textbf{Half a millisecond spans five voltage updates.} The same 32 simulated discharges are tested at each delay. Symbols show counts, grouped by outcome. Figure~9n gives the full delay sweep.}

%% file: en/related.tex
\section{Dividing the work of a feedback controller}
\lead{Information that changes an action.} An action changes both the state and what the controller will observe next~\cite{barshalom1974dual}. Task-oriented identification asks which model errors matter for the decision~\cite{hjalmarsson2005,vanwaarde2020data,wagenmaker2021task,lambert2020mismatch}. A telescope can use earlier measurements to improve a wavefront forecast or spend more iterations computing a mirror shape under the same forecast. Section~4 crosses these interventions. Section~5 holds the controller fixed and changes the simulated battery cell to test how the model affects the assessment of risk.

\lead{Computations that can wait.} Real-time control studies address scheduling, communication and the overlap of inference with execution~\cite{cervin2002feedback,cervin2003timing,dulac2020challenges,black2025rtc}. We distinguish a delay on the full command from one on an additive correction. In the latter case, the controller must still decide how long a correction remains useful. We vary delivery time and expiry separately and track the actions executed by the base controller in the meantime.

\lead{Work that can move offline.} Solving a control problem before operation can yield a fixed gain, a policy network or an explicit program. Each still acts on new measurements at run time. Sections~8--10 test the constraints these feedback laws meet and the returns they add to existing controllers.

%% file: en/method.tex
\section{Paired experiments in Physical Gym}
Physical Gym provides two dynamics models for each task. The plant receives executed commands and scores the trajectory. The controller can query a twin for estimation, planning or training~\cite{physicalgym2026}. Table 1 lists the interventions and Table~\ref{tab:matrix} reports controller outcomes.

\lead{Pairing.} We pair initial conditions and external disturbances. Once the actions differ, each trajectory generates its own observations. We report imposed command delays separately from measured software execution times.

\input{displays/questions}

\lead{Outcomes.} We average paired differences in return within each task. An episode with any violation counts once. We record task failure separately. Pointwise 95\% bootstrap intervals resample matched cases and, where applicable, training seeds, conditional on the selected controllers~\cite{owen2007pigeonhole,owen2012bootstrapping}. Table~\ref{tab:matrix} applies the task limit to unrounded violation rates before ranking by mean return.

\lead{Baseline for an added computation.} When an estimator or action correction changes controller $\pi_0$ to $\pi_1$, we evaluate the gain over the same external conditions $\omega_j$,
\[
 \widehat{\Delta R}=\frac{1}{n}\sum_{j=1}^n\left[R(\pi_1;\omega_j)-R(\pi_0;\omega_j)\right].
\]
Replacing returns with violation or failure indicators yields the change in event rates. A direct policy trained from scratch provides a second baseline. Table S18 reports intervals for both comparisons.

\lead{Validation.} Following the distinction between a physical asset and its digital representation in the NIST case studies~\cite{shao2021nist}, we separate two checks. Measurements test predictions along recorded trajectories. Independent solvers test numerical implementations. Comparing unexecuted actions still requires a closed-loop model. Table~S3 lists the physical checks and unmet criteria. Sections~S1--S3 use a separate two-heater experiment to illustrate how a single record can support comparisons of sensing and actuation schedules.

%% file: displays/questions.tex
\par\smallskip\noindent\begin{minipage}{\linewidth}\engdisplay
\ct{\textbf{Paired interventions and their primary outcomes.} Each row is a separate experiment. Returns have task-specific scales.}
{\fontsize{8.5}{10.25}\selectfont\renewcommand{\arraystretch}{1.14}\setlength{\tabcolsep}{3pt}
\noindent\begin{tabular*}{\linewidth}{@{\extracolsep{\fill}}l>{\raggedright\arraybackslash}p{37mm}>{\raggedright\arraybackslash}p{46mm}>{\raggedright\arraybackslash}p{45mm}@{}}
\toprule
System & Held fixed & Intervention & Observed effect\\\midrule
Optics & 512 turbulence cases and sensor model & Extend the history or raise solver iterations from 40 to 400. & Return gains of 2.449 and 0.074 from the same starting point.\\[3pt]
Charging & 512 cells and the MPC controller & Change the cell equations and where and when potential is sampled. & Negative margins in 17 versus 41 cells, with four in common.\\[3pt]
Balloon & 256 wind fields and wind observations & Delay the rule and the planner equally by 0, 30 or 60 minutes. & The planner's advantage changes from $+2.95$ to $-2.29$.\\[3pt]
Landing & 1,024 flights, ten seeds and shared delay traces & Expire learned corrections after three ticks or hold until replaced. & Failure falls from 23.83\% to 11.38\% with expiry.\\[3pt]
Tokamak & 256 discharges, ten seeds and 100\,$\mu$s of added delay & Delay the full command or only the learned correction. & Plasma loss in 209 versus zero of 2,560 episodes.\\
\bottomrule
\end{tabular*}\par}
\end{minipage}\par\smallskip

%% file: en/platform.tex
\clearpage
\subsection{Separating the controlled plant from the model available to the controller}
A charger that could read the graphite potential inside a cell would know when to reduce the current. A practical controller must infer this point from current, terminal voltage and surface temperature. Giving a planner the exact parameters of each cell also makes the inference problem artificially easy. Physical Gym separates the state of the scoring plant, the readings delivered to the controller and the model it can query.

\mfig{1}{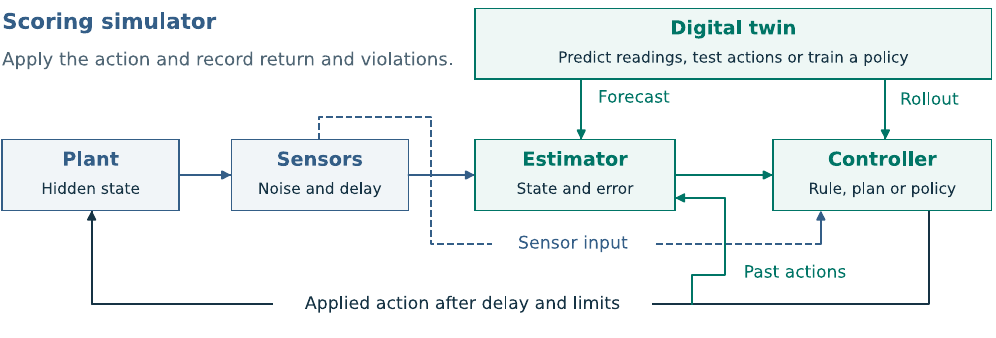}{\textbf{Information flow in a control cycle.} Blue identifies the plant and sensors, green the estimator and planner. The dashed path supplies sensors directly to a policy. The twin can test many commands. Only the applied action advances the plant.}

Let $F_\theta$ denote the plant, $x_t$ its hidden state, $\theta$ unknown device parameters, $w_t$ a disturbance and $a_t$ the applied action. Sensor $i$ samples at $\tau_i$ with observation operator $h_i$, noise $\epsilon_i$ and delay $d_i$. The records available at $t$ are
\begin{equation}
 x_{t+1}=F_\theta(x_t,a_t,w_t),\quad y_i=h_i(x_{\tau_i})+\epsilon_i,\quad
 \mathcal{Y}_t=\{(\tau_i,y_i)\mid \tau_i+d_i\le t\}.
\end{equation}
The controller estimates the state from $\mathcal{Y}_t$ and applied actions, then evaluates commands in a twin $\widehat F$ whose parameters, equations and time step can differ from those of the plant. For example, the balloon plant integrates a synthetic wind field every 180 seconds. Its twin uses forecasts and 600-second steps. The \site{api.html}{API} exposes differences through \pgcode{pg.mismatch}. Independent propagation tests how well a command selected in the twin works on the plant.

\mtab{1}{Frameworks for control experiments and the design of Physical Gym}
\gridstart{L{40mm}L{53mm}L{67mm}}
Framework & Focus & Representative experiment or interface \\\midrule
Gymnasium~\cite{towers2024gymnasium} & General reinforcement learning & Common actions, observations and episode endings\\
Brax and Jumanji~\cite{freeman2021brax,bonnet2023jumanji} & Physics or combinatorial optimization & Batched environments and policies on accelerators\\
MuJoCo Playground~\cite{zakka2025playground} & Robot locomotion and manipulation & Parallel training and transfer to hardware\\
Myriad and ControlGym~\cite{howe2022myriad,zhang2023controlgym} & Optimal and distributed control & Comparing learning and optimization on shared tasks\\
Safe-Control-Gym~\cite{yuan2022safe} & Constrained learning control & Symbolic dynamics and input or sensor disturbances\\
PC-Gym and FluidGym~\cite{bloor2024pc,becktepe2026fluidgym} & Process or flow control & Testing specified disturbances, sensors and actuators\\\midrule
\textbf{Physical Gym} & Partial observations and model error & Separate scoring plant and twin. Paired changes to estimation, planning and execution\\
\gridend
\mnote{The comparison summarizes representative experiments in the cited work. Throughput measurements in Table M2 use Physical Gym throughout.}

\lead{Model substitution.} The \pgcode{pg.learn} interface restricts the policy to the designated observations. The lower-level \pgcode{pg.make} exposes states for diagnostics. The \site{network-environments.html}{surrogate interface} keeps the sensors, reward and constraints fixed when replacing a solver in the twin. Panels i and j of the five system figures examine prediction errors. A critical test is whether a model misses events that demand action, such as a negative electrode potential crossing zero.

\clearpage
\subsection{Why implement closed-loop simulation in JAX?}
Independent cases, ensemble members and candidate actions can advance in parallel. Within a trajectory, each action affects the next sensor reading. JAX builds both computations from one physical transition function and differentiates through trajectories when the dynamics permit it~\cite{jax2018}.

\lead{Parallel cases and sequential feedback.} The \site{api.html}{environment} passes a random key, state, action and parameters to \pgcode{step}. The transformation \pgcode{vmap} applies it across cases or ensemble members. A \pgcode{lax.scan} loop carries the plant, estimator and controller states forward in time. With fixed array shapes, \pgcode{jit} compiles the loop on the device, avoiding a host transfer at every step. Plant and estimator use independent random keys.

\lead{Gradients for planning.} If a \src{physical_gym/envs/battery_fastcharge/planner.py}{charging planner} checks completion every four seconds, a small current change often leaves the stopping step unchanged. We parameterize current at 23 points along the charge axis. A segment of charge $\Delta Q$ takes $\Delta Q/I$, giving \pgcode{grad} a differentiable time objective. The scoring plant retains its own time step, limits and termination rule.

\mtab{2}{Batched throughput of the same JAX program on different processors}
\gridstart{L{25mm}Q{22mm}Q{18mm}Q{41mm}Q{23mm}Q{24mm}}
Task & Period & Mismatches & L40S (steps/s) & vs. 1 core & vs. 40 cores \\\midrule
Optics & 2 ms & 8 & 1,300,000 & $229\times$ & $6.42\times$\\
Battery & 4 s & 5 & 382,000,000 & $272\times$ & $8.85\times$\\
Balloon & 30 min & 5 & 2,210,000 & $677\times$ & $17.5\times$\\
Landing & 100 ms & 9 & 17,300,000 & $221\times$ & $6.04\times$\\
Tokamak & 100 $\mu$s & 5 & 37,400 & $440\times$ & n/a\\
\gridend
\mnote{The \site{}{benchmark} and \src{scripts/measure_speed.py}{timing code} compare one NVIDIA L40S with an Intel Xeon Gold 6530 at the fastest batch size for each device. Runs use FP32, random actions, full sensors and automatic resets. Timing excludes compilation, training and planning. Mismatches count registered differences.}

\mfig{2}{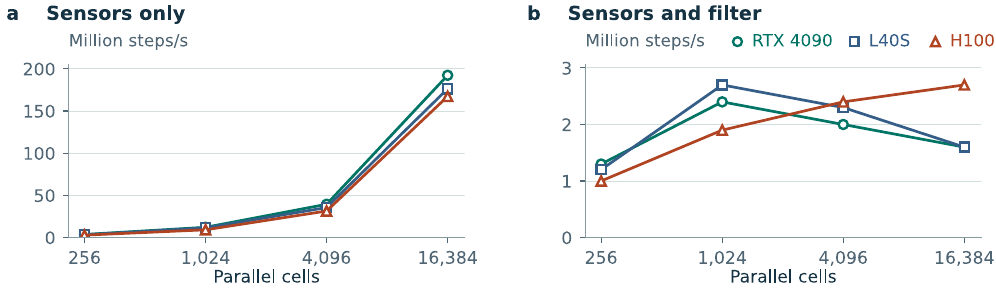}{\textbf{Batch size and battery throughput with and without filtering.} The panels use different vertical scales. The \src{docs/envs/battery_fastcharge.md}{battery benchmark} uses blocks of 1,000 steps and reports the median of five runs of at least one second each, separately from Table M2.}
On an RTX 4090, increasing the batch from 1,024 to 16,384 cells raises sensor-only throughput from 12.1 to 192.3 million steps/s. With filtering it falls from 2.4 to 1.6 million. The same filtered workload on an H100 rises from 1.9 to 2.7 million. Batch selection therefore depends on the estimator. Section 8 measures individual decision latency.

\lead{Accounting for computation.} One plant step produces a scored transition. At the same decision point, a planner running $L$ rounds of $K$ candidates over $H$ steps uses $KHL$ twin transitions with fixed batches and no early stopping. All candidates share the same measurement history. Only the applied action generates a new plant observation. We count simulated plant interactions, twin transitions and elapsed time separately. Physical trials would require a separate measurement.

\clearpage
\subsection{Assimilating readings at their sampling times}
Readings that arrive together may refer to different states. A charger receives a four-second-old terminal voltage and a current surface temperature in one update. Comparing both with the latest prediction can confound the effect of charging with model bias. Physical Gym preserves sampling and arrival times and supplies the estimator with the applied actions.

\lead{Forecast and correction.} Let $z$ collect states and parameters, $H_i$ denote a linear observation operator, and $P^-$ and $R_i$ denote forecast and measurement error covariances. A linear Kalman update~\cite{kalman1960} at the sampling time gives
\begin{equation}
 z^+=z^-+K_i(y_i-H_i z^-),\qquad K_i=P^-H_i^{\mathsf T}(H_iP^-H_i^{\mathsf T}+R_i)^{-1}.
\end{equation}
The gain $K_i$ transfers information to unobserved quantities through covariance. For a delayed record we compute the innovation at the sampling time and propagate the correction using the actions already applied. Table M3 lists estimators chosen for each set of dynamics, observations and deadlines.

\mfig{3}{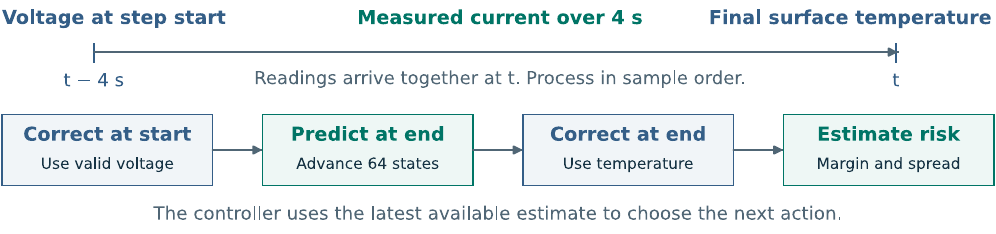}{\textbf{Assimilation during fast charging.} Terminal voltage updates the initial state. Measured current drives the next four seconds. Surface temperature corrects the final thermal state. Internal electrode potential is available for evaluation only.}

The \src{physical_gym/envs/battery_fastcharge/estimator.py}{battery estimator} maintains 64 ensemble members. It updates the initial state with voltage only for $2.70<V<3.58$ V. When enabled, the surface temperature update corrects the final thermal state and parameters. The estimated negative electrode margin and its spread inform the decision to reduce current.

\mtab{3}{Measurements, latent quantities and state reconstruction methods}
\gridstart{L{21mm}L{57mm}L{82mm}}
Task & Measurements and target & Reconstruction \\\midrule
Optics & Residual slopes to future wavefront & Remove mirror response and predict by temporal covariance\\
Battery & Current, voltage and temperature to margin & 64-member square root filter~\cite{whitaker2002ensrf} with staggered updates\\
Balloon & Local winds to winds at nearby heights & Observation-space 4D-Var~\cite{courtier1997dual} and a separate vehicle estimate\\
Landing & Inertial data to propellant and wind & 64-member ensemble Kalman filter~\cite{evensen2003enkf} with soundings and commands\\
Tokamak & Magnetics to current and boundary & Linearized observer with a one-step measurement delay\\
\gridend
\mnote{The references describe the underlying algorithms. See the \site{state-reconstruction.html}{reconstruction guide} and \src{docs/state_reconstruction.md}{estimator interface} for task implementations. Controllers can also use sensors directly.}

\lead{Estimator interface.} At reset, \pgcode{est.start} combines the prior with the first readings. At each step, \pgcode{est.advance} consumes the applied action and new records. The controller reads estimates through \pgcode{summary}. Ensemble planners can evaluate the same candidate from several sampled states. Finite-history filters discard records older than their window.

\lead{A one-step delay.} In the linearized tokamak twin of Section 8, $z_{t+1}=Az_t+Bu_t$ and the arriving signal is $y_{t+1}=Cz_t+Du_t$. For invertible $A$, eliminating the previous state gives
\begin{equation}
 y_{t+1}=CA^{-1}z_{t+1}+(D-CA^{-1}B)u_t .
\end{equation}
For current and boundary outputs the second coefficient vanishes to numerical precision. Using $CA^{-1}$ predicts the arriving signal. Using $C$ directly would include a full step of plasma motion in the innovation.

\clearpage
\subsection{From state estimation to control performance}
We first replay fixed sensor and action records. Changing hidden states and parameters while preserving all visible data should leave the estimates unchanged. Altering future readings should preserve earlier estimates. After checking both properties, we use simulation truth to measure root mean square error (RMSE) and interval coverage. Sections 4--8 test the control consequences in paired experiments.

\lead{One estimator, different effects.} Inertial readings reflect aerodynamic forces, fuel consumption and wind. Across 256 simulated landings, filtering reduces propellant error but increases wind error in both directions (Table M4). A controller that steers the nozzle using wind needs a separate test of that estimate.

\mtab{4}{State reconstruction errors and interval coverage during rocket landing}
\gridstart{L{57mm}Q{30mm}Q{27mm}Q{43mm}}
Quantity & Prior RMSE & Filter RMSE & 90\% interval coverage \\\midrule
Propellant mass (t) & 0.95 & 0.62 & 95\%\\
Log axial force & 0.135 & 0.080 & 98\%\\
Log normal force & 0.111 & 0.178 & 82\%\\
East wind (m/s) & 1.82 & 2.12 & 87\%\\
North wind (m/s) & 1.60 & 1.96 & 89\%\\
Liquid oxygen slosh along body $x$ (m) & 0.209 & 0.065 & 79\%\\
\gridend
\mnote{The \src{docs/envs/rocket_landing.md}{rocket benchmark} uses 256 simulated landings. Figure 7g reports relative error at ignition separately.}

\lead{Parameter error and coverage.} For charging, the median cell-level RMSE of the electrode margin falls from 12.6 mV with prediction alone to 6.9 mV with the latest reading and 5.5 mV with the full history (Fig.~4g). Underestimating heat capacity by 25\% reduces coverage of the nominal 90\% interval from 95\% to 38\%. Within $\pm5$ mV of the current reduction threshold, coverage falls from 96\% to 58\% (Fig.~4h). Calibration near the decision boundary matters alongside mean error.

\mtab{5}{Wind vector errors along recorded flight tracks (m/s)}
\gridstart{L{26mm}Q{22mm}Q{22mm}Q{22mm}Q{63mm}}
Lead time & Forecast & Corrected & Boosting & Corrected 90\% interval coverage \\\midrule
Now & 6.43 & 3.45 & 3.55 & 90.08\%\\
3 h & 6.43 & 4.44 & 4.43 & 90.18\%\\
6 h & 6.42 & 5.10 & 5.06 & 89.43\%\\
12 h & 6.45 & 5.81 & 5.70 & 89.09\%\\
\gridend
\mnote{The \src{docs/envs/loon_balloon/flight_data_december.json}{15 held-out flights in December 2020} provide 2,016 wind observations. The three error columns report vector RMSE. Boosted trees provide an independent data-driven baseline.}

\lead{Flight records.} Assimilation helps most at the current time. At 12 hours the corrected error remains below the original forecast but exceeds that of boosted trees. Flight records test winds on observed routes. Section 6 runs alternative altitude plans in closed loop to test station keeping.

\lead{Closed-loop comparisons.} In the \site{protocol.html}{protocol}, \pgcode{sensors} supplies delivered readings, \pgcode{belief} can add estimates and uncertainty, and \pgcode{full} supports diagnostics. After any input change, the policy drives the plant again. Figures 2, 4, 5, 7 and 9 link sensing, assimilation and surrogate errors to actions.

For example, historical measurements reduce median wavefront error from 126 to 99 nm (Fig.~2g). To measure the control benefit, the next section varies both the observation history and the solver iteration count under paired turbulence conditions.

%% file: en/optics.tex
\section{Longer observation histories improve wavefront correction}
A telescope updates its mirror every 2\,ms. Would the next correction benefit more from a longer observation history or from further solver iterations? Starlight passes through layers of moving air. A lenslet array senses the slope of the residual wavefront after reflection from a deformable mirror. The control problem is to select the next mirror shape for the atmosphere \emph{at actuation}. Two atmospheres can produce the same slope vector now. If the distortion resides in layers drifting at different speeds, the same correction cannot cancel both a few milliseconds later. In the paired construction in Fig.~2e, wavefronts with identical initial readings differ by 137\,nm after 16\,ms.
\input{displays/opticsplate}

The model propagates three layers over an 8\,m pupil. We use a telescope interaction matrix to relate mirror commands to sensor slopes~\cite{gomes2023data,jolissaint2010}. Each 2\,ms frame contains two slopes per lenslet for 68 lenslets. The estimator removes the contribution of past commands, then forecasts the incident phase. Model predictive control (MPC) uses this forecast to choose a constrained increment. A linear quadratic Gaussian controller (LQG) combines a state estimate with linear feedback~\cite{kalman1960}. The score penalises the sum of mean squared residual phase over 1,000 frames. A requested stroke beyond its limit counts even if the actuator clips it.

\subsection*{Older observations versus more solver iterations}
On 512 matched development cases, we crossed 40 and 400 solver iterations with two observation histories. The shorter history used lags $0,1,2,3,4,6,9,14$ frames. The longer one added lags 20 and 28 (40 and 56\,ms).

\input{displays/optics_tab}

From the same starting point, adding two frames gained 2.449 $[2.317,2.581]$ and adding 360 iterations gained 0.074 $[0.061,0.088]$. The history gain at 400 iterations was 2.444. Its reduction of 0.0051 is small compared with either main effect (Table~2). Median batch time for 32 complete episodes increased from 0.711\,s to 0.735\,s with extra history and to 5.487\,s with extra iterations, each relative to the short, 40-iteration condition. These batch measurements include simulation.

\lead{Sensor validation and saturation.} The geometric sensor passed 14 of 15 reference checks against HCIPy. A diffractive alternative passed nine, below the prespecified threshold of twelve (Table~S3). Clipping the readout at $\pm2$ pixels changed no score on 512 on-time cases because the sensors never reached the threshold. An imposed three-frame delay did expose saturation. The historical input is useful within the tested sensor model, leaving a separate question about its transfer to a real optical path~\cite{nousiainen2021}.

\lead{What limits performance?} Both interventions raised mean return, but they acted on different errors. Extra iterations refine an action under the current forecast. Earlier measurements change the forecast itself. In the tested range, the solver could recover little of the return lost by using a shorter history. The small difference in batch times does not establish that either configuration meets a 2\,ms hardware deadline.

\lead{Does the delay also affect what can be measured?} With three frames of added delay on the full command, the MPC run exceeded the slope range in 252,519 of 256,000 frames. Clipping the measurements fed to MPC changed its return by $-3{,}038$ $[-4{,}248,-1{,}786]$. The same intervention improved the rule's return by 7,081. In both arms scoring used the raw slopes (Table~S5). Thus the observation channel that sufficed for on-time control was itself sensitive to the execution schedule.

A separate test placed the same three-frame delay either on the full command or on a learned correction to a rule. Delaying both channels left 238 of 256 cases below the return from taking no action. With timely base feedback, none fell below that reference, although seven cases still violated a limit. This test used a single policy checkpoint (Section~S5).

%% file: displays/opticsplate.tex
\plate{Adaptive optics}{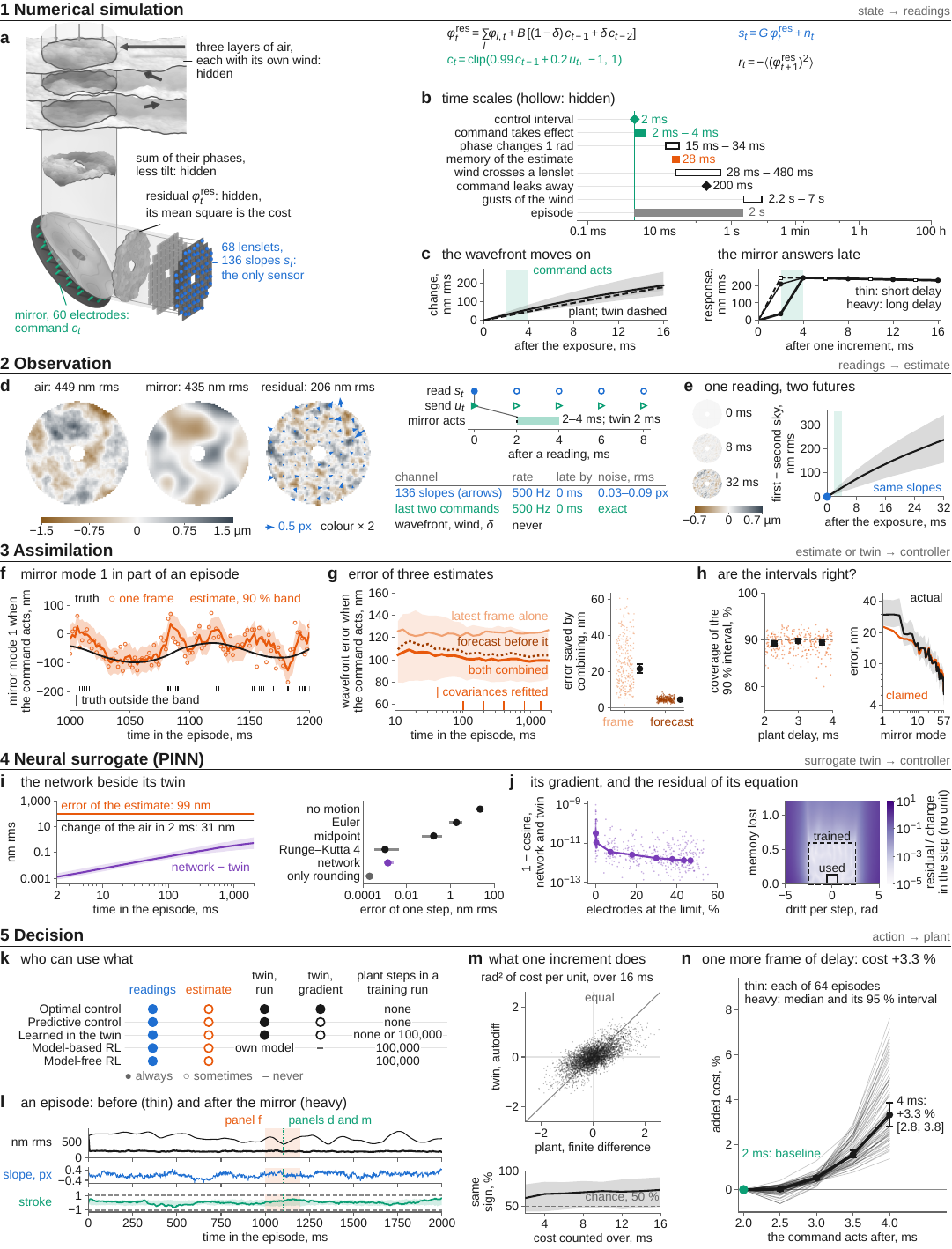}{\textbf{Predicting the wavefront when the mirror responds.} \textbf{(a)}\,Three moving layers distort light reaching the mirror and lenslets. \textbf{(b)}\,The mirror responds in 2--4\,ms. \textbf{(c)}\,The wavefront evolves while the command takes effect. \textbf{(d)}\,One exposure gives 136 slopes of the residual wavefront. \textbf{(e)}\,Identical slopes can precede wavefronts 137\,nm apart. \textbf{(f)}\,The filter tracks a mirror mode at actuation. \textbf{(g)}\,Combining the latest frame and forecast reduces error from 126 to 99\,nm. \textbf{(h)}\,Empirical coverage tests the 90\% bands. \textbf{(i)}\,One-step tests compare surrogate and integrator errors. \textbf{(j)}\,Gradient agreement and equation residuals test the surrogate. \textbf{(k)}\,Controllers differ in access to estimates and model gradients. \textbf{(l)}\,One trajectory links mirror stroke to residual error. \textbf{(m)}\,Finite differences test the predicted effect of a mirror adjustment. \textbf{(n)}\,Across 64 pairs, doubling delay to 4\,ms raises median cost by 3.3\%.}

%% file: displays/optics_tab.tex
\par\smallskip\noindent\begin{minipage}{\linewidth}\engdisplay
\ct{\textbf{Adaptive optics with longer observation histories and more solver iterations.} Mean return and paired gains on 512 development cases (RTX 4090). No violations occurred in any of the four conditions.}
{\tabstyle\footnotesize\setlength{\tabcolsep}{2pt}\noindent\begin{tabular*}{\linewidth}{@{\extracolsep{\fill}}lrrl@{}}
\toprule
History & 40 iterations & 400 iterations & Gain from extra iterations [95\% interval]\\\midrule
Short & $-366.400$ & $-366.326$ & $+0.074\ [0.061,0.088]$\\
Extended & $-363.952$ & $-363.883$ & $+0.069\ [0.056,0.083]$\\\midrule
Gain from history & $+2.449\ [2.317,2.581]$ & $+2.444\ [2.313,2.575]$ & $-0.0051\ [-0.0076,-0.0026]^{*}$\\
\bottomrule\end{tabular*}\par}
{\noindent\footnotesize $^{*}$The interaction subtracts the gain with short history from that with extended history. Gains use unrounded scores.\par}
\end{minipage}\par\medskip

%% file: en/battery.tex
\section{Cell models agree on the leading controller but flag different cells}
A charger has 22 minutes to deliver 0.88\,Ah to a nominal 1.1\,Ah cell. Its sensors report current, voltage, charge, surface temperature and time. The local graphite potential that indicates plating risk is hidden. Similar readings can correspond to margins on opposite sides of zero (Fig.~4e). We ask whether changing the electrochemical model alters which cells a fixed controller puts at risk~\cite{severson2019,attia2020}.

\input{displays/battery_fig}
\input{displays/batteryplate}
\lead{Controller rankings across cell models.} We ran seven fixed controllers on a fast single-particle model and an independently implemented porous-electrode solver (DFN)~\cite{marquis2019,dfn1993}. Both share cell calibration. After current limiting, the fast model samples potential at the separator as the step starts. DFN takes the minimum over the negative electrode at step end. All 44,032 simulated charges finished on time.

This development test excludes Rule + iCEM in Table~5. MPC ranked first by mean return in both models. Its incidence of negative margin increased from 17 to 41 of 512 cells, a difference of 4.69 percentage points $[1.95,7.42]$. Of the 54 cells flagged by either model, only four triggered in both. The fast model alone flagged 13, and DFN alone flagged 37 (Section~S6). The extended rule triggered less often in DFN (13 cells), yet spent more four-second intervals below zero in aggregate (252 versus 206). Incidence and exposure time thus give different orderings.

\lead{Plating risk during calibration and full charges.} In a separate stress test at 70\% of the assumed graphite reaction rate, 17 of 21 original calibration segments triggered the risk indicator. Low-current probes produced no such event in 35 shorter segments across five fits. All five fitted intervals covered the imposed rate. Yet on full charges across 512 cells per fit, MPC violated limits in 5.39\% of cases (138/2,560) and PPO trained in the fitted twin in 30.27\% (Section~S6).

\lead{Choosing a controller.} A negative margin is a risk indicator. These simulations do not measure deposited lithium. Under a risk limit on DFN, the extended rule gave the highest return among controllers below the development limit of 3.32\%. Its observed rate of 2.54\% has a 95\% interval of $[1.37,3.91]\%$, which spans that limit (Table~S7).

%% file: displays/battery_fig.tex
\art{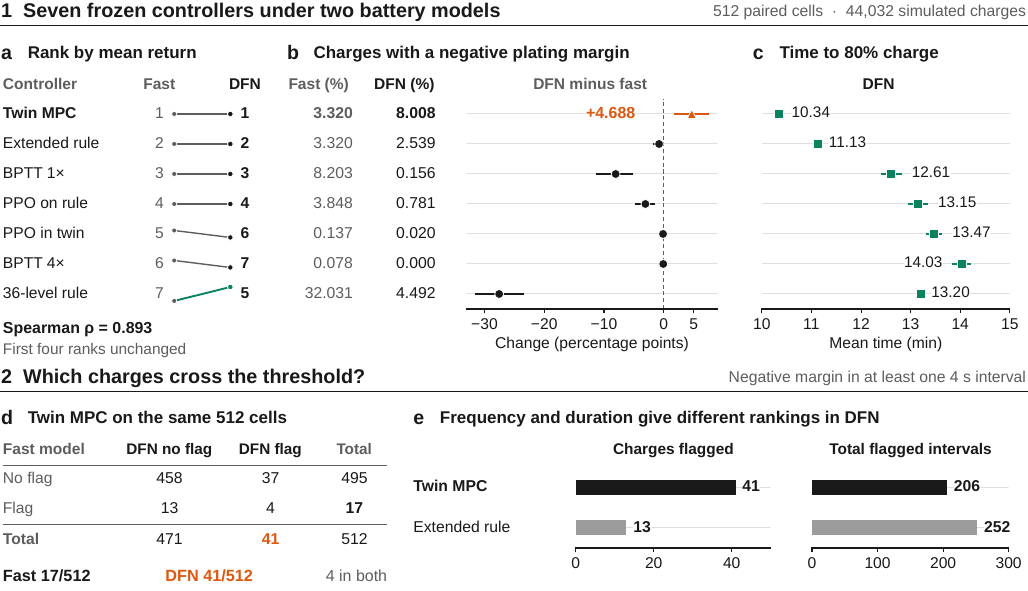}{\textbf{Charging performance under two models of the same 512 cells.} \textbf{(a)}\,The fast model and the Doyle--Fuller--Newman (DFN) model rank the same four controllers highest by mean return. \textbf{(b)}\,Differences in the rate of negative plating margins are DFN minus fast, in percentage points. \textbf{(c)}\,DFN charging times to 80\% differ by controller. \textbf{(d)}\,With MPC, only four cells cross zero in both models. \textbf{(e)}\,In DFN, fewer cells cross zero under the extended rule than under MPC, but they spend more four-second intervals below zero overall.}

%% file: displays/batteryplate.tex
\plate{Fast charging}{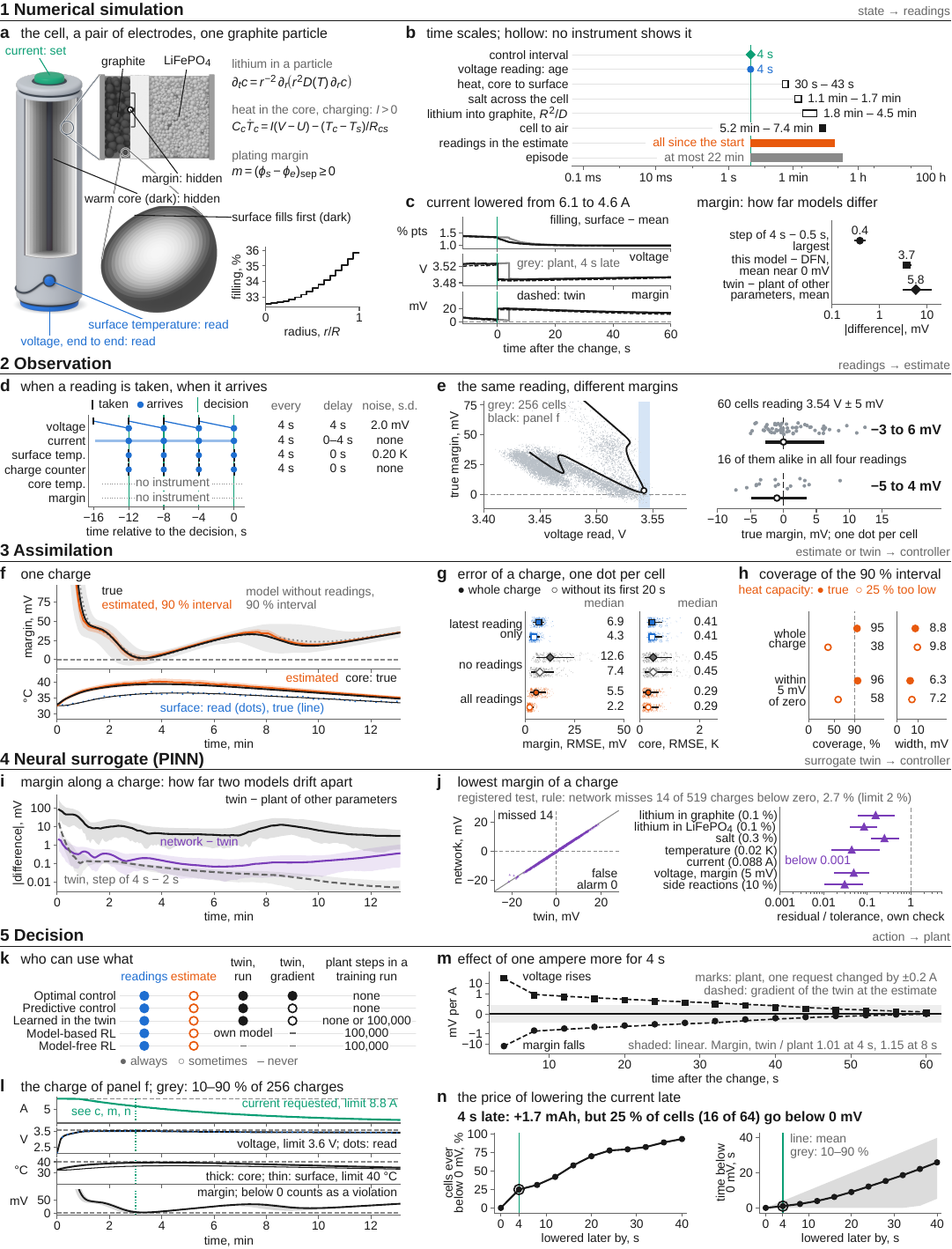}{\textbf{Inferring plating risk during fast charging.} \textbf{(a)}\,The charger measures terminal voltage and surface temperature. The graphite potential is hidden. \textbf{(b)}\,Transport and cooling span several control periods. \textbf{(c)}\,After a current reduction, voltage and plating margin recover differently. \textbf{(d)}\,Sensor delays determine which readings arrive together. \textbf{(e)}\,Similar readings can conceal margins of opposite sign. \textbf{(f)}\,One charge illustrates margin and temperature estimates. \textbf{(g)}\,Errors show the effect of omitting sensor readings. \textbf{(h)}\,Interval coverage changes with assumed heat capacity. \textbf{(i)}\,Surrogate and twin margins diverge during charging. \textbf{(j)}\,Missed events and equation residuals test the surrogate. \textbf{(k)}\,Controllers use different sensors and models. \textbf{(l)}\,One trace links current to voltage, temperature and margin. \textbf{(m)}\,Perturbing current probes the local response. \textbf{(n)}\,Delaying a current cut by 4\,s adds 1.7\,mAh but drives 16 of 64 cells below zero.}

%% file: en/balloon.tex
\section{How delivery time affects the value of altitude planning}
Balloon navigation gives the controller half an hour to act. This lets us separate time spent planning from the effect of delivering a command late. It steers by choosing an altitude where the wind carries it towards the station~\cite{bellemare2020balloon,greaves2021ble}. A local reading gives only one point on the vertical wind profile.
\input{displays/balloonplate}

The plant advances every 180\,s in synthetic winds informed by reanalysis and flight residuals~\cite{hersbach2020era5}. Its twin uses 600\,s steps in an uncertain forecast. The controller receives the wind averaged along its last half-hour of travel, pressure, position, gas temperature, charge and a forecast on 16 levels. A correction based on the preceding 24 hours of wind observations reduces the median prediction error of the stationward wind component from 4.8 to 2.9\,m/s within 10\,hPa of flight level. Beyond 30\,hPa it changes from 5.0 to 4.7\,m/s (Fig.~5g). A local measurement loses value as the proposed manoeuvre moves the vehicle away from the sampled air.

\subsection*{Fixed altitudes versus planned altitude sequences}
The rule compares trajectories at 21 fixed altitudes. MPC optimises an altitude sequence over a 24-hour horizon. The improved cross-entropy method (iCEM) concentrates sampling on promising sequences~\cite{pinneri2020icem}. Every 30 minutes the chosen pressure request changes the balance between future station occupancy and pumping effort.

To correct unequal access to wind observations, we repeated tuning and training with matched inputs and tested on 1,024 new flights. Relative to the rule, iCEM gained 2.690 $[2.004,3.372]$. The mean difference between iCEM and MPC was 0.36, with a paired interval that included zero. Compiled decisions took 21.4 and 415\,ms respectively. Even the slower call used less than 0.024\% of the 30-minute period. 

\input{displays/balloon_tab}
\lead{Flight records and simulated control.} On 2,016 held-out observations, the error in the current wind vector fell from 6.43 to 3.45\,m/s after correction. In 20 held-out flights with recorded commands, the six-hour pressure error was 4.8\,hPa versus 12.8\,hPa for persistence (Table~S3). These records test prediction along the route taken. The gain from planning is a closed-loop simulation result.

\lead{Imposed delay.} We replayed the first 256 of the 1,024 flights with equal delays on both controllers. The MPC advantage fell from $+2.95$ with timely delivery to $+0.53$ at 30 minutes and $-2.29$ at 60 minutes (Table~3). A 30-minute delay cost MPC 5.16 and the rule 2.74 in the same replay. The paired difference in losses was 2.42 $[0.34,4.51]$. Thus the advantage of planning had already diminished at 30 minutes, although neither controller was clearly ahead at that delay. We used seed 101, initialised the queue with a target pressure of approximately 84.7\,hPa and held tuning fixed. Intervals use 10,000 paired resamples of the 256 cases. All differences use the same replay because MPC trajectories can change with simulation batch size.

\subsection*{Plant interactions and model simulations}
On the 1,024 flights with matched wind inputs, the model-based learning baselines MBPO, DreamerV3 and TD-MPC2~\cite{janner2019mbpo,hafner2023dreamer,hansen2023tdmpc2} returned 19.00, 20.85 and 22.19, below the rule's 33.44. For iCEM the recorded cost was 1.43 million plant steps and $1.38\times10^{12}$ twin steps. The planner can spend a large amount of work on a few decisions yet occupy little of the physical interval. Eliminating that work and shortening the delay represent different objectives.

%% file: displays/balloonplate.tex
\plate{Station keeping}{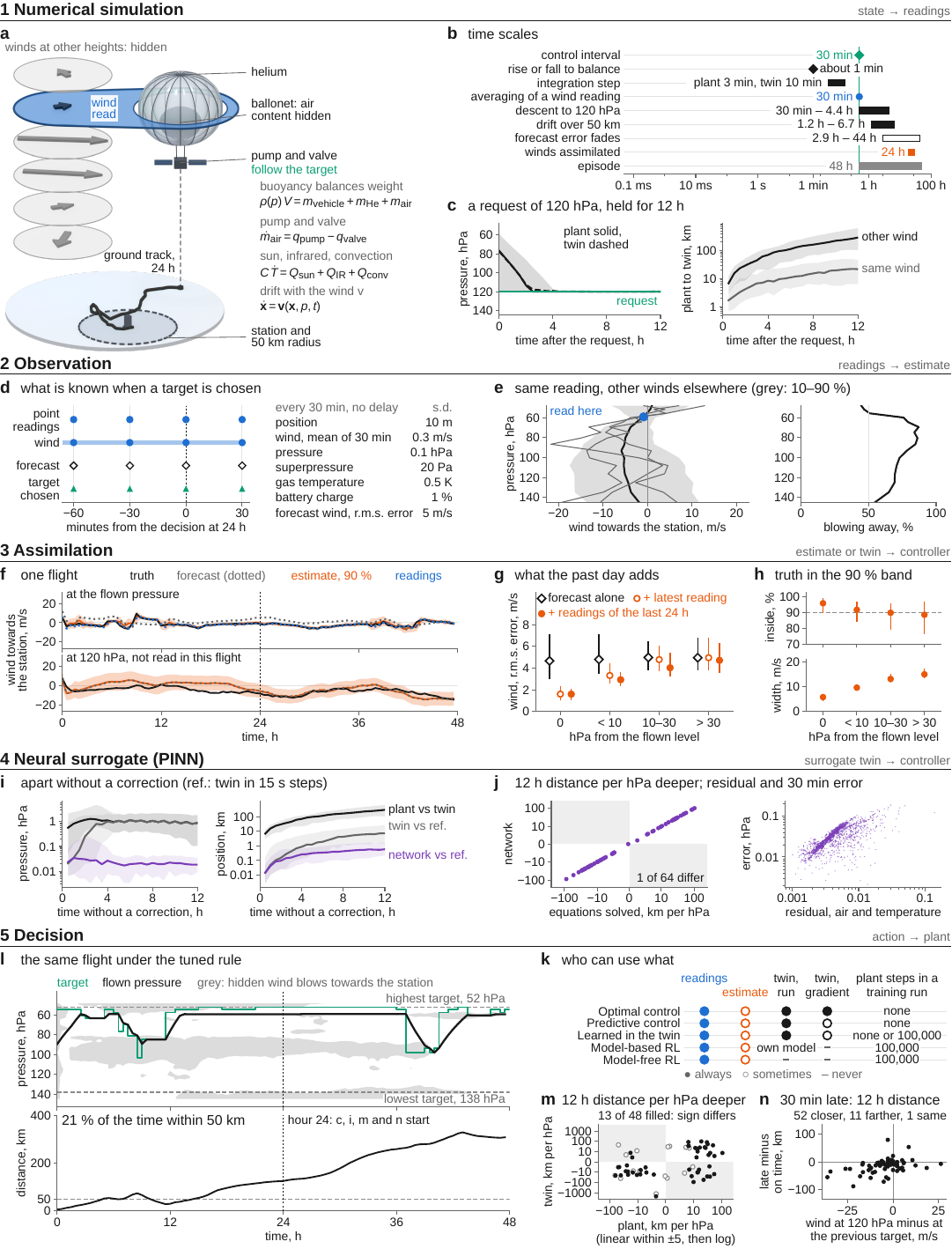}{\textbf{Choosing an altitude from local wind measurements.} \textbf{(a)}\,A balloon changes altitude to exploit winds. \textbf{(b)}\,Pressure targets update every 30\,min. \textbf{(c)}\,Wind errors shift the trajectory at a fixed target pressure. \textbf{(d)}\,Inputs include half-hour mean wind and a forecast. \textbf{(e)}\,One reading admits different wind profiles. \textbf{(f)}\,The estimate tracks wind on and off the flight path. \textbf{(g)}\,Within 10\,hPa of flight level, a day of readings reduces median error in wind towards the station from 4.8 to 2.9\,m/s. \textbf{(h)}\,Interval width grows with pressure separation. \textbf{(i)}\,Pressure and position errors accumulate without correction. \textbf{(j)}\,Sensitivity and residual tests assess the surrogate. \textbf{(k)}\,Controllers differ in access to estimates and forecasts. \textbf{(l)}\,Pressure choices determine time near the station. \textbf{(m)}\,Plant and twin can disagree on whether descent helps. \textbf{(n)}\,Delaying descent by 30\,min brings 52 of 64 flights closer after 12\,h.}

%% file: displays/balloon_tab.tex
\par\smallskip\noindent\begin{minipage}{\linewidth}\engdisplay
\ct{\textbf{Balloon station keeping under delayed commands.} We replayed the first 256 of 1,024 simulated flights with equal access to wind observations, using one planning seed. Mean returns compare the rule and MPC under identical imposed delays, independent of measured decision time.}
{\tabstyle\noindent\begin{tabular*}{\linewidth}{@{\extracolsep{\fill}}lrrr@{}}
\toprule
Added command delay & Rule & MPC & MPC minus rule [95\% interval]\\\midrule
None & 32.722 & 35.673 & $+2.95\ [1.46,4.48]$\\
30 minutes & 29.982 & 30.511 & $+0.53\ [-1.01,2.05]$\\
60 minutes & 28.037 & 25.744 & $-2.29\ [-3.79,-0.78]$\\
\bottomrule\end{tabular*}\par}
\end{minipage}\par\medskip

%% file: en/landing.tex
\section{How long should a landing correction remain active?}
We delayed the entire balloon command. If a base controller can still respond on time, should it use a late correction? During landing the vehicle may already have slowed before a correction reaches the engine. In simulated landing the flight controller receives feedback every 100\,ms (one tick). The base controller retains ignition authority and limits the nozzle command. A policy trained by proximal policy optimisation (PPO) supplies a bounded correction every three ticks~\cite{schulman2017ppo,johannink2018residual,gaudet2020}. Timely corrections improved return by 2.805 $[2.541,3.074]$ relative to the same limited rule. We vary the maximum age of a correction, measured from its generation (Sections S9--S10).

\input{displays/landing_fig}
\input{displays/landingplate}
\lead{Correction age and landing failure.} Across 1,024 flights and ten seeds with correlated delays, holding the newest delivered correction until replacement raised failure from 18.36\% for the limited rule to 23.83\% (2,440/10,240). Expiring it after three ticks cut failure to 11.38\% (1,165/10,240) and violations from 31.77\% to 17.67\%. The reduction in failure relative to no expiry was 12.45 percentage points $[10.03,14.90]$. Extending the window to seven ticks in flagged states increased the fraction of decisions accepting corrections from 56.16\% to 78.50\%, with no clear change in failure. A command's timestamp alone captured most of the observed benefit.

\lead{Update frequency and landing failure.} In landing without expiry, a five-tick delivery delay raised failure by 1.46 percentage points when the network updated every tick, and by 69.89 points when it updated every ten ticks. The paired difference of these changes was 68.43 points $[63.24,72.97]$. Figure~S4 separates two delay locations. At five ticks, delaying the whole command caused 30.94\% failure versus 10.09\% for the correction alone. At ten ticks the order reversed (85.11\% versus 94.90\%).

\lead{Fallback risk in fast charging.} The base charging rule alone violated limits in 34.18\% of episodes. The rule and all three correction policies exceeded the 3.52\% benchmark limit. With a fixed ten-tick delay, a five-tick validity window discarded every correction and raised violations from 16.48\% to 34.18\%. Expiry therefore has two effects. It removes an old instruction and assigns the decision to another controller. Its quality determines the cost of waiting.

%% file: displays/landing_fig.tex
\art{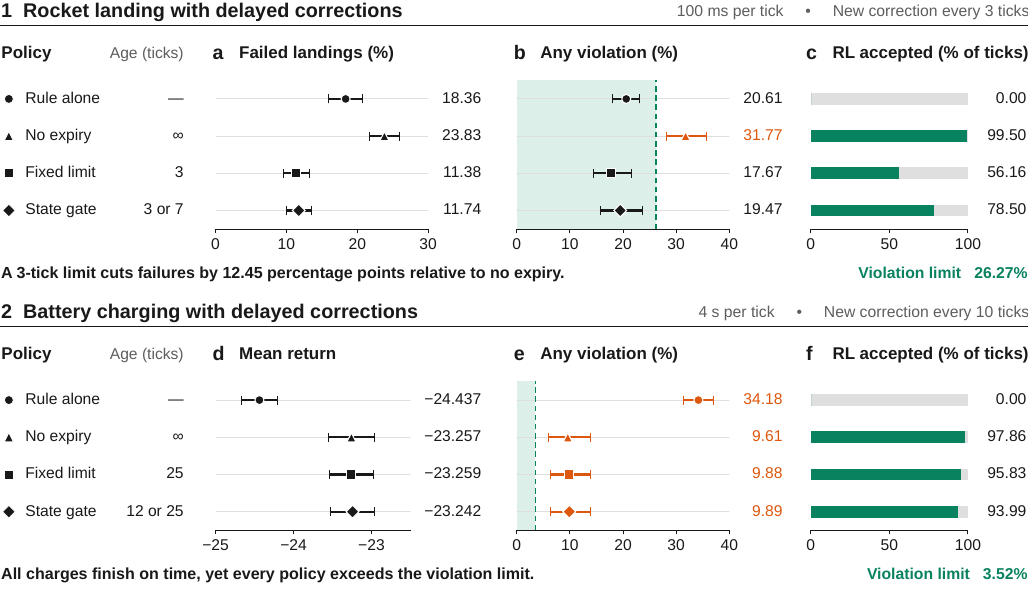}{\textbf{When should delayed corrections expire during landing and charging?} \textbf{(a)}\,Rejecting corrections older than three ticks cuts landing failures from 23.83\% to 11.38\%. \textbf{(b)}\,Violations include events before touchdown. \textbf{(c)}\,This limit admits corrections on 56.16\% of ticks. \textbf{(d)}\,Mean charging return changes little across the three correction policies. \textbf{(e)}\,All charging policies exceed the 3.52\% limit. \textbf{(f)}\,Accepted corrections occupy over 93\% of charging ticks when enabled. Policies share delay traces within each task. The charger falls back to the base rule.}

%% file: displays/landingplate.tex
\plate{Landing}{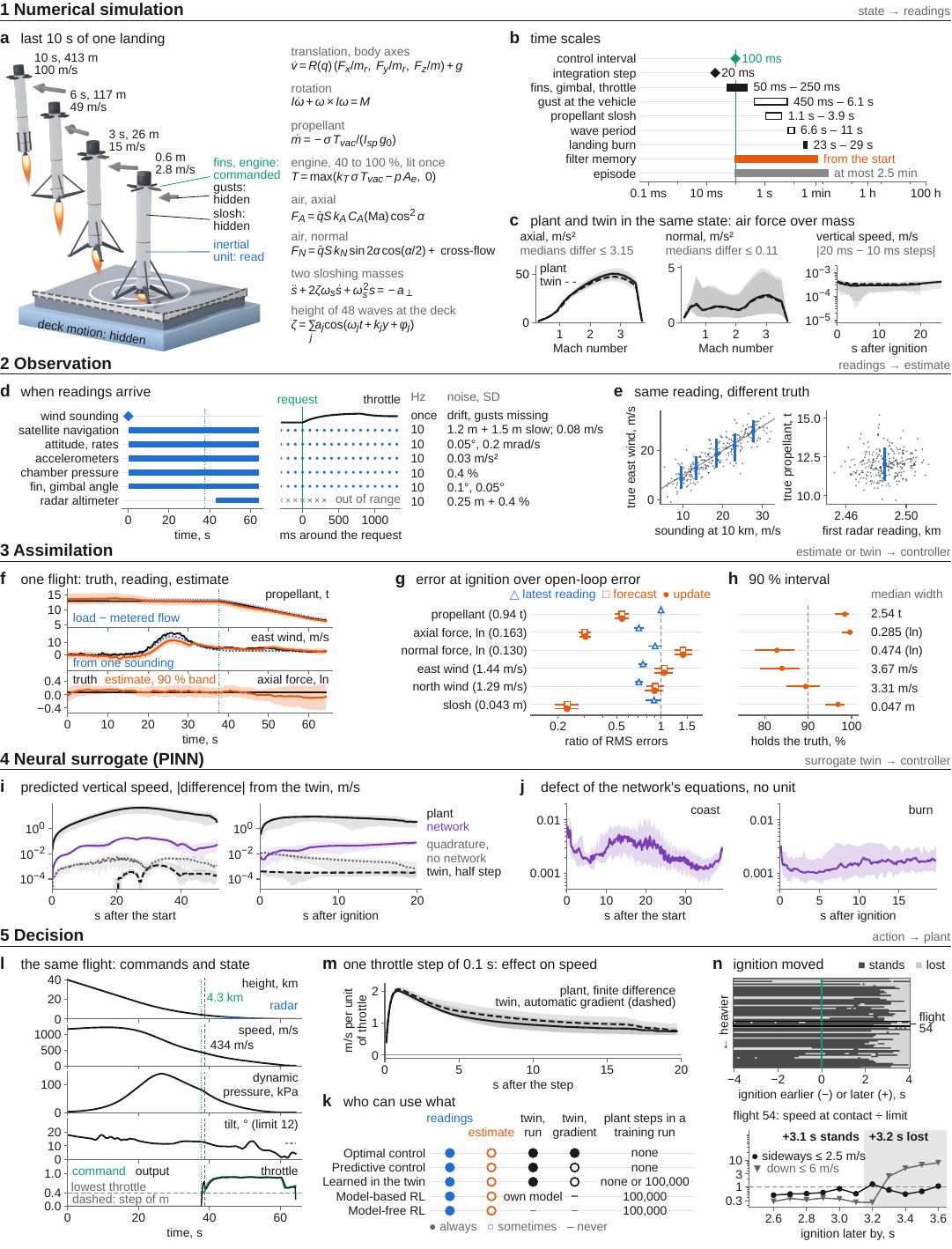}{\textbf{How ignition timing affects rocket landing.} \textbf{(a)}\,Thrust and fins steer the vehicle towards the deck. \textbf{(b)}\,Actuator response spans several 100\,ms decisions. \textbf{(c)}\,Plant and twin predict different aerodynamic loads. \textbf{(d)}\,Navigation, pressure and thrust arrive at different rates. \textbf{(e)}\,Similar observations admit different propellant loads. \textbf{(f)}\,One descent shows mass and wind estimates. \textbf{(g)}\,The filter reduces errors at ignition. \textbf{(h)}\,Actual coverage and width test 90\% intervals. \textbf{(i)}\,Velocity errors accumulate without correction. \textbf{(j)}\,Equation residuals diagnose the surrogate. \textbf{(k)}\,Controllers differ in access to simulation and gradients. \textbf{(l)}\,One flight links throttle to speed, tilt and altitude. \textbf{(m)}\,A throttle change tests the predicted speed response. \textbf{(n)}\,In a test of 64 flights, flight 54 lands upright with a 3.1\,s ignition delay but exceeds the lateral speed limit at 3.2\,s.}

%% file: en/plasma.tex
\FloatBarrier
\section{Should a tokamak wait for a voltage correction?}
Figure~1 delayed the full voltage command. We now separate a linear feedback law that updates every tick from a learned correction. The simulator couples a free-boundary plasma equilibrium to the wall and coil circuits~\cite{jeon2015,degrave2022}. Feedback must maintain the boundary at 24 target points. The controller receives magnetic measurements one tick late. Aligning the observation operator with the time of the measurement ($S=CA^{-1}$ for state transition $A$ and output map $C$) and refitting the gains improved LQG return by 36.34 $[35.24,37.45]$ on the original 256 discharges. Retraining a recurrent PPO correction added 1.71 $[1.14,2.29]$ to this stronger controller.

\input{displays/plasma_fig}
\input{displays/plasmaplate}
\lead{Which signal can wait?} Figure~1 counted losses within 100\,ms in 32 discharges. A separate comparison uses complete episodes for 256 cases and ten seeds (Fig.~S4). In addition to the sensor lag, we imposed one tick of actuation delay (100\,$\mu$s). Delaying the full voltage command led to violations in all 2,560 episodes and plasma loss in 209. With the delay confined to the correction, LQG used the latest available measurements each tick. Neither event occurred in this sample.

\lead{Computing the correction offline.} We fitted each recurrent PPO teacher's corrections as a linear function of the 112-dimensional controller state and folded the fit into the LQG gain to form a student. On 256 newly drawn instances, mean return exceeded the refitted LQG by 1.839 $[1.214,2.482]$, with no observed violations. The student used 100,000 demonstration steps per teacher in addition to 99,840 training steps.

\lead{Can linear feedback meet every deadline?} On an RTX 4090, the resident student's 99th percentile was 86.016\,$\mu$s within a 100\,$\mu$s period. The first interval took 885.76\,$\mu$s. The first interval also missed the deadline in a separate 100,000-interval test. Synchronous host calls missed every deadline in the main test. Integration and communication remain to be timed on the target system.

\lead{Independent checks.} In solver comparisons against FreeGSNKE, 60 of 61 and 85 of 92 checks passed on two equilibrium sets. Neither met the full criterion (Table~S3). The lower single-null configuration also tests explicit protection. A one-step current guard reduced observed violations from 256 to zero in 256 original discharges. One of 256 new discharges violated the limit with the guard active. Keeping feedback timely still leaves the question of whether the law itself meets the operating constraints.

%% file: displays/plasma_fig.tex
\art{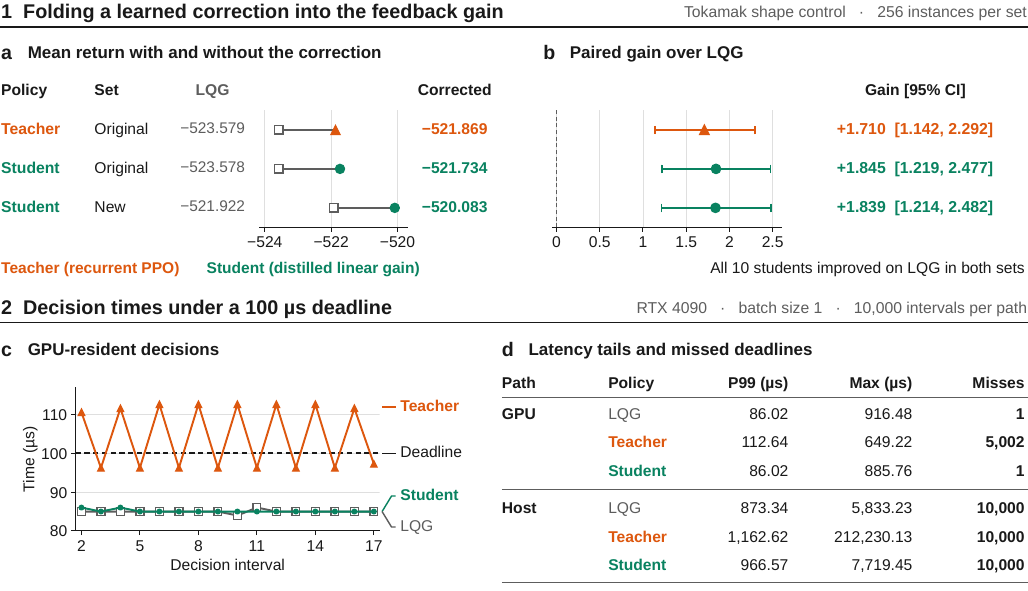}{\textbf{Replacing a neural correction with a linear feedback gain in the tokamak.} \textbf{(a)}\,Mean return compares recurrent PPO (teacher) and a fitted gain (student) with linear quadratic Gaussian (LQG) feedback. \textbf{(b)}\,Paired gains use ten seeds and 256 discharges per set. \textbf{(c)}\,The teacher updates every other tick, so its decision times alternate. \textbf{(d)}\,The 99th percentile, maximum and number of missed 100\,$\mu$s deadlines include the first of 10,000 intervals per path on an RTX 4090.}

%% file: displays/plasmaplate.tex
\plate{Plasma shape}{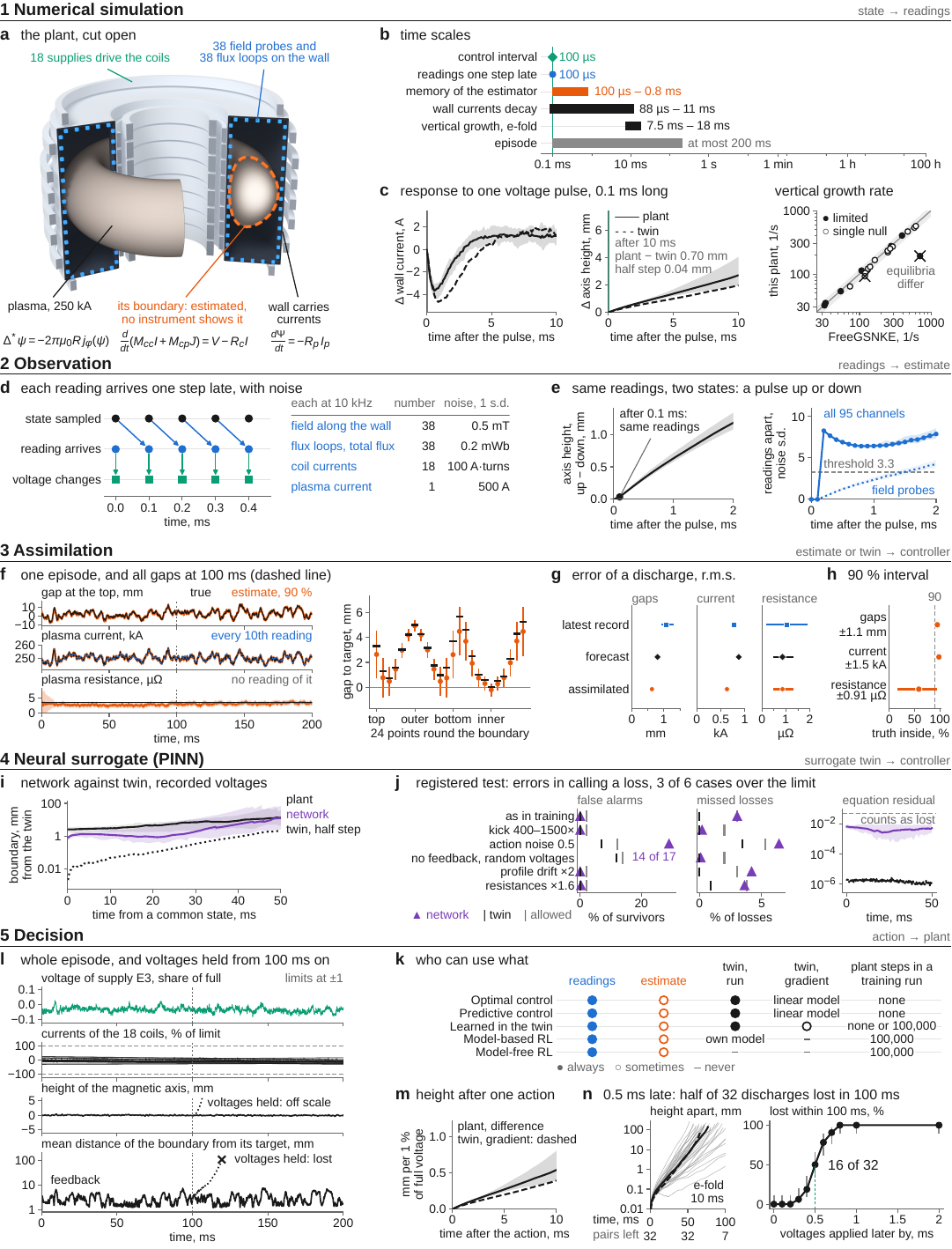}{\textbf{Controlling the plasma boundary from delayed magnetic signals.} \textbf{(a)}\,Coils drive the plasma and induce wall currents. \textbf{(b)}\,Measurements lag one 100\,$\mu$s period. \textbf{(c)}\,A voltage pulse tests wall current and vertical motion. \textbf{(d)}\,The controller receives 95 channels. \textbf{(e)}\,Opposite pulses initially yield identical readings. \textbf{(f)}\,A discharge shows estimated currents, resistance and boundary gaps. \textbf{(g)}\,Assimilation changes the errors of these three estimates. \textbf{(h)}\,Coverage measures how often the 90\% intervals contain the true values. \textbf{(i)}\,Boundary errors grow under replayed voltages. \textbf{(j)}\,Plasma loss predictions yield false alarms and missed losses. \textbf{(k)}\,Controller classes use different model information. \textbf{(l)}\,Holding voltages fixed interrupts feedback. \textbf{(m)}\,Voltage sensitivity compares the twin gradient with plant perturbations. \textbf{(n)}\,Delaying voltages by 0.5\,ms causes 16 losses in 32 discharges over the next 100\,ms.}

%% file: en/frontier.tex
\clearpage
\section{Trading off charging return and violations during training}
When charging corrections expired in Section~7, the fallback rule frequently violated the limit. Timing alone cannot repair a weak control law. We therefore ask whether training can reduce violations while preserving charging progress. We hold the cell model fixed, vary a training penalty and score all policies under the same objective. A setting belongs to the empirical Pareto frontier if no tested alternative offers at least its return and at most its violation rate, with one strict improvement.

\input{displays/frontier_fig}
\lead{Choosing a penalty under a risk limit.} We trained an actor by backpropagation through time (BPTT) in a learned world model, adapting the approach of SuperMimic~\cite{liao2026supermimic}. Each multiplier used ten seeds with 100,000 plant steps per seed. On both development and original evaluation sets the nondominated multipliers were $1,2,3,4,8$. Under the 3.32\% development limit, the highest-return eligible setting doubled the penalty. On replay of the original evaluation set this reduced violations from 903 to 127 in 10,240 charges, at a mean return cost of 0.635 $[0.474,0.813]$.

An eightfold penalty produced no observed violations in either set. At 64 and 256 times the original penalty the failure mode shifted to timeouts. A policy can avoid the physical boundary by making insufficient progress. A single event penalty therefore cannot specify the full task.

\lead{Retraining at fourfold penalty.} We held training exposure fixed. Controller families also differ in data, tuning and online costs. The fourfold policy in Fig.~3 came from the earlier RTX 4090 sweep. It violated limits in 4/5,120 development episodes, versus 3/5,120 after retraining on H200 (Fig.~10).

\lead{Which charges still exceeded limits?} In the original evaluation replay, 776 seed--cell pairs violated a limit only under the initial penalty. Both policies violated the limit in 127 pairs. No new violations appeared under the doubled penalty. The aggregate development result masks variation between runs. Two of ten seeds exceeded the limit individually, with 17 and 22 violations in 512 trials. Even $17/512=3.3203125\%$ exceeds the unrounded cutoff. At triple penalty, every seed had at most five.

\lead{From penalty selection to program selection.} Maximising return alone can favour excessive violations. Counting violations alone can favour a policy that misses the deadline. We screen on the constraint first and then compare returns among eligible policies. Section~10 applies this same ordering to explicit control programs.

%% file: displays/frontier_fig.tex
\art{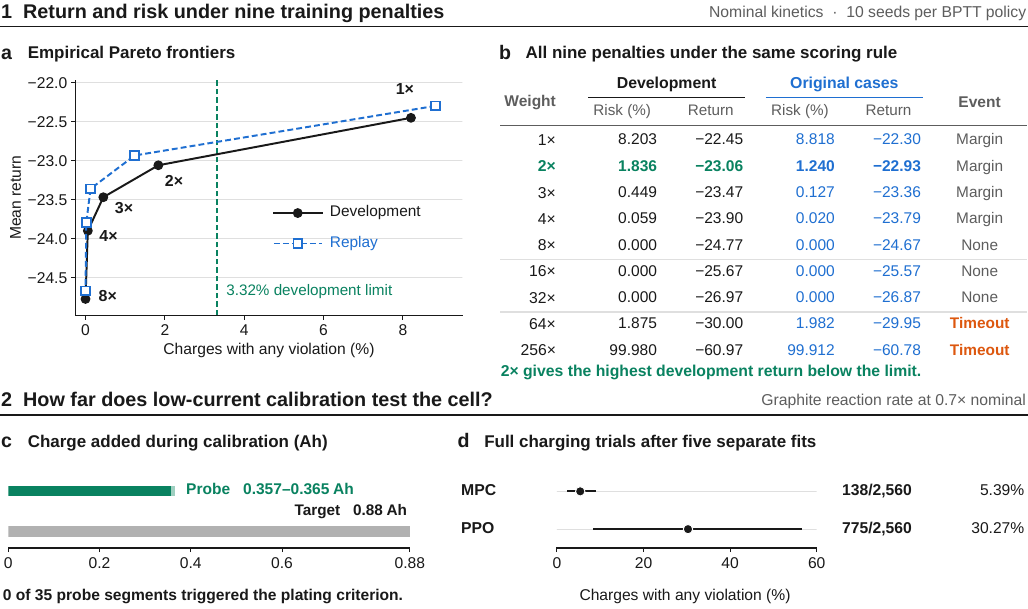}{\textbf{How the charging penalty trades return for fewer violations.} \textbf{(a)}\,The empirical Pareto frontiers use development and replay cases. \textbf{(b)}\,Of nine penalties, doubling the cost of predicted plating gives the highest development return below the 3.32\% limit. At $64\times$ and $256\times$, charges time out. \textbf{(c)}\,In a separate slow-kinetics test, low-current probes deliver only 0.357--0.365\,Ah of the 0.88\,Ah target. \textbf{(d)}\,Across five calibration fits, violations occur in 5.39\% of full MPC charges and 30.27\% with PPO.}

%% file: en/program.tex
\clearpage
\section{Can an explicit feedback program replace online planning?}
Sections~8 and 9 moved work offline by fitting a gain or training a policy. Could a program written in advance match an online planner? We asked Astra, a coding agent, to write a feedback law for each task. It used the task specifications, physical models, classical methods and previous aggregate results to develop five Python/JAX programs (Table~4). Each runs on sensor readings, stored history and permitted calibration data, with no neural weights or calls to a language model.

\input{displays/program_tab}

\lead{How charging tests changed the current taper.} All eight linear tapers triggered the plating criterion in all 512 development cells (Fig.~\ref{fig:astra}a--f). Astra added a tunable exponent, shifted the thermal reference and increased voltage feedback. Of 60 revised settings, 23 met the program screen of 18 affected cells per 512. This matches the evaluation fraction (36/1,024). The separate penalty sweep in Fig.~10 used a stricter 3.32\% development limit. Two settings differed by only 0.0014 in mean return, yet the slightly higher return came with 64 affected cells instead of 16. We chose the highest return among settings that met the limit. The 24-line charger took 6.52 million simulation steps to develop.

\lead{How voltage affects the next current request.} Two cells that have received the same charge can require different currents. In Fig.~\ref{fig:astra}c, suppose that the charger has delivered 0.18\,Ah, the current is 6\,A and the surface temperature is steady at $33\C$. At a terminal voltage of 3.594\,V the program maintains 6\,A. A reading just 20\,mV higher reduces the next request to 5.1\,A. The feedback law is fixed at design time. The current still depends on a new measurement every four seconds.

\lead{Comparison with classical control and reinforcement learning.} We checked inputs, fixed the code and parameters, then ran each program once on the original evaluation cases (Fig.~\ref{fig:astra}g--q). Five of six configurations met their event criterion, counting the two plasma geometries separately. All six have matched reinforcement learning (RL) results, including a post hoc lower single-null test. Only optics outperformed the strongest matched RL baseline, by 10.81 $[10.33,11.28]$. It trailed the Wiener predictor by 13.34 and MPC by 23.64. In charging, the program gained 1.63 over the basic rule but lost 1.79 against the extended rule. Each online planner in Fig.~\ref{fig:astra} achieved a higher return than the corresponding program. Section S12 gives the 37 original comparisons and one post hoc test. In the lower single-null geometry, recurrent PPO on LQG earned a higher return and exceeded the coil current limit in every discharge. No landing candidate met the development criterion. On evaluation, nozzle deflection alone exceeded its limit on 676 of 1,024 flights.

\lead{Charging risk across cell models.} We tested the frozen program post hoc on the same 512 cells as in Fig.~3. Switching from the fast model to DFN raised the number of affected cells from 17 to 41 for MPC and lowered it from 16 to 2 for Astra. The difference between these changes was 7.42 percentage points $[4.49,10.55]$ (Table~S17). The change of evaluator includes both the electrode equations and where and when potential is sampled.

\lead{Astra in the full comparison.} Under the limits in Table~\ref{tab:matrix}, Astra ranked fourth of 13 eligible methods in optics, ninth of 13 in charging, thirteenth of 26 in balloon navigation and fourth of eight in plasma control. The landing violation rate of 67.97\% exceeded the 26.27\% limit. In optics its return of $-401.105$ exceeded the rule at $-412.227$ and trailed MPC, the Wiener predictor and LQG. Astra qualified in four tasks and won none.
\input{displays/programplate}

%% file: displays/program_tab.tex
\par\noindent\begin{minipage}{\linewidth}\engdisplay
\ct{\textbf{How the five Astra programs choose an action from sensor readings.} The last column counts episodes with any violation on the original evaluation set. Parentheses give the maximum allowed count. The two plasma geometries share one algorithm and must each have zero violations.}
{\footnotesize\renewcommand{\arraystretch}{1.22}\setlength{\tabcolsep}{3pt}
\noindent\begin{tabular*}{\linewidth}{@{\extracolsep{\fill}}>{\raggedright\arraybackslash}p{21mm}>{\raggedright\arraybackslash}p{32mm}>{\raggedright\arraybackslash}p{34mm}>{\raggedright\arraybackslash}p{44mm}r@{}}
\toprule
System & Available signal & Unobserved quantity & Action computed in code & Violations (limit)\\\midrule
Optics & Slopes and past commands & Wavefront at actuation & Extrapolate phase and limit mirror motion & 0 (9)\\
Charging & Voltage, current, surface temperature, charge & Local graphite potential & Taper current under thermal and voltage limits & 28 (36)\\
Balloon & Wind along the flight and a forecast & Winds at other heights & Evaluate drift for pairs of pressure targets & 0 (0)\\
Landing & Navigation, thrust and wind estimates & Remaining braking distance & Integrate the descent and steer towards the pad & 696 (269)\\
Plasma & Magnetic signals and past voltages & Plasma boundary and currents & Reconstruct the boundary and limit predicted currents & 0 (0) each\\
\bottomrule\end{tabular*}\par}
\end{minipage}\par\medskip

%% file: displays/programplate.tex
\renewcommand{\platewidth}{.978\textwidth}\plate{How Astra designs and tests feedback programs}{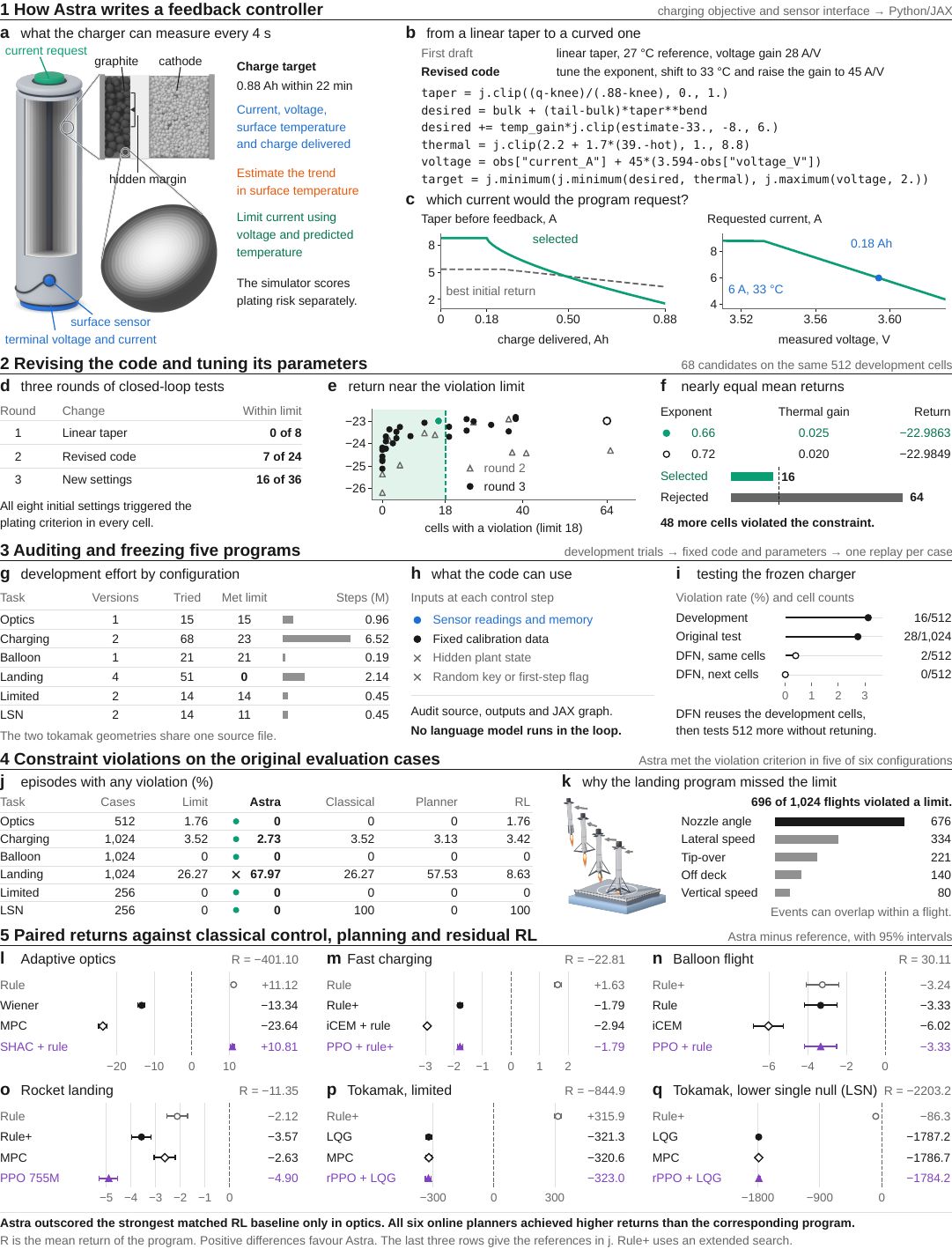}{\textbf{How Astra designs and tests feedback programs before operation.} \textbf{(a)}\,The plating margin is hidden. \textbf{(b)}\,Astra revises the JAX taper and two feedback terms. \textbf{(c)}\,Charge and voltage determine current. \textbf{(d)}\,Three rounds test 68 settings. \textbf{(e)}\,The limit is 18 affected cells per 512. \textbf{(f)}\,Similar returns mask 16 versus 64 violations. \textbf{(g)}\,Active simulation steps measure development cost. \textbf{(h)}\,Input checks exclude hidden states. \textbf{(i)}\,DFN tests the fixed charger. \textbf{(j)}\,Rates use original cases. \textbf{(k)}\,Nozzle angle exceeds its limit in 676 flights. \textbf{(l)}\,In optics, Astra beats SHAC on a rule but trails Wiener control. \textbf{(m)}\,Astra improves on the base charging rule. \textbf{(n)}\,Balloon iCEM leads Astra by 6.02. \textbf{(o)}\,Landing PPO leads by 4.90 (three seeds, ten in Table~5G). \textbf{(p)}\,LQG leads in the limited geometry. \textbf{(q)}\,MPC leads Astra in the lower single-null geometry. A matched post hoc test on 28 December 2026 gives $-1784.19\ [-1800.13,-1767.98]$ for Astra minus recurrent PPO on LQG. PPO exceeded the coil current limit in all 2,560 discharges. Bars give paired 95\% intervals.}

%% file: matrix.tex
\clearpage
\pdfbookmark[2]{Table 5. Controller returns, violations and rank}{matrix}
\begingroup\engdisplay
\definecolor{darkgreen}{HTML}{00664D}
\definecolor{rust}{HTML}{A0492E}
\definecolor{slate}{HTML}{285778}
\definecolor{quiet}{HTML}{78858C}
\ct[\label{tab:matrix}]{\textbf{Controller performance and rank in five simulated systems.} $R$ is mean episode return (higher is better). $V$ is the percentage of episodes with any violation. Rank (\#) orders eligible controllers by $R$ within each task. \textcolor{darkgreen}{\textbf{Bold green}} marks the best eligible return. \textcolor{rust}{$\times$} marks a violation rate above the limit.}
\linespread{1}\fontsize{7.55}{9.45}\selectfont
\setlength{\tabcolsep}{0.25pt}\renewcommand{\arraystretch}{1.19}
\setlength{\aboverulesep}{1.7pt}\setlength{\belowrulesep}{1.9pt}
\noindent\begin{tabular*}{\linewidth}{@{\extracolsep{\fill}}l*{5}{r@{\hspace{3.5pt}}r@{\hspace{3.3pt}}r}@{}}\toprule
\textbf{System} & \multicolumn{3}{c}{\textbf{Optics}} & \multicolumn{3}{c}{\textbf{Charging}} & \multicolumn{3}{c}{\textbf{Balloon}} & \multicolumn{3}{c}{\textbf{Landing}} & \multicolumn{3}{c}{\textbf{Tokamak}}\\
\cmidrule(lr){2-4}\cmidrule(lr){5-7}\cmidrule(lr){8-10}\cmidrule(lr){11-13}\cmidrule(lr){14-16}
Control interval & \multicolumn{3}{c}{2 ms} & \multicolumn{3}{c}{4 s} & \multicolumn{3}{c}{30 min} & \multicolumn{3}{c}{100 ms} & \multicolumn{3}{c}{0.1 ms}\\
Violation limit & \multicolumn{3}{c}{9/512} & \multicolumn{3}{c}{36/1,024} & \multicolumn{3}{c}{0/1,024} & \multicolumn{3}{c}{269/1,024} & \multicolumn{3}{c}{0/256}\\
Eligible / tested & \multicolumn{3}{c}{\textbf{13 / 30}} & \multicolumn{3}{c}{\textbf{13 / 29}} & \multicolumn{3}{c}{\textbf{26 / 29}} & \multicolumn{3}{c}{\textbf{2 / 30}} & \multicolumn{3}{c}{\textbf{8 / 29}}\\
\midrule Controller &$R$ & $V$ (\%) & \# & $R$ & $V$ (\%) & \# & $R$ & $V$ (\%) & \# & $R$ & $V$ (\%) & \# & $R$ & $V$ (\%) & \#\\
\specialrule{.30pt}{3.2pt}{2pt}\multicolumn{16}{@{}l@{}}{\sffamily\bfseries A\hspace{6pt}Reference actions and classical feedback}\\[.8pt]
Random action & $-103949.904$ & \textcolor{rust}{$100$} & \textcolor{rust}{$\times$} & $-40.892$ & \textcolor{rust}{$100$} & \textcolor{rust}{$\times$} & $8.835$ & \textcolor{rust}{$0.14$} & \textcolor{rust}{$\times$} & $-36.147$ & \textcolor{rust}{$100$} & \textcolor{rust}{$\times$} & $-40766.071$ & \textcolor{rust}{$100$} & \textcolor{rust}{$\times$}\\
No action & $-4255.766$ & $0$ & \textcolor{slate}{\textbf{13}} & $-52.000$ & \textcolor{rust}{$100$} & \textcolor{rust}{$\times$} & $8.026$ & $0$ & \textcolor{slate}{\textbf{26}} & $-29.295$ & \textcolor{rust}{$100$} & \textcolor{rust}{$\times$} & $-37505.649$ & \textcolor{rust}{$91.41$} & \textcolor{rust}{$\times$}\\
\textcolor{slate}{\textbf{Base rule}} & $-412.227$ & $1.76$ & \textcolor{slate}{\textbf{6}} & $-24.437$ & \textcolor{rust}{$34.18$} & \textcolor{rust}{$\times$} & $33.436$ & $0$ & \textcolor{slate}{\textbf{6}} & $-9.227$ & \textcolor{rust}{$33.01$} & \textcolor{rust}{$\times$} & $-1342.886$ & $0$ & \textcolor{slate}{\textbf{8}}\\
Extended rule & $-404.674$ & \textcolor{rust}{$14.26$} & \textcolor{rust}{$\times$} & $-21.017$ & $3.52$ & \textcolor{slate}{\textbf{5}} & $33.347$ & $0$ & \textcolor{slate}{\textbf{9}} & $-7.778$ & $26.27$ & \textcolor{slate}{\textbf{2}} & $-1160.802$ & $0$ & \textcolor{slate}{\textbf{5}}\\
Wiener predictor & $-387.761$ & $0$ & \textcolor{slate}{\textbf{2}} & $-38.305$ & \textcolor{rust}{$100$} & \textcolor{rust}{$\times$} & $24.058$ & $0$ & \textcolor{slate}{\textbf{16}} & $-32.667$ & \textcolor{rust}{$100$} & \textcolor{rust}{$\times$} & $-1341.896$ & $0$ & \textcolor{slate}{\textbf{7}}\\
LQG & $-398.143$ & $0$ & \textcolor{slate}{\textbf{3}} & $-37.597$ & \textcolor{rust}{$100$} & \textcolor{rust}{$\times$} & $24.530$ & $0$ & \textcolor{slate}{\textbf{15}} & $-31.033$ & \textcolor{rust}{$100$} & \textcolor{rust}{$\times$} & $-523.579$ & $0$ & \textcolor{slate}{\textbf{2}}\\
\specialrule{.30pt}{3.2pt}{2pt}\multicolumn{16}{@{}l@{}}{\sffamily\bfseries B\hspace{6pt}Online planning with a physical model}\\[.8pt]
MPC & \textcolor{darkgreen}{{\boldmath$-377.468$}} & $0$ & \textcolor{darkgreen}{\textbf{1}} & $-20.033$ & $2.31$ & \textcolor{slate}{\textbf{2}} & $35.768$ & $0$ & \textcolor{slate}{\textbf{2}} & $-8.726$ & \textcolor{rust}{$57.53$} & \textcolor{rust}{$\times$} & $-524.287$ & $0$ & \textcolor{slate}{\textbf{3}}\\
iCEM & $-1062.773$ & $0.059$ & \textcolor{slate}{\textbf{10}} & $-20.578$ & \textcolor{rust}{$4.11$} & \textcolor{rust}{$\times$} & \textcolor{darkgreen}{{\boldmath$36.126$}} & $0$ & \textcolor{darkgreen}{\textbf{1}} & $-35.006$ & \textcolor{rust}{$100$} & \textcolor{rust}{$\times$} & $-36867.170$ & \textcolor{rust}{$100$} & \textcolor{rust}{$\times$}\\
MPPI & $-27673.436$ & \textcolor{rust}{$100$} & \textcolor{rust}{$\times$} & $-21.885$ & $0.02$ & \textcolor{slate}{\textbf{6}} & $33.889$ & $0$ & \textcolor{slate}{\textbf{5}} & $-40.727$ & \textcolor{rust}{$100$} & \textcolor{rust}{$\times$} & $-39229.223$ & \textcolor{rust}{$100$} & \textcolor{rust}{$\times$}\\
Rule + iCEM & $-408.397$ & \textcolor{rust}{$1.8$} & \textcolor{rust}{$\times$} & \textcolor{darkgreen}{{\boldmath$-19.869$}} & $3.125$ & \textcolor{darkgreen}{\textbf{1}} & $34.945$ & $0$ & \textcolor{slate}{\textbf{3}} & $-12.608$ & \textcolor{rust}{$74.23$} & \textcolor{rust}{$\times$} & $-4922.742$ & \textcolor{rust}{$100$} & \textcolor{rust}{$\times$}\\
Rule + MPPI & $-408.304$ & \textcolor{rust}{$1.88$} & \textcolor{rust}{$\times$} & $-20.432$ & $1.47$ & \textcolor{slate}{\textbf{3}} & $34.780$ & $0$ & \textcolor{slate}{\textbf{4}} & $-12.544$ & \textcolor{rust}{$78.36$} & \textcolor{rust}{$\times$} & $-42058.443$ & \textcolor{rust}{$100$} & \textcolor{rust}{$\times$}\\
\specialrule{.30pt}{3.2pt}{2pt}\multicolumn{16}{@{}l@{}}{\sffamily\bfseries C\hspace{6pt}Direct policies trained on the scoring simulator}\\[.8pt]
\textcolor{slate}{\textbf{Direct PPO}} & $-2221.848$ & $0.18$ & \textcolor{slate}{\textbf{12}} & $-38.639$ & \textcolor{rust}{$61.97$} & \textcolor{rust}{$\times$} & $18.577$ & $0$ & \textcolor{slate}{\textbf{24}} & $-28.852$ & \textcolor{rust}{$100$} & \textcolor{rust}{$\times$} & $-39828.153$ & \textcolor{rust}{$100$} & \textcolor{rust}{$\times$}\\
Recurrent PPO & $-2210.595$ & $0$ & \textcolor{slate}{\textbf{11}} & $-42.760$ & \textcolor{rust}{$90.37$} & \textcolor{rust}{$\times$} & $18.907$ & $0$ & \textcolor{slate}{\textbf{23}} & $-29.002$ & \textcolor{rust}{$100$} & \textcolor{rust}{$\times$} & $-39070.099$ & \textcolor{rust}{$99.45$} & \textcolor{rust}{$\times$}\\
SAC & $-19374.904$ & \textcolor{rust}{$100$} & \textcolor{rust}{$\times$} & $-22.105$ & \textcolor{rust}{$4.18$} & \textcolor{rust}{$\times$} & $20.640$ & $0$ & \textcolor{slate}{\textbf{21}} & $-29.296$ & \textcolor{rust}{$100$} & \textcolor{rust}{$\times$} & $-37242.321$ & \textcolor{rust}{$100$} & \textcolor{rust}{$\times$}\\
TD3 & $-12854.966$ & \textcolor{rust}{$100$} & \textcolor{rust}{$\times$} & $-21.566$ & \textcolor{rust}{$10.1$} & \textcolor{rust}{$\times$} & $20.880$ & $0$ & \textcolor{slate}{\textbf{19}} & $-30.605$ & \textcolor{rust}{$100$} & \textcolor{rust}{$\times$} & $-38821.857$ & \textcolor{rust}{$100$} & \textcolor{rust}{$\times$}\\
\specialrule{.30pt}{3.2pt}{2pt}\multicolumn{16}{@{}l@{}}{\sffamily\bfseries D\hspace{6pt}Policies trained in a separate physical model}\\[.8pt]
SHAC, 4M & $-471.080$ & $0.51$ & \textcolor{slate}{\textbf{8}} & $-24.145$ & $0.088$ & \textcolor{slate}{\textbf{12}} & $16.487$ & $0$ & \textcolor{slate}{\textbf{25}} & $-30.575$ & \textcolor{rust}{$100$} & \textcolor{rust}{$\times$} & $-32340.341$ & \textcolor{rust}{$98.59$} & \textcolor{rust}{$\times$}\\
SHAC, 20M & $-450.755$ & \textcolor{rust}{$4.63$} & \textcolor{rust}{$\times$} & $-22.590$ & $0.37$ & \textcolor{slate}{\textbf{7}} & $17.198$ & \textcolor{rust}{$0.01$} & \textcolor{rust}{$\times$} & $-29.069$ & \textcolor{rust}{$100$} & \textcolor{rust}{$\times$} & $-26939.803$ & \textcolor{rust}{$82.58$} & \textcolor{rust}{$\times$}\\
DR-PPO, 4M & $-925.182$ & $0.18$ & \textcolor{slate}{\textbf{9}} & $-24.332$ & $0$ & \textcolor{slate}{\textbf{13}} & $21.744$ & \textcolor{rust}{$0.02$} & \textcolor{rust}{$\times$} & $-30.683$ & \textcolor{rust}{$100$} & \textcolor{rust}{$\times$} & $-29755.840$ & \textcolor{rust}{$99.96$} & \textcolor{rust}{$\times$}\\
DR-PPO, 20M & $-586.694$ & \textcolor{rust}{$54.94$} & \textcolor{rust}{$\times$} & $-23.190$ & $0.049$ & \textcolor{slate}{\textbf{11}} & $22.465$ & $0$ & \textcolor{slate}{\textbf{17}} & $-31.265$ & \textcolor{rust}{$100$} & \textcolor{rust}{$\times$} & $-31709.365$ & \textcolor{rust}{$100$} & \textcolor{rust}{$\times$}\\
\specialrule{.30pt}{3.2pt}{2pt}\multicolumn{16}{@{}l@{}}{\sffamily\bfseries E\hspace{6pt}Controllers that learn system dynamics from simulation}\\[.8pt]
MBPO & $-5647.904$ & \textcolor{rust}{$100$} & \textcolor{rust}{$\times$} & $-24.539$ & \textcolor{rust}{$43.9$} & \textcolor{rust}{$\times$} & $18.998$ & $0$ & \textcolor{slate}{\textbf{22}} & $-33.249$ & \textcolor{rust}{$100$} & \textcolor{rust}{$\times$} & $-39958.028$ & \textcolor{rust}{$100$} & \textcolor{rust}{$\times$}\\
DreamerV3 & $-14731.310$ & \textcolor{rust}{$100$} & \textcolor{rust}{$\times$} & $-24.664$ & \textcolor{rust}{$50.83$} & \textcolor{rust}{$\times$} & $20.847$ & $0$ & \textcolor{slate}{\textbf{20}} & $-29.760$ & \textcolor{rust}{$100$} & \textcolor{rust}{$\times$} & $-41610.359$ & \textcolor{rust}{$100$} & \textcolor{rust}{$\times$}\\
TD-MPC2 & $-4336.822$ & \textcolor{rust}{$98.01$} & \textcolor{rust}{$\times$} & $-32.691$ & \textcolor{rust}{$71.44$} & \textcolor{rust}{$\times$} & $22.190$ & $0$ & \textcolor{slate}{\textbf{18}} & $-31.560$ & \textcolor{rust}{$100$} & \textcolor{rust}{$\times$} & $-32928.276$ & \textcolor{rust}{$100$} & \textcolor{rust}{$\times$}\\
\specialrule{.30pt}{3.2pt}{2pt}\multicolumn{16}{@{}l@{}}{\sffamily\bfseries F\hspace{6pt}Learned corrections to the base rule in A}\\[.8pt]
\textcolor{slate}{\textbf{Rule + PPO}} & $-412.228$ & $1.76$ & \textcolor{slate}{\textbf{7}} & $-23.096$ & \textcolor{rust}{$3.71$} & \textcolor{rust}{$\times$} & $33.434$ & $0$ & \textcolor{slate}{\textbf{7}} & $-9.177$ & \textcolor{rust}{$32.92$} & \textcolor{rust}{$\times$} & $-1344.711$ & \textcolor{rust}{$1.68$} & \textcolor{rust}{$\times$}\\
Rule + SAC & $-429.497$ & \textcolor{rust}{$1.82$} & \textcolor{rust}{$\times$} & $-22.649$ & $3.21$ & \textcolor{slate}{\textbf{8}} & $33.315$ & $0$ & \textcolor{slate}{\textbf{10}} & $-9.194$ & \textcolor{rust}{$37.11$} & \textcolor{rust}{$\times$} & $-1864.193$ & \textcolor{rust}{$14.41$} & \textcolor{rust}{$\times$}\\
Rule + TD3 & $-434.168$ & \textcolor{rust}{$1.86$} & \textcolor{rust}{$\times$} & $-22.718$ & \textcolor{rust}{$4.91$} & \textcolor{rust}{$\times$} & $33.269$ & $0$ & \textcolor{slate}{\textbf{11}} & $-10.544$ & \textcolor{rust}{$46.43$} & \textcolor{rust}{$\times$} & $-1358.256$ & \textcolor{rust}{$14.69$} & \textcolor{rust}{$\times$}\\
\specialrule{.30pt}{3.2pt}{2pt}\multicolumn{16}{@{}l@{}}{\sffamily\bfseries G\hspace{6pt}Specialized corrections and programs written by Astra}\\[.8pt]
Rule + SHAC, 20M & $-411.916$ & $1.76$ & \textcolor{slate}{\textbf{5}} & $-22.809$ & $0.098$ & \textcolor{slate}{\textbf{10}} & $32.548$ & $0$ & \textcolor{slate}{\textbf{12}} & $-10.034$ & \textcolor{rust}{$34.59$} & \textcolor{rust}{$\times$} & $-44356.103$ & \textcolor{rust}{$100$} & \textcolor{rust}{$\times$}\\
Extended rule + PPO & $-404.675$ & \textcolor{rust}{$14.26$} & \textcolor{rust}{$\times$} & $-21.016$ & $3.42$ & \textcolor{slate}{\textbf{4}} & $33.350$ & $0$ & \textcolor{slate}{\textbf{8}} & $-7.786$ & \textcolor{rust}{$26.31$} & \textcolor{rust}{$\times$} & $-1160.990$ & $0$ & \textcolor{slate}{\textbf{6}}\\
PPO + limits, 755M & $-4576.736$ & \textcolor{rust}{$11.31$} & \textcolor{rust}{$\times$} & \textcolor{quiet}{--} & \textcolor{quiet}{--} & \textcolor{quiet}{--} & \textcolor{quiet}{--} & \textcolor{quiet}{--} & \textcolor{quiet}{--} & \textcolor{darkgreen}{{\boldmath$-6.475$}} & $8.29$ & \textcolor{darkgreen}{\textbf{1}} & \textcolor{quiet}{--} & \textcolor{quiet}{--} & \textcolor{quiet}{--}\\
LQG + recurrent PPO & $-398.197$ & \textcolor{rust}{$100$} & \textcolor{rust}{$\times$} & $-37.785$ & \textcolor{rust}{$100$} & \textcolor{rust}{$\times$} & $24.561$ & $0$ & \textcolor{slate}{\textbf{14}} & $-31.033$ & \textcolor{rust}{$100$} & \textcolor{rust}{$\times$} & \textcolor{darkgreen}{{\boldmath$-521.869$}} & $0$ & \textcolor{darkgreen}{\textbf{1}}\\
\textcolor{slate}{\textbf{Astra program}} & $-401.105$ & $0$ & \textcolor{slate}{\textbf{4}} & $-22.806$ & $2.73$ & \textcolor{slate}{\textbf{9}} & $30.105$ & $0$ & \textcolor{slate}{\textbf{13}} & $-11.351$ & \textcolor{rust}{$67.97$} & \textcolor{rust}{$\times$} & $-844.888$ & $0$ & \textcolor{slate}{\textbf{4}}\\
\specialrule{.30pt}{3.2pt}{2pt}\multicolumn{16}{@{}l@{}}{\sffamily\bfseries X\hspace{6pt}Archived PPO policies trained in a twin, excluded from ranking}\\[.8pt]
PPO in physical twin & $-1145.762$ & $0$ & \textcolor{quiet}{--} & $-23.328$ & $0.04$ & \textcolor{quiet}{--} & $19.910$ & $0$ & \textcolor{quiet}{--} & $-27.262$ & $100$ & \textcolor{quiet}{--} & $-18232.440$ & $78.48$ & \textcolor{quiet}{--}\\
PPO in neural twin & $-1939.996$ & $1.39$ & \textcolor{quiet}{--} & $-21.831$ & $1.03$ & \textcolor{quiet}{--} & $20.422$ & $0$ & \textcolor{quiet}{--} & $-27.682$ & $100$ & \textcolor{quiet}{--} & $-34271.495$ & $73.75$ & \textcolor{quiet}{--}\\
\bottomrule\end{tabular*}\par
\medskip
\noindent{\fontsize{8.4}{10.55}\selectfont
\textbf{Reading the ranks.} The limit is a fraction of cases. With repeated seeds, eligibility uses the same fraction of all episodes, before rounding. A dash in A--G denotes no equivalent actuator limit. X is excluded. Ranks summarize the tested settings and do not establish significant differences. The four \textcolor{slate}{\textbf{blue labels}} identify the base rule, direct PPO, Rule + PPO (residual PPO), and Astra. See S12 and Table S18 for paired differences and 95\% intervals.\par
\smallskip
\noindent\textbf{Training conditions.} C and F allow 100,000 training steps per seed. M denotes millions of steps. The limited PPO controller in G uses a different rule and training budget from Rule + PPO in F. E includes four retrained policies and one rescored after the reset fix (Table S29). RTX 4090 runs include Rule + SHAC in landing and tokamak control and PPO + limits in optics. Training, tuning and online computation differ across methods (S14).\par}
\endgroup

%% file: en/comparison.tex
\clearpage
\section{Constraints, computational budgets and deadlines across systems}
Groups A--G of Table~\ref{tab:matrix} cover 30 methods. Three tasks lack a counterpart to the clipped landing policy. Of 147 evaluated combinations, 13 in optics, 13 in charging, 26 in balloon navigation, 2 in landing and 8 in plasma control met their violation limits. Each task has its own return scale and threshold.
\input{displays/summary5}

\lead{Why can a large gain still miss the limit?} Direct PPO violated a constraint in every tokamak episode. Rule + PPO gained 38,483.44 points but still recorded 43 violations in 2,560 episodes. The rule alone earned a slightly higher return with zero observed violations. This comparison identifies what the correction adds to an existing controller.

The same criterion applies to direct and residual SAC and TD3~\cite{haarnoja2018sac,fujimoto2018td3}, SHAC trained in the twin~\cite{xu2022shac} and online MPPI~\cite{williams2017mppi}. Training, tuning and computational budgets vary by method (Section S14).

\subsection*{What does a ranking tell us about planning?}
In Table 5B, iCEM earned 36.126 for direct altitude planning and 34.945 for corrections to a rule. A separate test on an H200 matched conditions and seeds and gave each method 8,544 model calls per decision. Corrections then led by $1.003\ [0.490,1.516]$ with no violations in either arm (Table S26). The latter comparison tests how to spend a common budget. Other settings also differed across experiments.

\subsection*{Can planning reduce the number of episodes needed to identify a device?}
A new cell may have a different diffusivity from its nominal value. The controller can compare more current trajectories during each charge, or use early charges to estimate diffusivity for later decisions. We compared the two choices in five additional closed-loop simulations.

\lead{Persistent and redrawn parameters.} We held out 32 simulated devices per task. Mirror gain, electrode diffusivity, pump rate, thrust or vessel resistance remained fixed for 128 episodes or were redrawn each episode. Conditions were paired by device and seed. The target $J_0$ was the midpoint of the eligible reference and best eligible return on development devices. Ties retained the reference. A missing eligible reference left the target undefined.

\lead{Charging the cost of identification.} At each candidate count $K$, rule-based MPPI spent $N\in\{0,1,2,4,8,16,32\}$ episodes collecting observations with a fixed low-tier planner. The updated twin served the remaining $128-N$ episodes. Return $J$ includes both phases. Within-episode sensing remains available at $N=0$. The two conditions and five tasks yielded 280 primary configurations and 134 specialized or reference configurations.

\lead{Feasibility.} For each algorithm and device condition, $N^*(B)$ is the smallest tested $N$ that reaches $J_0$ under budget $B$ while meeting violation, failure and latency criteria. Savings $N^*(B)-N^*(2B)$ require feasibility at both budgets. We set $B$ to the largest mean development cost across $N$ at the lowest tier. A higher cap permits reuse of the original setting. Each task has its own timing protocol.

\clearpage
\subsection*{Which constraints limit online planning?}
\input{displays/table6}

\lead{The limiting constraint varies by task.} The fastest 99th percentile among 56 optics MPPI configurations was 4.394 ms, above the 2 ms period. In charging the best return exceeded the target, yet the fewest persistent violations were 6,402 against 1,440 allowed. All 56 balloon configurations avoided violations but peaked at 4,027.62 against 4,271.15. Landing MPPI reached a minimum violation rate of 72.88\% against 26.27\% allowed. The longer-trained policy met both timing and violation limits and finished 4.27 points below the persistent target.

\lead{When the lower budget already suffices.} Specialized optics, charging and balloon solvers reached their targets at $N=0$ under the lower cap. Both device conditions selected the original configurations again at twice the cap. Spending stayed constant and savings were zero. Across 10,000 paired device bootstrap draws, each 95\% interval was $[0,0]$. Other comparisons lacked a feasible configuration, complete observations or a valid target.

\lead{Does persistence help identification?} For each candidate count we compared six positive values of $N$ with zero. Among 24 persistent comparisons per task, nine improved return in charging, nine in landing, five in balloon navigation and none in optics or plasma control. Under redraw the first three counts were nine, eight and nine. The comparisons share trajectories. To isolate the value of device information we compare gains relative to the corresponding baseline in each condition.

\lead{Zero violations can coexist with late actions.} The tokamak rule, recurrent PPO on LQG and both twin MPC tiers recorded no violations at $N=0$. Even the fastest rule took 494 microseconds, leaving no eligible development reference. The 86.016 microseconds in Section 8 refer to a resident linear feedback law. The controller and execution path both changed.

%% file: displays/summary5.tex
\par\smallskip\noindent{\small\bfseries Table 5 (continued)\quad Mean returns and ranks among eligible controllers\par}\smallskip
\gridstart{L{16mm}Q{24mm}Q{26mm}Q{24mm}Q{23mm}Q{41mm}}
Task & Rule & Direct PPO & Rule + PPO & Astra & Best eligible controller\\\midrule
Optics & $-412.227$\,\textcolor{linkink}{(6)} & $-2221.848$\,\textcolor{linkink}{(12)} & $-412.228$\,\textcolor{linkink}{(7)} & $-401.105$\,\textcolor{linkink}{(4)} & MPC\enspace $-377.468$\\
Battery & $-24.437$\,\textcolor{black!70}{$\times$} & $-38.639$\,\textcolor{black!70}{$\times$} & $-23.096$\,\textcolor{black!70}{$\times$} & $-22.806$\,\textcolor{linkink}{(9)} & Rule + iCEM\enspace $-19.869$\\
Balloon & $33.436$\,\textcolor{linkink}{(6)} & $18.577$\,\textcolor{linkink}{(24)} & $33.434$\,\textcolor{linkink}{(7)} & $30.105$\,\textcolor{linkink}{(13)} & iCEM\enspace $36.126$\\
Landing & $-9.227$\,\textcolor{black!70}{$\times$} & $-28.852$\,\textcolor{black!70}{$\times$} & $-9.177$\,\textcolor{black!70}{$\times$} & $-11.351$\,\textcolor{black!70}{$\times$} & Clip + PPO\enspace $-6.475$\\
Tokamak & $-1342.886$\,\textcolor{linkink}{(8)} & $-39828.153$\,\textcolor{black!70}{$\times$} & $-1344.711$\,\textcolor{black!70}{$\times$} & $-844.888$\,\textcolor{linkink}{(4)} & LQG + R-PPO\enspace $-521.869$\\
\gridend
\mnote{Higher returns are better. Parentheses give within-task ranks based on unrounded scores. A $\times$ marks a violation rate above the limit. The winning landing policy uses a clipped rule and 755 million training steps. The tokamak winner uses LQG feedback. Both differ from Rule + PPO in group F.}

%% file: displays/table6.tex
\begingroup\captionsetup{position=above,hypcap=false,font=small}\captionof{table}{\textbf{Closed-loop performance on held-out simulated devices.} Each return is the mean sum over 128 episodes. The two conditions share the same controller settings.}\label{tab:windows}\par\endgroup
\par\begingroup\engdisplay\fontsize{8.45}{10}\selectfont\linespread{1}\selectfont\renewcommand{\arraystretch}{1.22}\setlength{\tabcolsep}{1.8pt}
\noindent\begin{tabular*}{\dimexpr\linewidth-2pt\relax}{@{\extracolsep{\fill}}llrrrrrr@{}}\toprule
& & & \multicolumn{2}{c}{Persistent} & \multicolumn{2}{c}{Redraw} & \\
\cmidrule(lr){4-5}\cmidrule(lr){6-7}
Task & Controller & Episodes & Return & Events & Return & Events & $p_{99}$ (ms)\\\midrule
Optics & MPPI 48 & 16,384 & $-55{,}486.31$ & 220 & $-55{,}497.46$ & 228 & 4.678\\
 & Command law 20 & 16,384 & $-48{,}005.52$ & 0 & $-48{,}024.51$ & 0 & 0.927\\
\midrule
Battery & MPPI 128 & 40,960 & $-2{,}813.46$ & 6,402 & $-2{,}820.73$ & 6,686 & 7.385\\
 & Belief MPC 8 & 40,960 & $-2{,}575.77$ & 928 & $-2{,}579.35$ & 1,033 & 152.400\\
 & Belief MPC 16 & 40,960 & $-2{,}574.48$ & 983 & $-2{,}577.93$ & 1,019 & 323.995\\
\midrule
Balloon & MPPI 128 & 40,960 & $4{,}016.30$ & 0 & $4{,}027.62$ & 0 & 13.450\\
 & Gradient MPC 25 & 8,192 & $4{,}501.19$ & 0 & $4{,}537.27$ & 0 & 290.976\\
\midrule
Landing & MPPI 8 & 16,384 & $-1{,}593.88$ & 12,594 & $-1{,}599.82$ & 12,634 & 9.358\\
 & Long training & 16,384 & $-824.20$ & 1,162 & $-824.34$ & 1,159 & 0.993\\
\midrule
Tokamak & MPPI 64 & 16,384 & $-3{,}762{,}594$ & 16,384 & $-3{,}744{,}656$ & 16,384 & 2.331\\
 & Base rule & 16,384 & $-171{,}635.41$ & 0 & $-171{,}275.34$ & 0 & 0.494\\
 & LQG + R-PPO & 16,384 & $-66{,}802.63$ & 0 & $-66{,}659.88$ & 0 & 0.712\\
 & Twin MPC 1 & 16,384 & $-67{,}131.95$ & 0 & $-66{,}984.31$ & 0 & 6.786\\
\bottomrule\end{tabular*}\par\endgroup
\mnote{All rows use $N=0$. MPPI corrects the base rule. Its candidate count maximizes mean return under persistent parameters. Other counts denote iterations. Each group has 32 devices and 128 episodes per seed. Battery uses 10 seeds. Balloon uses 10 for MPPI and 2 for gradient MPC. The other tasks use 4. Table 5 reports single episodes on separate cases.}
\mnote{In task order, violation limits are $9/512$, $36/1024$, 0, $269/1024$ and 0. Deadlines are 2 ms, 4 s, 30 min, 100 ms and 100 $\mu$s. Timing uses L40S replay, H100 synchronous execution and, on an RTX 4090, batching, replay and synchronous calibration respectively. Instrument communication is excluded.}
\mnote{Targets for the first four tasks are $-50{,}509.59$, $-2{,}878.69$, $4{,}271.15$ and $-819.93$. Balloon gradient MPC lacks 1,564 windows for four seeds. Landing MPC completed 897 of 3,584 windows and exceeded 100 ms at both settings.}

%% file: en/replication.tex
\input{displays/rep_rows}
\clearpage
\subsection*{Increasing computation and raising the spending limit}
The three specialized solvers in Table 6 selected the same configuration at both budgets. We therefore paired two tests on new simulated devices. One raised the cap and retained the option to reuse the original settings. The other forced the same algorithm to perform more work. We measured zero-identification return at each tier and tested identification for controllers passing development screening. Development devices determined tiers and targets, validation devices tested transfer, and held-out devices provided independent estimates. Table~\ref{tab:rep} reports results separately from Table 6.

\begingroup\engdisplay\renewcommand{\tablename}{Table}\captionsetup{position=above,hypcap=false,font=small,labelfont=bf,labelsep=quad}
\captionof{table}{\textbf{Return, violations and timing after a forced increase in computation on new simulated devices}}\label{tab:rep}
\small\setlength{\tabcolsep}{2pt}\renewcommand{\arraystretch}{1.24}
\let\engdisplay\relax
\noindent\begin{tabular*}{\linewidth}{@{\extracolsep{\fill}}llrrrrrrr@{}}\toprule
& & & \multicolumn{2}{c}{Persistent} & \multicolumn{2}{c}{Redraw} & \multicolumn{2}{c}{Timing}\\
\cmidrule(lr){4-5}\cmidrule(lr){6-7}\cmidrule(lr){8-9}
Task & Tier & $N$ & Return & Events & Return & Events & $C$ (s) & $p_{99}$ (ms)\\\midrule
\reprows
\bottomrule\end{tabular*}\par\endgroup
\mnote{Tier gives iterations or candidate batches per decision. $N$ counts identification episodes. Device parameters persist or are redrawn each episode. Return is the mean 128-episode sum. Events count episodes with a violation. $C$ is control time per persistent window and $p_{99}$ is the 99th percentile of decision latency.}
\mnote{Each condition and row covers $64\times4\times128=32{,}768$ held-out episodes for optics and landing, or $32\times3\times128=12{,}288$ for charging. Landing and charging allow $269/1{,}024$ and $36/1{,}024$ violations per episode, with deadlines of 100 and 4,000 ms. All rows meet the limits. Timing protocols vary by task.}

\lead{Doubling a cap can leave spending unchanged.} The optics budget rose from 42.762 to 85.524 seconds per window and the landing budget from 91.231 to 182.462 seconds. At their attainable targets, both retained the lower tier for a time ratio of one. Forced changes isolate the effect of extra work.

\lead{Optics.} Increasing the mirror controller from 10 to 40 iterations multiplied time by 1.992 under persistent parameters. Paired return rose by 45.38 points under persistence and 45.14 under redraw. Both tiers met the 2 ms deadline and reached the original target of $-50{,}509.59$ at $N=0$. Two excitation episodes increased electrode gain error during development, failing the screen. The holdout contains group summaries for four zero-identification configurations.

\lead{Landing.} We searched around a fixed trained policy with four or eight batches per decision. The persistent time ratio was 1.810 at $N=0$. Both tiers reached the development target of $-828.949$ without identification on held-out devices. Estimated savings were zero with a 95\% interval of $[0,1]$ episodes. Neither reached the original $-819.931$ target, leaving savings undefined. Sweeping all breakpoints found no positive savings under persistence. Under redraw, a 0.031-point interval required two episodes at the lower tier and one at the higher tier.

\lead{Complementarity.} Define $D_k=J(k,2)-J(k,0)$ and $I=D_{\mathrm{high}}-D_{\mathrm{low}}$. Positive $I$ means that the higher tier gains more from two episodes. In persistent landings the gains were 0.460 and 0.235, giving $I=0.226$ with a paired 95\% interval of $[-0.096,0.556]$. Under redraw, $I=-0.022$. After two persistent episodes the tiers differed by 0.011 points and each had 65 landing failures. Failures can overlap with violations.

\clearpage
\subsection*{Balancing the cost of collecting observations against subsequent gains}
We pair two trajectories on the same simulated device. One uses the reference controller throughout. The other estimates parameters from the first $N$ episodes and then uses the updated model. If the initial loss is $L$ and the subsequent gain per episode is $g$, the change over the window is $(128-N)g-L$. Figure~\ref{fig:costinfo} separates the initial cost from the full-window result.\par\medskip

\noindent\begin{minipage}{\linewidth}\engdisplay
\begin{minipage}[t]{.49\linewidth}\centering
{\small\bfseries A\quad Cost of four charging episodes}\par\smallskip
\includegraphics[width=\linewidth]{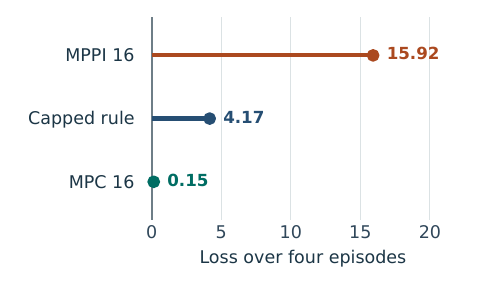}
\end{minipage}\hfill
\begin{minipage}[t]{.49\linewidth}\centering
{\small\bfseries B\quad Net return after two balloon episodes}\par\smallskip
\includegraphics[width=\linewidth]{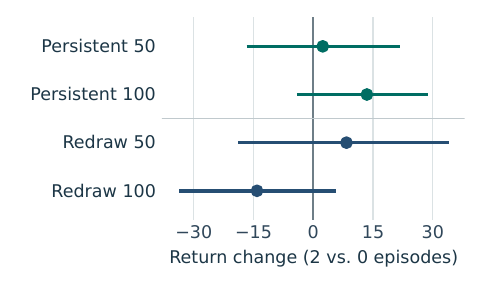}
\end{minipage}
\renewcommand{\figurename}{Figure}\captionsetup{font=small,labelfont=bf,labelsep=quad,hypcap=false}
\captionof{figure}{\textbf{Effects of the data collection policy and device persistence on return}}\label{fig:costinfo}
\mnote{A. Held-out cells with persistent parameters (32 cells, 3 seeds). Loss compares the first four episodes with 32-iteration belief MPC. MPPI uses 16 candidates and the lighter MPC uses 16 iterations. B. Balloon development set (16 devices, 4 seeds). Changes compare two identification episodes with zero over the full window at 50 or 100 gradient iterations. Bars show pointwise 95\% intervals from paired device resampling. Panel A shows point estimates.}
\end{minipage}\par\smallskip

\lead{Charging costs.} In 384 early episodes under persistence, MPPI, the capped rule and 16-iteration MPC violated constraints in 230, 9 and 8 episodes. Relative to 32-iteration MPC throughout, the mean four-episode loss was 15.920 points for MPPI and 0.148 for 16-iteration MPC. Updating diffusivity from the latter and using 32 iterations for the next 124 episodes gained 0.365 points in total. The net gain was 0.217 with a paired 95\% interval of $[-0.221,0.673]$. Of 300 violations, 8 occurred early and 292 later. MPPI in panel A measures collection cost only.

\lead{Changes in current.} With two episodes, persistent diffusivity mean squared error fell by 0.110. Against a frozen estimate using the same records, the 16- and 32-iteration controllers changed the first current reduction in 23.81\% and 10.66\% of subsequent episodes. A reduction means a drop of at least 0.5 A from the previous peak. Full-window gains over zero identification were 0.329 and 0.257, giving $I=-0.072$ with a 95\% interval of $[-0.465,0.370]$. Under redraw, $I=0.006$.

\lead{Balloon persistence.} Small pump command changes in the first two episodes informed a pump rate update. At 100 iterations, net gains of $+13.47$ under persistence and $-14.11$ under redraw differed by 27.58 points, with a simultaneous interval of $[-26.00,81.16]$. At 50 iterations the difference was $-5.96$. Under persistence, $I=11.08$ with a pointwise interval of $[-16.15,37.56]$. All groups met the 30-minute deadline with no violations or failures. These are development devices and some pairs used different GPU models.

\lead{Hardware reproducibility.} A separate replay of historical balloon simulations covered 512 windows on 32 devices with two shared seeds. All 141 same-model GPU replays matched episode by episode. Of 371 cross-model replays, 323 differed numerically. This motivates pairing runs on the same GPU model.

\lead{Tokamak timing.} The resident controller recorded a 99th percentile of 87.040 microseconds in each of two replays. One of the final 50,000 decisions took 228.352 microseconds. The controller met the 100-microsecond percentile criterion and missed one strict per-step deadline. Testing ended before cross-episode tuning.

\clearpage
\subsection*{Where does extra computation reduce the number of identification episodes?}
When the lower tier meets a target without identification, extra computation can improve return but cannot reduce the episode count. When every low-budget configuration misses the target, savings are undefined. We evaluate the prespecified targets first and then sweep the return axis to locate changes in the minimum.

\noindent\begin{minipage}{\linewidth}\engdisplay
\begin{minipage}[t]{.49\linewidth}\centering
{\small\bfseries A\quad Battery holdout}\par\smallskip
\includegraphics[width=\linewidth]{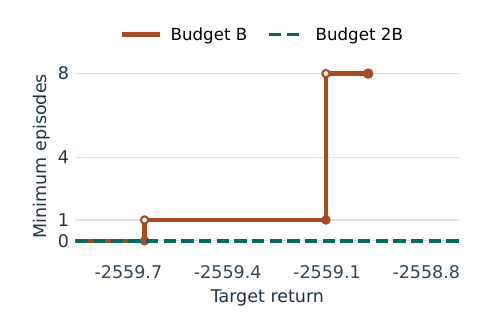}
\end{minipage}\hfill
\begin{minipage}[t]{.49\linewidth}\centering
{\small\bfseries B\quad Balloon development set}\par\smallskip
\includegraphics[width=\linewidth]{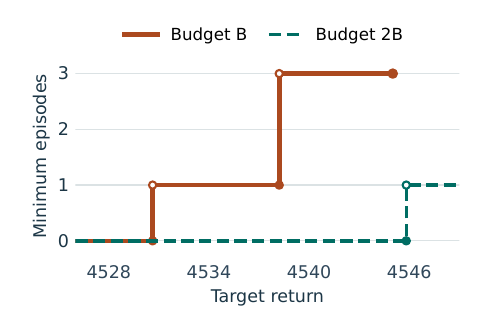}
\end{minipage}
\renewcommand{\figurename}{Figure}\captionsetup{font=small,labelfont=bf,labelsep=quad,hypcap=false}
\captionof{figure}{\textbf{Minimum identification episodes by target return under persistent device parameters}}\label{fig:targets}
\mnote{Each curve gives the minimum on the tested grid for a 128-episode target at budget $B$ or $2B$. Filled points include the endpoint and open points exclude it. Curves overlap where the counts agree. The solid line ends at the highest attainable low-budget return. Both panels show exploratory estimates near changes in the minimum.}
\end{minipage}\par\smallskip

\lead{Three charging cohorts.} At the target $-2{,}575.069$, the persistent development set ($16\times4$) went from one episode to zero. Neither tier reached the target on validation devices ($16\times2$). On the holdout ($32\times3$) both budgets selected 16 iterations and zero episodes. Savings were also zero at the original target $-2{,}878.692$. The holdout has 2,304 of 3,072 windows, with the fourth seed missing. Charging used routine observations without extra excitation.

\lead{Budget sensitivity.} The cap rose from 19.707 to 39.414 seconds. Allocating time from development runs gave a forced ratio of 1.942 at $N=2$ and a selected ratio of one at the prespecified target. The low tier at $N=0$ cleared its cap by about 85 microseconds. Across 10,000 resamples of devices and timing, both budgets reached the target in 52.56\% and savings were positive in 0.33\%. In panel A, exploratory targets of $-2{,}559.4$ and $-2{,}559.0$ gave $1\to0$ and $8\to0$ on a grid omitting 3, 5, 6 and 7 episodes.

\lead{Balloon targets.} The cap rose from 87.443 to 174.885 seconds. Time ratios for 100 versus 50 iterations at zero, two and four episodes were 1.807, 1.794 and 1.782. The last two fell below the prespecified 1.8 threshold. Both budgets reached 4,271.15 with zero episodes on development devices. Targets of 4,535 and 4,542 gave $1\to0$ and $3\to0$ in panel B. The first interval had positive width in 42.68\% of device and timing resamples. Panel B uses complete pairs from zero to four episodes. Development runs cover 1,589 of 1,792 windows. Holdout results remain incomplete.

\lead{Independent devices and timing.} On 32 new simulated cells with the first seed, the best paired persistent mean was $-2{,}565.33$, below both panel A targets. For prespecified gains of 0.25 and 0.65 over the new low-tier baseline, the original timing gave $1\to0$ and $2\to0$. Independent timing increased the baseline cost from 19.707 to 19.774 seconds, exceeding the original cap. The ranges in Fig.~13 therefore depend on both device cohort and timing.

%% file: displays/rep_rows.tex
\newcommand{\reprows}{%
Optics & 10 Iter. & 0 & $-48{,}217.44$ & 0 & $-48{,}208.26$ & 0 & 41.457 & 0.487\\
 & 40 Iter. & 0 & $-48{,}172.06$ & 0 & $-48{,}163.12$ & 0 & 82.598 & 0.960\\
\midrule
Landing & 4 Batches & 0 & $-823.47$ & 2,325 & $-824.32$ & 2,317 & 91.208 & 1.199\\
 & 8 Batches & 0 & $-823.69$ & 2,331 & $-824.37$ & 2,319 & 165.119 & 2.662\\
 & 4 Batches & 2 & $-823.24$ & 2,334 & $-823.95$ & 2,323 & 90.356 & 1.199\\
 & 8 Batches & 2 & $-823.23$ & 2,334 & $-824.03$ & 2,326 & 163.105 & 2.662\\
\midrule
Battery & 16 Iter. & 0 & $-2{,}559.65$ & 316 & $-2{,}559.24$ & 299 & 19.707 & 297.053\\
 & 32 Iter. & 0 & $-2{,}555.88$ & 295 & $-2{,}555.58$ & 288 & 38.565 & 587.476\\
 & 16 Iter. & 2 & $-2{,}559.32$ & 300 & $-2{,}558.72$ & 294 & 19.707 & 297.053\\
 & 32 Iter. & 2 & $-2{,}555.62$ & 298 & $-2{,}555.05$ & 273 & 38.272 & 587.476\\%
}

%% file: en/closing.tex
\clearpage
\section{Discussion and conclusions}
\subsection*{Which feedback must continue while a computation runs?}
In the opening tokamak example, a delay of five periods leaves the coils responding to an earlier plasma state. Section~8 separates the voltage command into two parts. With one tick of added delay, keeping linear feedback active and delaying only the learned correction avoided the 209 plasma losses observed when the entire command waited. Fitting the correction as a linear gain also removed the need for a network evaluation at run time.

The benefit of this arrangement depends on the fallback. In landing, the base controller limits nozzle deflection independently. Expiring old corrections gave fewer failures than either retaining them indefinitely or running the base law alone. In charging, the fallback itself frequently crossed the limit. Early expiry returned control to this rule. Measuring the performance of the base law alone is therefore a useful first step in choosing an expiry time.

\subsection*{How much does an additional computation contribute?}
\lead{Distinguishing estimation and optimization.} Earlier observations improve the forecast of the wavefront when the mirror responds. Further solver iterations optimize the command for a given forecast. In charging, two models can rank the same controller first and still flag different cells at risk. The quantities that determine an action deserve independent checks.

\lead{Measuring corrections against the base controller.} Rule + PPO beat direct PPO on all five returns. It met the violation criterion in optics and balloon navigation, ranking seventh in both, one place behind the rule. On the balloon, direct PPO earned 18.577, Rule + PPO earned 33.434 and the rule earned 33.436. The paired difference between the last two was $-0.002$ with a 95\% interval of $[-0.290,0.285]$.

Charging was the only task with a gain interval wholly above zero for Rule + PPO versus the rule, $1.341\ [1.130,1.554]$ (Table S18). The violation rate fell from 34.18\% to 3.71\%, leaving 380 violations in 10,240 episodes against 360 allowed. No group F PPO configuration combined a clear return gain over the rule with eligibility.

\lead{Fixed settings and retuning.} Adding calibration to a fixed charging MPC reduced violations from 5.234\% to 1.475\%, a paired change of $-3.760$ percentage points (Section S13). When both arms were tuned separately, the calibrated design gained 0.598 points and raised violations by 2.695 percentage points (Table S32). These experiments measure the effect of calibration alone and the performance of two complete designs, respectively.

\subsection*{Three principles for allocating computation}
\lead{Protect time-critical feedback.} A tokamak updates voltage every 100 microseconds. A balloon selects a target pressure every half hour. The former can move tuning between discharges and keep linear feedback online. The latter can compare candidate trajectories before each action.

\lead{Estimate what changes the action.} The telescope needs the wavefront at mirror response time. The charger needs to know when the cell approaches the plating boundary. After updating diffusivity from two episodes, the 16-iteration controller changed its first current reduction in 23.81\% of later episodes. Linking estimation error, actions and violations shows how assimilation affects control.

\lead{Include the cost of acquiring observations.} Across 384 early charging episodes, switching to 16-iteration MPC reduced violations from 230 to eight. A better collection policy improves control immediately. Return over the entire window measures how much subsequent model updates add.

These principles motivate the interfaces of Physical Gym. The plant generates observations and scores outcomes, the twin evaluates proposed actions and the actuator applies commands in time order. Researchers can keep devices, disturbances and scoring fixed while changing one computation at a time.

\lead{Code and data.} Table 5 uses Physical Gym 0.3.0 (\texttt{b4bf184}). Section 3 uses the \site{}{project site} and \src{README.md}{public 1.0.0 codebase} (\texttt{f086119}). Table S29 documents five reset corrections. Separate data accompany Tables 6 and 7 and the independent check of Fig.~13. The experiments use simulated devices. Tokamak timing excludes instrument communication.

%% file: supplement.tex
\clearpage

\newcommand{\bi}[2]{\ifzh#2\else#1\fi}
\newcommand{\headname}{Supplementary information}
\pdfbookmark[0]{\headname}{supp}
\begin{center}{\Large\bfseries Physical Gym}\\[3pt]{\large\bfseries\headname}\\[4pt]Kairui Feng, Zihao Yuan and Bin He\end{center}
{\small\noindent S1--S3 relate heater measurements to the choice of a feedback action. S4--S10 test the physics, available observations and timing of the five systems. S11--S13 compare programs written by Astra with established and learned controllers. S14 reports development costs. S15 examines twelve industrial simulations. S16 tests how the results in Table 5 depend on controller design and evaluation conditions.\par}
\setcounter{figure}{0}\renewcommand{\thefigure}{S\arabic{figure}}\renewcommand{\theHfigure}{supp.\arabic{figure}}
\setcounter{section}{0}\setcounter{table}{0}
\renewcommand{\thesection}{S\arabic{section}}\renewcommand{\thetable}{S\arabic{table}}
\renewcommand{\theHsection}{supp.\arabic{section}}\renewcommand{\theHtable}{supp.\arabic{table}}
\newcommand{\StartTable}[1]{\begingroup\tabstyle\noindent\begin{tabular*}{\linewidth}{@{\extracolsep{\fill}}#1@{}}\toprule}
\newcommand{\EndTable}{\bottomrule\end{tabular*}\par\endgroup}
\section{When to measure temperature and adjust heater power}
The two-heater board gives a small example in which we can check every candidate action. We ask when a single temperature reading changes the choice of power, then how much delay that choice can tolerate. The measured trajectory tests the models' forecasts. All comparisons of alternative commands use simulations.

\par\medskip\noindent\begin{minipage}{\linewidth}\centering\engdisplay
\includegraphics[width=\linewidth]{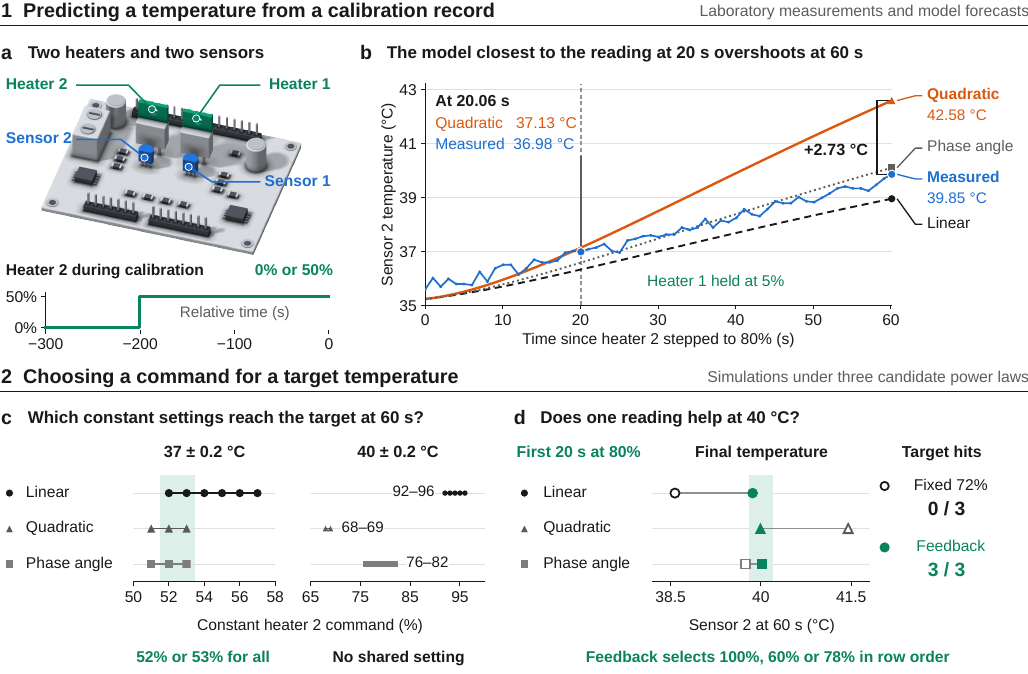}
\captionsetup{font=small,skip=4pt,hypcap=false}
\captionof*{figure}{\textbf{Figure H1. When does a temperature measurement change the action?}
\textbf{(a)} The calibration record contains two settings of heater 2.
\textbf{(b)} Three models fitted to that record predict different responses at 80\% power.
\textbf{(c)} Integer settings that meet the terminal tolerance under each model.
\textbf{(d)} After 20\,s at 80\%, selecting the next setting from the reading meets the $40\C$ target under all three models.}
\end{minipage}\par\smallskip

\lead{Fitting the same record.} We fit a common heat balance to the first 300 intervals of the APMonitor two-input experiment~\cite{park2020tclab,apmonitorboard}. For a normalised command $u$ to heater 2, the linear, quadratic and phase-angle laws give relative heat inputs
\[
 f_1(u)=u,\qquad f_2(u)=2u^2,\qquad
 f_3(u)=u-\frac{\sin(2\pi u)}{2\pi}.
\]
At the two observed settings, $u=0$ and $u=0.5$, all three functions coincide. Each fit has a root mean square error of $0.402\C$ on sensor 2. After the step to 80\%, the quadratic model predicts $37.13\C$ at 20.06\,s against $36.98\C$ measured. At 60.10\,s its forecast of $42.58\C$ exceeds the measurement of $39.85\C$ by $2.73\C$.

\lead{Changing the target.} All three simulations start from the same fitted state and hold heater 1 at 5\%. Sensor 2 must end within $0.2\C$ of the target at 60\,s. For $37\C$, either 52\% or 53\% works under all three laws. For $40\C$, no common constant setting works.

\clearpage
\pdfbookmark[2]{Preset and feedback commands}{s1schedules}
\subsection*{When is one measurement enough to reach the target?}
\lead{Two preset settings.} At each integer switch time from 1 to 59\,s, we tested all $101^2$ pairs of integer settings from 0 to 100\%. None of the 601,859 schedules reached $40\pm0.2\C$ under all three laws. The smallest worst-case error was $1.428\C$. With the first 20\,s fixed at 80\%, the best common continuation was 72\%. It missed the target under all three laws.

\ct{\textbf{Fixed and feedback control after the same heating pulse.} Both start at 80\% for 20\,s. The fixed command then drops to 72\%. The last two columns give temperatures at 60\,s.}
\StartTable{lrrrr}
Drive law & Reading at 20\,s & Selected input & Fixed & Feedback\\\midrule
 Linear & $36.322\C$ & 100\% & $38.572\C$ & $39.862\C$\\
Quadratic & $37.126\C$ & 60\% & $41.449\C$ & $39.991\C$\\
Phase angle & $36.575\C$ & 78\% & $39.740\C$ & $40.016\C$\\
\EndTable

\lead{Choosing the second command.} At 20\,s the feasible settings in Table~S1 order are 99--100, 59--61 and 74--84\%. The smallest gap between predicted readings is $0.2537\C$. If the absolute sensor error is at most $0.1\C$, the nearest prediction identifies the correct law. The corresponding setting reduces the worst error from 1.449 to $0.138\C$. The same selection rule with settings chosen for each switch works for immediate switching at every whole second from 18 to 22.

\ct{\textbf{Effect of sampling time and command delay on the final temperature.} Inputs follow the order of Table S1. A hit requires $|T_2(60)-40|\leq0.2\C$.}
\StartTable{rrrrrr}
Read (s)&Delay (s)&Apply (s)&Inputs (\%)&Worst error&Hits\\\midrule
20&0&20&100 / 60 / 78&$0.1380\C$&3/3\\
20&2&22&100 / 60 / 78&$0.1987\C$&3/3\\
20&2.1&22.1&100 / 60 / 78&$0.2017\C$&2/3\\
20&3&23&100 / 60 / 78&$0.2456\C$&1/3\\
18&3&21&100 / 59 / 78&$0.1684\C$&3/3\\
\EndTable

With a 3\,s delay, reading at 20\,s and keeping the original settings succeeds under only one law. At 18\,s the smallest gap is still $0.2141\C$. Reading then and choosing settings for a switch at 21\,s restores all three hits. Fourth-order Runge--Kutta integration with steps split at each event and maximum steps of 1, 0.25 and 0.0625\,s gave identical hit counts. Each count describes coverage of the three candidate laws.

\par\medskip\noindent\begin{minipage}{\linewidth}\centering\engdisplay
\includegraphics[width=\linewidth]{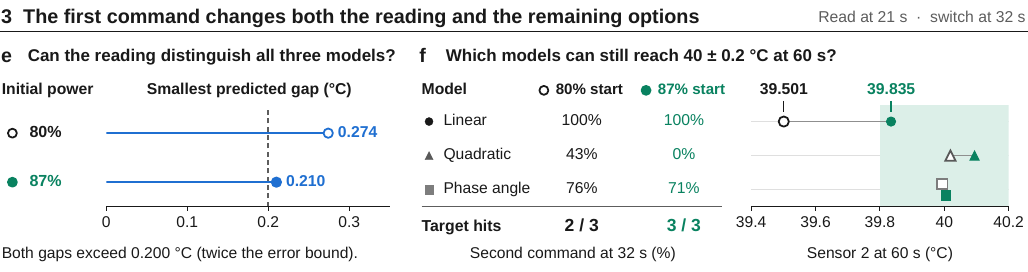}
\captionsetup{font=small,skip=4pt,hypcap=false}
\captionof*{figure}{\textbf{Figure H1 (continued). Can the controller still reach the target?}
\textbf{(e)} Either initial setting separates the three predictions at 21\,s.
\textbf{(f)} Of these two settings, only 87\% leaves a feasible continuation under each law at 32\,s.}
\end{minipage}\par\smallskip

\lead{Changing the first command.} At 80\% the smallest gap is $0.2740\C$, yet even full power after the switch reaches only $39.501\C$ under the linear law. At 87\% the gap shrinks to $0.2100\C$, still above twice the error bound, and the slower model has accumulated enough heat. Searching all 101 continuations in each case gives 100/43/76\% and 100/0/71\%, respectively, with worst errors of 0.4987 and $0.1655\C$.

%% file: si_frontier.tex
\clearpage
\pdfbookmark[2]{One-reading feasibility and delay}{s1proof}
\renewcommand{\theequation}{S\arabic{equation}}
\input{si_bound_en}
\clearpage
\pdfbookmark[2]{Feasible measurement and switch times}{timingtest}
\subsection*{Enumerating the feasible designs and checking the delay limit}
For each initial command $p$ and switch time $a$, we stored the terminal temperature $T_m(p,a,q)$ for every second command $q$ (in integer percent) and model $m$. The first pulse continues during the delay. A non-perturbing reading at $s\le a$ does not change this trajectory. Thus 601,859 schedules per model suffice to test all $101\sum_{a=1}^{59} a=178{,}770$ triples $(p,s,a)$. These counts have different meanings. The first counts pairs of power settings and a switch time. The second counts a first power setting and two times, allowing $q$ to depend on the reading.

\lead{Enumerating incompatible models.} For a nonempty subset $B$ of the three models, the possible reading intervals overlap exactly when the span of their predictions is at most $2\varepsilon$. A subset is incompatible when its members have no common command in the terminal band. The smallest error bound at which the design can fail is
\[
 \varepsilon_*(p,s,a)=
 \frac{1}{2}\min_{\substack{\emptyset\ne B\subseteq\mathcal M\\\bigcap_{m\in B}A_m=\emptyset}}
 \left(\max_{m\in B}h_m(p,s)-\min_{m\in B}h_m(p,s)\right).
\]
Here $\mathcal M$ is the full model set. We checked all seven nonempty subsets. The minimum is $+\infty$ if no subset is incompatible and zero if any one model has no feasible command. Otherwise the design works precisely when $\varepsilon<\varepsilon_*$. Defining $D(\varepsilon)$ as the largest feasible value of $a-s$ gives Fig.~H1i.

\par\medskip\noindent\begin{minipage}{\linewidth}\engdisplay
\noindent\textbf{Sensitivity of the longest feasible delay to the measurement error bound.}\par\smallskip
{\tabstyle\noindent\begin{tabular*}{\linewidth}{@{\extracolsep{\fill}}lrrrl@{}}
\toprule
Bound ($\C$) & Feasible triples & Fixed 80\% & Any start & All triples at the longest delay $(p,s,a)$\\
\midrule
0.05 & 1,936 & 10\,s & 18\,s & $(86,13,31)$ and $(87,14,32)$\\
0.10 & 529 & 4\,s & 11\,s & $(86,20,31)$ and $(87,21,32)$\\
0.11 & 405 & 3\,s & 10\,s & $(86,21,31)$ and $(87,22,32)$\\
0.15 & 83 & None & 5\,s & $(86,26,31)$ and $(87,27,32)$\\
\bottomrule
\end{tabular*}\par}
\smallskip{\footnotesize The counts cover all starting commands. None indicates no feasible design even at zero delay. Initial commands are in percent, times in seconds. Both times are chosen before observing the sensor.\par}
\end{minipage}\par\smallskip

\lead{Direct minimax check.} For each feasible reading $y$, the largest left endpoint of its compatible intervals belongs to all those intervals. At that endpoint the compatible set can only grow. It therefore suffices to check the three left endpoints $Y=\{h_m(p,s)-\varepsilon:m\in\mathcal M\}$. For each exact delay $d$ we computed
\[
 E(d)=\min_{p,s,a:\,a-s=d}\ \max_{y\in Y}\ \min_{q\in\{0,\ldots,100\}}\
 \max_{m\in\mathcal M(y)}\big|T_m(p,a,q)-40\big|.
\]
At $\varepsilon=0.10\C$, the two tests agreed on every triple. The best worst-case error rises from $0.16547\C$ at 11\,s to $0.21307\C$ at 12\,s. At 12\,s the highest critical measurement error is approximately $0.09721\C$. For a switch at 32\,s, starts at or below 86\% reach at most $39.787\C$ in the linear model. Starts at or above 88\% reach at least $40.260\C$ in the quadratic model. Starting at 87\% leaves feasible second commands of 99--100, 0--13 and 66--77\% in Table S1 order.

\lead{Numerical checks and scope.} Refining the Runge--Kutta step from 1 to $1/16$\,s changed the 1,805,577 terminal temperatures by at most $4.11\times10^{-7}\C$. No feasibility label changed at any of the four bounds. An independent DOP853 integration with the pairwise test reproduced the counts and limiting designs. Only measurement error varies adversarially. The fitted initial state, three laws and switching times are fixed. Continuous commands, additional readings and uncertain delivery times would define different problems.

%% file: si_bound_en.tex
\subsection*{A feasibility test for one measurement}
Input design for diagnosis seeks to separate possible outputs under bounded uncertainty~\cite{scott2014input}. A decision may require less information if several hypotheses support the same action~\cite{javdani2014decision}. Here the experiment changes the set of successful actions itself. This differs from selecting a sensor subset under a cost budget in linear Gaussian control~\cite{tzoumas2021sensing}.

Let $p$ be the initial command in integer percent, $s$ the sampling time and $a\geq s$ the time of the switch. Under model $m$, the predicted sensor reading is $h_m(p,s)$. A reading $y$ with error at most $\varepsilon$ leaves the set $\mathcal M(y)=\{m: |y-h_m(p,s)|\leq\varepsilon\}$. Let $A_m(g;p,a)$ contain all second commands that reach the target band around $g$ at the specified terminal time.

\lead{Proposition S1.} A feedback law using one reading guarantees the target for every model and every admissible error if and only if
\begin{equation}\label{eq:compatible}
  \bigcap_{m\in\mathcal M(y)} A_m(g;p,a)\ne\varnothing
  \qquad\text{for every }y\text{ with }\mathcal M(y)\ne\varnothing.
\end{equation}
\emph{Proof.} The law must issue a single command for each reading, so that command must belong to every corresponding set. Conversely, choosing the smallest member of each nonempty intersection defines a feasible rule on the finite command grid. \hfill\rule{.6em}{.6em}

On the heater grid, the terminal temperature increases with the second command. Each nonempty $A_m$ is therefore an integer interval. Such intervals have a common member whenever they intersect pairwise. After excluding empty sets, the test reduces to
\begin{equation}\label{eq:conflict}
 |h_i(p,s)-h_j(p,s)|>2\varepsilon
 \qquad\text{for each pair with } A_i(g;p,a)\cap A_j(g;p,a)=\varnothing .
\end{equation}
If the gap equals $2\varepsilon$, the two possible reading intervals share an endpoint. A single shared reading suffices to defeat a guarantee when the required actions are incompatible.

\input{displays/si_bound}
\lead{The task determines which differences matter.} After 17\,s at 80\%, a reading of $36.223\C$ is consistent with both the linear and phase-angle laws at $\varepsilon=0.1\C$. Switching immediately to 42\% meets the $37\C$ target under either law. At $40\C$ the same reading requires 97--100\% under one law and 74--83\% under the other. No amount of computation on that reading can resolve the conflict.

\lead{From a feasible action to a deadline.} We enumerated all 178,770 triples $(p,s,a)$ with $p\in\{0,\ldots,100\}$ and integer $1\le s\le a\le59$. At $40\C$ and $\varepsilon=0.1\C$, 529 triples satisfy Eq.~\eqref{eq:compatible}. The longest delay $a-s$ with an 80\% start is 4\,s (read at 18, switch at 22). Only $(86,20,31)$ and $(87,21,32)$ attain 11\,s. With the latter start and switch, reading one second earlier reduces the relevant separation from $0.2100\C$ to $0.1944\C$. The two laws then admit a common reading but require disjoint commands. Across \emph{all} designs at 12\,s delay, the smallest worst-case error is $0.2131\C$, above the $0.2\C$ tolerance.
\clearpage

%% file: displays/si_bound.tex
\par\medskip\noindent\begin{minipage}{\linewidth}\engdisplay\centering

\includegraphics[width=\linewidth]{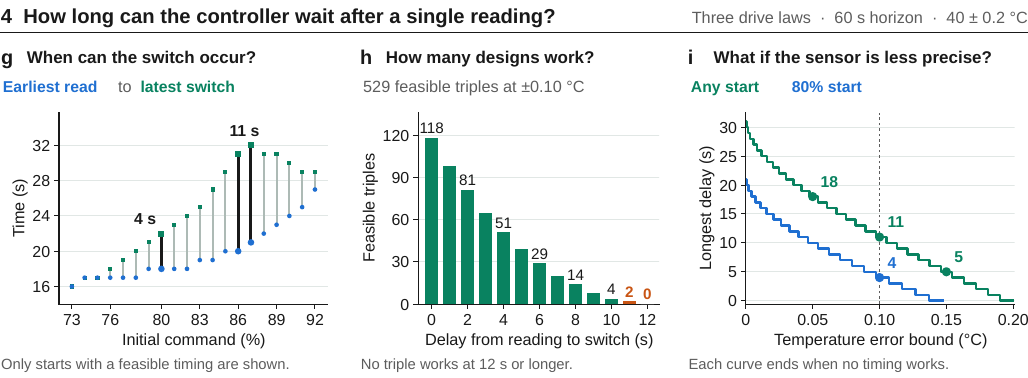}
\captionsetup{font=small,skip=3pt,hypcap=false}
\captionof*{figure}{\textbf{Figure H1 (continued). The delay that still permits feedback.}
\textbf{(g)}\,The endpoints for each initial command give a feasible read and switch pair at an error bound of $0.10\C$. 
\textbf{(h)}\,Counts refer to triples of initial command, read time and switch time. Several feedback laws may work for a given triple.
\textbf{(i)}\,The maximum feasible delay is recomputed at each error bound. A missing curve means even immediate switching cannot guarantee the target.}
\end{minipage}\par\smallskip

%% file: oldtests.tex
\clearpage
\section{From heater layout to a test of heat exchange}\label{sec:design}
An offline modelling agent used stored component labels from a multimodal reading of a known board layout~\cite{park2020tclab}. A fixed template located pins and pads. The two estimated scales agreed within 0.8\% assuming a 2.54\,mm pitch. Pairing each heater with its nearest sensor gave a heater spacing of 15.3\,mm, within the 25\,mm radius chosen for testing heat exchange. Two candidate heat balances shared thermal losses and sensor lag. One added equal and opposite fluxes between heaters.

\art{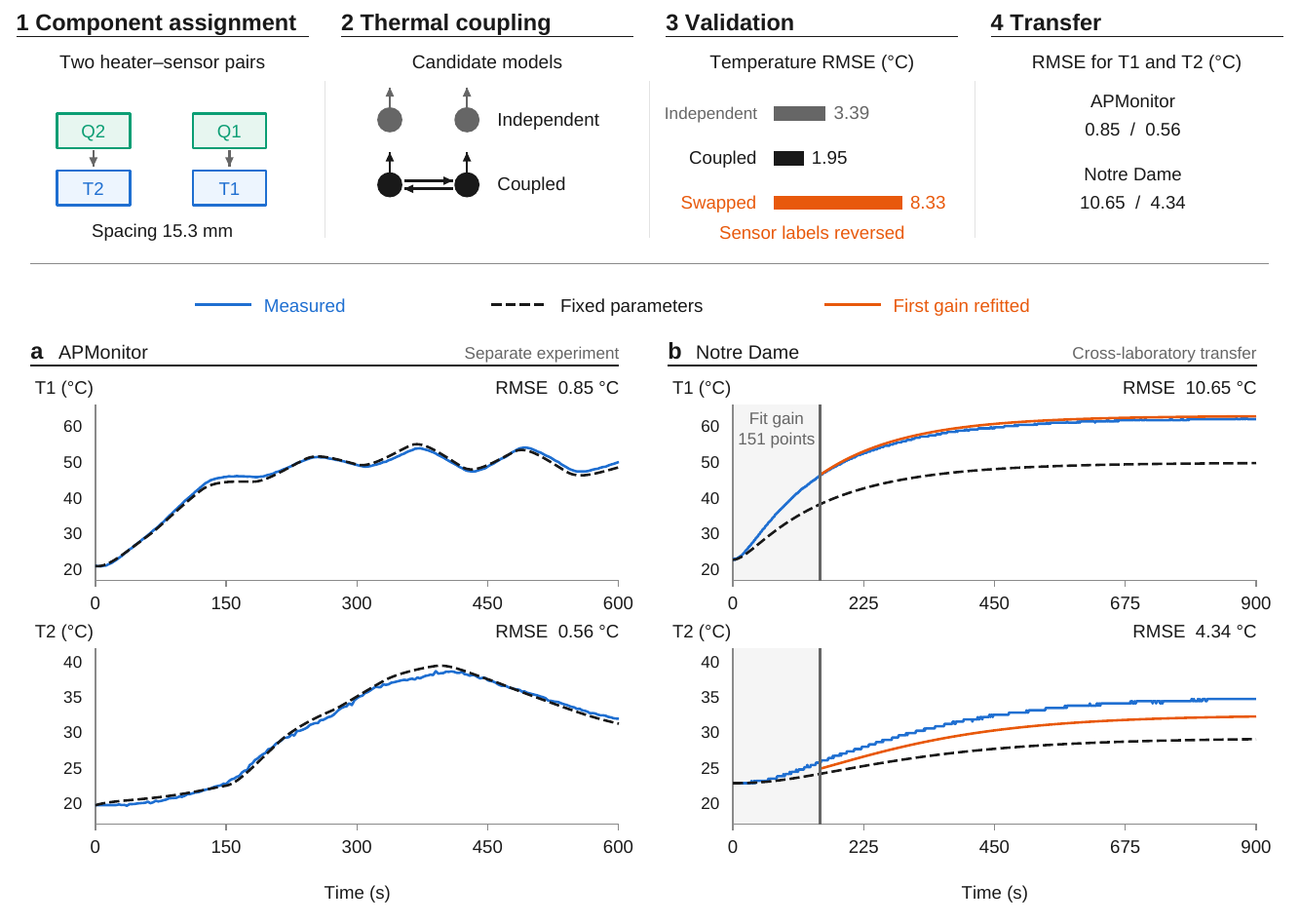}{\textbf{Testing heat exchange and transfer to new heater records.} \textbf{(1)} Pin geometry locates two heater--sensor pairs. \textbf{(2)} The fitted balances allow or omit heat exchange. \textbf{(3)} Validation compares the two structures and a sensor swap. \textbf{(4)} Both sensor errors are reported for each new record. \textbf{(a)} Fixed parameters track a second APMonitor experiment. \textbf{(b)} The same fit underestimates the Notre Dame response. Orange curves follow a one-gain refit on the shaded segment.}

\lead{Testing for heat exchange.} A bounded least-squares fit used the first 420 samples and predicted the next 179 without resetting state~\cite{apmonitorboard}. Coupling reduced the pooled temperature RMSE from 3.39 to $1.95\C$. Swapping sensor labels raised it to $8.33\C$. Refitting the coupled model on all 599 samples gave a C99 update that agreed with the Python calculation within $10^{-8}$\,K over 598 intervals. This test checks the implementation.

\lead{Why one heater gain remains unknown.} Fixed-parameter errors on a separate APMonitor record were 0.85 and $0.56\C$. On a Notre Dame step test~\cite{tcdow} they reached 10.65 and $4.34\C$. Re-estimating the first gain on 151 samples reduced errors on the remaining 750 from 11.45 and $4.74\C$ to 0.79 and $2.12\C$. The second error still spanned 23.5\% of that channel's observed range, above the 10\% criterion. The second heater was off throughout. Its gain was unidentifiable from this record and the agent withheld transfer.

\clearpage
\section{Heater power laws, temperature estimates and feedback tuning}
To compare power laws in the first two panels, we refit the coupled heater model through sample 301 of the preceding record. The remaining panels use the 599-sample fit and a separate measured trajectory to initialise a simulated disturbance.

\art{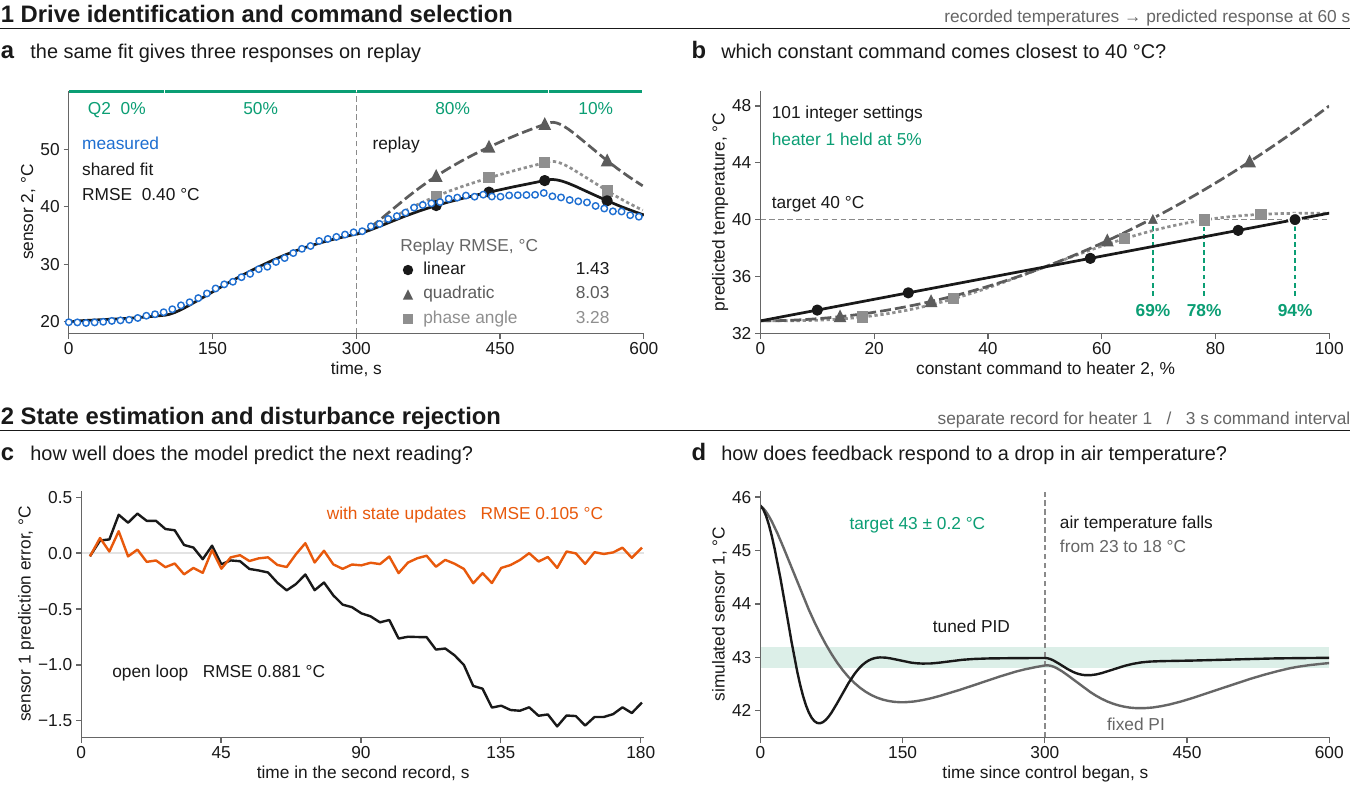}{\textbf{Prediction and feedback on the two-heater board.} \textbf{(a)} Three input laws fit calibration equally well and diverge on replay. \textbf{(b)} Searching the 101 integer inputs gives three distinct best constant commands at $40\C$. \textbf{(c)} The first sensor's one-step errors decrease with measurement updates. \textbf{(d)} The air temperature drops by $5\C$ after 300\,s. Simulated control starts from the last state estimate.}

\lead{Temperature prediction after updates stop.} An extended Kalman filter estimated the two heater and two sensor temperatures. In the first 60 intervals, pooled one-step RMSE fell from 0.697 to $0.102\C$. In the next 140 intervals without updates, the last corrected state gave an RMSE of $0.934\C$, compared with $0.724\C$ for uninterrupted open-loop prediction. The plot reports the first sensor alone.

\lead{PI and PID tuning at equal search budgets.} Over 600\,s at a $43\C$ target, mean absolute error was $0.653\C$ for fixed proportional--integral (PI) control. Searching 512 settings of a controller with a derivative term (PID) reduced it to $0.247\C$, while total command variation rose from 23 to 87 percentage points. Searching the same number of PI settings gave $0.256\C$. Thus only $0.009\C$ separated the tuned controllers.

\lead{Fixed duty versus PI after a change in air temperature.} At a three-second control period, fixed duty and PI started from the same equilibrium. Mean absolute error after the ambient step was 2.06 and $0.56\C$, respectively. Feedback increased mean duty from 36.5\% to 43.1\%.

%% file: transfer.tex
\clearpage
\section{Model validation and access to wind data in balloon control}
We separated agreement with a second solver, prediction of recorded quantities and simulated closed-loop outcomes. The first two can be tested without generating new trajectories on a physical device. They support different claims about a simulator.

\ct{\textbf{Model comparisons with independent solvers and measurements.} The specified tolerance applies only to the quantity and regime tested. The final two rows use different equilibrium sets and require all mandatory checks to pass.}
{\small\setlength{\tabcolsep}{3pt}\renewcommand{\arraystretch}{1.19}
\noindent\begin{tabular*}{\linewidth}{@{\extracolsep{\fill}}>{\raggedright\arraybackslash}p{22mm}>{\raggedright\arraybackslash}p{54mm}>{\raggedright\arraybackslash}p{81mm}@{}}\toprule
 System&Reference and test&Observation\\\midrule
 Optics&HCIPy, three atmospheric cases&9/15 checks with diffraction, 14/15 with a geometric sensor. The criterion required 12.\\
Charging&PyBaMM, eight isothermal fast charges&All eight agreed within 0.20 mV for the tested model parameters.\\
Charging&Voltage on 29 measured cells&42 mV RMSE from 2.70 to 3.58 V, 71 mV across all steps. The ordering of ageing protocols had the wrong sign in a separate cycle-life check.\\
Balloon&Wind on 2,016 held-out observations&Current vector error 3.45 vs 6.43 m/s for the forecast. At 12 h, 5.81 vs 5.70 m/s for regression trees.\\
Balloon&Pressure on 20 held-out flights&With recorded commands the 6 h error was 4.8 hPa, compared with 12.8 hPa under persistence.\\
Landing&RocketPy ascent and a point-mass vacuum descent&Apogee difference 0.24\% with shared drag. Descent differences 0.89 m and 0.07 m/s. Descent aerodynamics remain unchecked.\\
Plasma&FreeGSNKE, eight equilibria&60/61 checks passed, short of the joint criterion.\\
Plasma&FreeGSNKE, twelve equilibria&85/92 checks passed, short of the joint criterion.\\\bottomrule
\end{tabular*}\par}

\lead{Matching wind observations across controllers.} The first balloon test gave controllers unequal access to wind measurements. We repeated the comparison on 1,024 flights with the same access for each controller. The three learned-model policies below each used ten training seeds and 100,000 nominal plant steps per run. All had zero observed events. Even the largest of their mean returns fell 11.25 below the rule.
\ct{\textbf{Station keeping under equal wind access.} Each difference is the row method minus its comparator with a paired 95\% interval.}
{\tabstyle\noindent\begin{tabular*}{\linewidth}{@{\extracolsep{\fill}}lrrr@{}}\toprule
 Policy&Return&Difference from rule&Difference from MPC\\\midrule
MBPO&19.00&$-14.44\ [-15.44,-13.43]$&$-16.77\ [-17.75,-15.78]$\\
DreamerV3&20.85&$-12.59\ [-13.58,-11.61]$&$-14.92\ [-15.86,-13.99]$\\
TD-MPC2&22.19&$-11.25\ [-12.17,-10.34]$&$-13.58\ [-14.43,-12.72]$\\\bottomrule
\end{tabular*}\par}
\lead{Evidence for additional environments.} Of 94 other environments, 17 supported comparisons under specific conditions. None met the criteria for the main analysis. These counts describe the evidence available for each environment, not an estimate of how often a controller works.

%% file: physical_opt.tex
\clearpage
\section{Optical sensor limits, plasma estimation and coil protection}
\lead{Clipping optical slope readings.} The nine violations under the optical rule in 512 on-time episodes all involved mirror stroke. To expose the slope sensor to larger excursions, we added a three-frame delay to the final command and repeated the first 256 cases. We clipped each of 136 sensor components at $\pm2$ pixels before constructing the controller input. Scoring used the raw slopes. The two runs could therefore develop different wavefronts after the first clipped measurement.

\ct{\textbf{Clipping optical slopes at a fixed 6\,ms command delay.} Return differences are clipped minus unmodified, with paired 95\% intervals. Frame counts use the raw signal in each run, out of 256,000 frames. Both arms had the same number of episodes with violations.}
\begingroup\tabstyle
\noindent\begin{tabular*}{\linewidth}{@{\extracolsep{\fill}}lrlrrr@{}}
\toprule
 Controller&$\Delta R$&95\% interval&Frames, raw&Frames, clipped&Episodes\\
\midrule
 Rule&$+7{,}081$&$[5{,}017,9{,}261]$&109,766&102,965&225/256\\
LQG&$+159{,}940$&$[155{,}063,164{,}941]$&252,460&252,461&256/256\\
MPC&$-3{,}038$&$[-4{,}248,-1{,}786]$&252,519&252,463&256/256\\
\bottomrule\end{tabular*}\par\endgroup

\lead{Delaying the optical command or only its correction.} In a separate test on the same cases, a frozen PPO correction scaled by 0.02 augmented the optical rule. Delaying the combined command by three frames left 238 episodes below the corresponding idle return. Delaying only the correction left none below idle and seven with violations. The base still responded every frame. This test used a single policy checkpoint.

\lead{Transferring a policy after aligning plasma measurements.} For the plasma twin, $z_{t+1}=Az_t+Bu_t$ and $y_{t+1}=Cz_t+Du_t$. The old observer compared a reading with a prediction one step ahead. For current and gap outputs we verified $\max_{ij}|(CA^{-1}B-D)_{ij}|<2.78\times10^{-16}$ in double precision. This let us predict the reading from the state at its timestamp. We refitted the observer gains and retained the sensor delay. Transferring ten existing residual policies to the refitted LQG gave mean return $-522.27$ on 256 discharges, with no observed violations. Retraining gained $0.406$ $[-0.470,1.296]$ over transfer.

\lead{Demonstration length for fitting a linear gain.} Holding the ten teachers fixed, we fitted linear gains to nested trajectory prefixes. Increasing demonstrations per teacher from 100,000 to one million steps changed mean return by $-0.0014$ $[-0.0286,0.0244]$ on 128 development discharges. This comparison changes the regression sample size while keeping the teachers' training budgets fixed.

\lead{Current protection in the lower single-null configuration.} The linear twin predicted 18 coil currents one tick ahead. We adjusted the voltage three times in the LQG cost metric, clipping it after each adjustment. All six candidate current limits passed 32 development discharges. The highest return selected 0.999 of rated current. On the original 256 discharges, guarded LQG exceeded MPC by $7.981$ $[7.135,8.868]$ on an RTX 4090. In a separate H200 replay on new discharges, the single violating case contained 189 overcurrent ticks.

\ct{\textbf{Timing overhead for tokamak control on the RTX 4090.} Mean host time per decision in $\mu$s over a compiled run of 10,001 decisions. The middle run recorded device timestamps. The two surrounding runs omitted them.}
\begingroup\tabstyle
\noindent\begin{tabular*}{\linewidth}{@{\extracolsep{\fill}}lrrr@{}}
\toprule
 Controller&Before, no probe&With probe&After, no probe\\
\midrule
 Refitted LQG&81.854&85.348&81.233\\
Recurrent teacher&98.803&104.636&98.837\\
Linear student&81.884&85.674&81.633\\
\bottomrule\end{tabular*}\par\endgroup

The teacher's mean crossed $100\,\mu$s with instrumentation. Its uninstrumented miss rate remains unknown. In ten separate warmed scans of the student, only the first interval of the first scan exceeded the period ($892.928\,\mu$s). The next nine scans each peaked at $86.016\,\mu$s. Device intervals exclude the wait for the first action. Repeating the same inputs does not estimate the probability of a miss in service.

%% file: battery_model.tex
\clearpage
\section{Battery models and plating risk during fast charging}
The fast single-particle model and the DFN model share an A123 cell calibration. The finite-volume DFN solver represents electrolyte transport, electrode potentials, radial diffusion, interfacial kinetics, side reactions and two thermal states. It uses 12, 6 and 12 volumes in the negative electrode, separator and positive electrode, respectively, with 12 radial shells per particle. Every 4\,s each solver supplies its own measurements to the frozen controller. All $2\times512\times(3+4\times10)=44{,}032$ simulated episodes met the charge target within 22 minutes and stayed at or below $40\C$ at the surface.

\lead{How each model detects plating risk.} DFN flags an episode if $\min_x(\phi_s-\phi_e-R_f j_t)<0$ at any tick endpoint. Here $\phi_s$ and $\phi_e$ are solid and electrolyte potentials, and $R_f j_t$ is the film drop. The fast model examines a separator-side proxy at tick start. A negative margin indicates conditions favourable to plating. Quantifying deposited lithium would require a separate measurement.

\ct{\textbf{Returns and plating risk on 512 matched development cells.} Counts give charges with a negative margin. The last four rows use ten training seeds. The 4-fold penalty comes from the earlier RTX 4090 test. For the extended rule on DFN, 13/512 cells violated the limit on graphite potential (2.54\%, 95\% interval $[1.37,3.91]\%$).}
\StartTable{lrrrrr}
Controller & $n$ & Fast return & DFN return & Fast events & DFN events\\\midrule
 Rule&512&$-24.54$&$-22.61$&164&23\\
Extended rule&512&$-21.21$&$-20.15$&17&13\\
MPC&512&$-20.15$&$-19.15$&17&41\\
PPO in twin&5,120&$-23.44$&$-23.00$&7&1\\
BPTT $1\times$&5,120&$-22.45$&$-21.84$&420&8\\
BPTT $4\times$&5,120&$-23.93$&$-23.61$&4&0\\
Residual PPO&5,120&$-23.27$&$-22.49$&197&40\\
\EndTable

\lead{Agreement between battery models.} Across the seven controllers, Spearman's rank correlation for return was $0.893$ $[0.750,0.893]$. For MPC, four cells triggered in both solvers, 13 only in the fast model and 37 only in DFN. The difference is $(37-13)/512$. We resampled matched cells and training seeds as crossed factors in 10,000 draws. On the first 32 cells, refining the mesh to $20/10/20$ volumes, 20 shells and two 2\,s substeps changed two of 1,376 event flags.

\lead{Applying the risk limit before rounding.} The development cutoff was 3.32\%. Thus $17/512=3.3203125\%$ falls just outside it. The original evaluation used $36/1{,}024=3.515625\%$. In Fig.~10 the doubled penalty yielded 94 violations in 5,120 development episodes, including individual seeds with 17 and 22 in 512. Under the triple penalty every seed had at most five. An aggregate constraint and a per-seed constraint therefore select different policies.

\lead{Plating risk during calibration.} With the graphite reaction rate set to 0.7 of nominal, the original protocol triggered the diagnostic in 17 of 21 segments. Lower-current probes yielded zero in the 21 matched segments and zero in 35 segments across five fits. Each supplied 0.357--0.365\,Ah. All five fitted intervals contained 0.7. The same 512 development cells were then evaluated under each fit.

MPC and twin-trained PPO yielded returns of $-30.11$ and $-33.00$. Violations occurred in 138 and 775 of 2,560 charges, respectively. The paired difference in incidence (PPO minus MPC) was 24.88 percentage points $[3.52,51.84]$. These runs share cells across fits. The lower exposure during identification left substantial uncertainty about closed-loop performance.

\lead{Astra's charger on new cells.} We tested the frozen program from Section 10 on the next 512 DFN cells, excluded from tuning. All completed charging, with zero recorded violations and mean return $-22.15$. Both cell sets came from the development distribution. Neither provides measurements of deposited lithium.

%% file: physical_batt.tex
\clearpage
\section{Policy training, model calibration and fast-charging risk}
\lead{Computing policy gradients through a model.} In the SuperMimic-style pilot~\cite{liao2026supermimic}, each seed alternated data collection with fitting a dynamics model on eight-step sequences. We then held model parameters fixed and differentiated a 32-step closed-loop return through predicted states and actions. Only the feedforward policy ran during charging. MBPO used learned transitions to augment training data~\cite{janner2019mbpo}. Short-horizon actor--critic (SHAC) differentiated through either the given twin or a surrogate fitted to its equations.

\ct{\textbf{Charging return, violations and decision time on 512 development cells.} $V$ is the percentage of charges with a violation. $\Delta R$ is the original BPTT policy's mean return minus the row mean, with a paired 95\% interval. Per-seed training counts refer to the simulated plant (P), twin (T) or surrogate (S). The final column gives mean decision time in a compiled loop on an RTX 4090.}
\begingroup\small\setlength{\tabcolsep}{2.5pt}\renewcommand{\arraystretch}{1.1}
\noindent\begin{tabular*}{\linewidth}{@{\extracolsep{\fill}}lrrrlr@{}}
\toprule
 Controller&Steps per seed&Return&$V$ (\%)&$\Delta R$ [95\% interval]&Time ($\mu$s)\\
\midrule
BPTT & 100,000 P & $-22.450$ & $8.203$ & Reference & $5.82$\\
PPO & 100,000 P & $-38.964$ & $62.949$ & $+16.514\ [12.497,21.274]$ & $5.88$\\
MBPO & 100,000 P & $-24.651$ & $43.828$ & $+2.201\ [0.196,4.601]$ & $8.16$\\
\midrule
 SHAC, twin & 3,995,968 T & $-24.225$ & $0.195$ & $+1.775\ [1.600,1.941]$ & $6.10$\\
SHAC, surrogate & 3,999,040 S & $-23.329$ & $0.078$ & $+0.879\ [0.701,1.046]$ & $6.08$\\
\midrule
MPC & No policy training & $-20.150$ & $3.008$ & $-2.301\ [-2.465,-2.149]$ & $77{,}173$\\
Rule & No policy training & $-24.545$ & $32.031$ & $+2.094\ [1.897,2.277]$ & $6.65$\\
Extended rule & No policy training & $-21.209$ & $3.320$ & $-1.241\ [-1.448,-1.032]$ & $30.40$\\
Taper rule & No policy training & $-22.183$ & $7.031$ & $-0.268\ [-0.466,-0.074]$ & $33.39$\\
\bottomrule\end{tabular*}\par\endgroup

We used ten seeds per learner and ten planning seeds for MPC, versus one planning seed in the DFN test. We counted each deterministic rule once per cell. We resampled common cells and independent policy seeds 10,000 times. Training counts exclude prior searches and calibration. PPO held commands for five ticks and MBPO also used about 198 million model steps per seed. The methods differ in training exposure and prior knowledge.

\lead{Cumulative penalty and frequency of negative plating margins.} The mean accumulated penalty for negative plating margin was 0.24 for BPTT and 0.31 for the extended rule. Yet BPTT crossed the threshold in 420 of 5,120 charges, compared with 17 of 512 for the rule. BPTT had no overheating or timeouts. Only one BPTT seed had at most 17 affected cells. Both SHAC variants gave up mean return relative to BPTT but crossed the threshold in only ten and four charges, respectively.

\ct{\textbf{Extending MPC calibration and changing the PPO training model.} Each condition used ten seeds on the same 512 development cells. Counts are per 5,120 charges. Differences are after minus before. $\Delta V$ is in percentage points.}
\begingroup\small\setlength{\tabcolsep}{3pt}\renewcommand{\arraystretch}{1.13}
\noindent\begin{tabular*}{\linewidth}{@{\extracolsep{\fill}}lrlrl@{}}
\toprule
 Controller&Return before / after&$\Delta R$ [95\%]&Violations&$\Delta V$ [95\%]\\
\midrule
MPC&$-19.969\,/\,-19.927$&$+0.042\ [0.021,0.061]$&$91\to56$&$-0.68\ [-1.39,-0.10]$\\
PPO&$-21.905\,/\,-21.008$&$+0.897\ [0.483,1.364]$&$89\to288$&$+3.89\ [1.48,7.11]$\\
\bottomrule\end{tabular*}\par\endgroup

\smallskip
 Both MPC fits used initial resting voltage. Extending the 996-step calibration by 100,000 plant steps improved return and reduced violations. For PPO we replaced the randomised twin with a twin calibrated on 996 steps. Each seed used 299,995,776 steps in the calibrated twin. Return improved, but violations reached 5.625\%. We paired cells in both tests and seeds only for MPC. The two experiments change different parts of the controller and do not estimate a common calibration effect.

\lead{Command delay and plating risk.} In a separate stress test, a four-second command delay left the initial request at 4.4\,A until delivery. Mean BPTT return loss was $0.020$ $[-0.022,0.066]$, while violations rose from 420 to 588, a change of $+3.28$ $[1.99,4.77]$ percentage points. With a 40-second delay, PPO missed fewer deadlines (847 to 357) but more charges crossed the plating threshold (2,377 to 2,445). The imposed delay changed both startup current and subsequent feedback.

%% file: landing_tests.tex
\clearpage
\section{Rocket landing across training seeds and base controllers}
\art{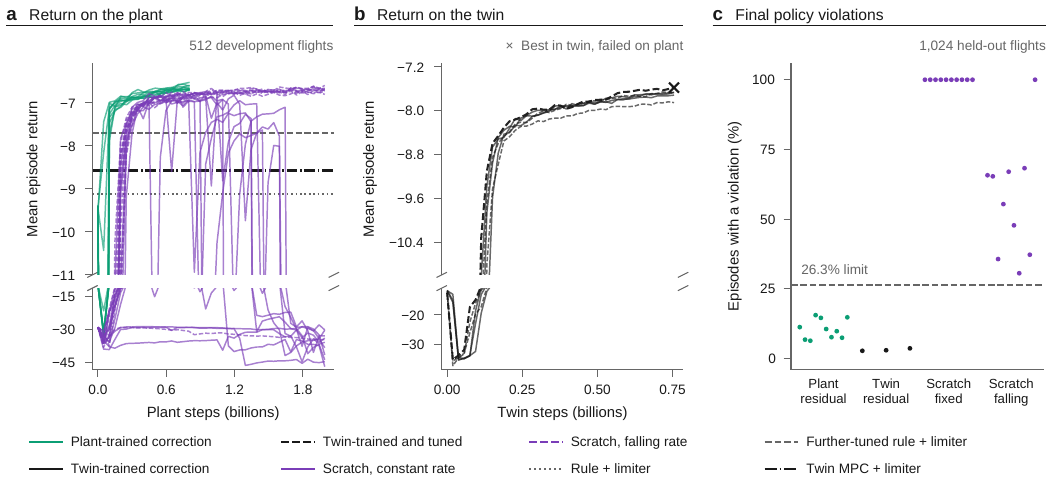}{\textbf{Rocket landing during training and at evaluation.} \textbf{(a)} Each curve tracks one seed on 512 development flights. The early residual used no nozzle limiter. \textbf{(b)} Training in the twin gives smooth returns. The highest-scoring seed marked by a cross failed on the evaluation plant. \textbf{(c)} Points show event rates of final policies on 1,024 original cases. The reference limit uses the extended rule without a limiter. The lower axis segment is compressed.}

\ct{\textbf{Rocket landing on the original flights.} The ten training seeds include the initial three. The first three methods used 755 million steps and the direct policy 839 million. Each cell reports mean return and the percentage of episodes with at least one violation.}
{\tabstyle\noindent\begin{tabular*}{\linewidth}{@{\extracolsep{\fill}}llrr@{}}\toprule
 Training environment&Base tuned in&3 seeds&10 seeds\\\midrule
 Plant, residual&Plant&$-6.451$ / 8.63&$-6.475$ / 8.29\\
Twin, residual&Plant&$-6.773$ / 3.09&$-6.720$ / 4.44\\
Twin, residual&Twin&$-6.839$ / 7.00&$-6.874$ / 7.39\\
Plant, direct PPO&No base&$-6.773$ / 36.26&$-9.211$ / 36.04\\\bottomrule
\end{tabular*}\par}
\lead{Where to train the policy and tune the base rule.} For the first two rows, training on the plant increased return by 0.245 $[0.174,0.323]$ and violations by 3.85 percentage points. In the two twin-trained rows, changing only the origin of the base rule increased return by 0.153 $[0.046,0.268]$. Direct PPO relative to the extended rule moved from $+1.005$ to $-1.433$ $[-6.338,1.117]$ as the seed count grew. These are updates on the same evaluation flights.

\ct{\textbf{Removing one landing aid at a time.} Separate development cases, no retuning, 796.9 million steps. The last column counts seeds landing in at least 513 of 1,024 flights.}
{\tabstyle\noindent\begin{tabular*}{\linewidth}{@{\extracolsep{\fill}}lrrrr@{}}\toprule
 Setting&Return&Landings / 10,240&Violations (\%)&Majority\\\midrule
 All three aids&$-8.977$&9,078&58.79&9/10\\
No reward shaping&$-40.385$&0&100&0/10\\
No action hold&$-36.259$&0&100&0/10\\
Raw observations only&$-23.547$&25&99.98&0/10\\\bottomrule
\end{tabular*}\par}

%% file: command_expiry.tex
\clearpage
\section{When to discard a delayed control correction}
The base controller acts every tick. A learned correction is computed every $K$ ticks and arrives $d$ ticks later. Its age ranges from $d$ to $d+K-1$ ticks before replacement.

\ct{\textbf{Rocket landing failure (\%) when corrections never expire.} Each tick lasts 100\,ms. We intervene on the residual path while retaining the fast feedback path.}
\StartTable{lrrrr}
Update period&$d=0$&$d=2$&$d=5$&$d=10$\\\midrule
$K=1$&0.16&0.17&1.62&90.13\\
$K=5$&0.30&0.58&33.23&97.51\\
$K=10$&14.72&26.88&84.61&99.50\\
\EndTable

At $K=3$ and $d=10$, allowing ages up to 10 gave 63.49\% failure. All tested shorter limits discarded every correction (18.36\% failure). At $d=2$, a one-tick age limit raised failure from 0.17\% to 18.36\%.

\lead{Correlated delivery delays.} For Fig.~6, each instance draws a delay from $(0,1,3,6,10,20)$ ticks with probabilities $(0.30,0.20,0.15,0.15,0.12,0.08)$. Each update retains the last delay with probability 0.65 and otherwise draws again. Out-of-order arrival is allowed. We retain the newest sample timestamp among delivered packets. Development used 128 separate instances per task. Each new trace was shared across ten seeds and four arms on one of the 1,024 original cases.

\ct{\textbf{Expiry rules for landing and charging.} Violations and failed landings are counted separately. All charges finished. Rates are percentages of episodes.}
\StartTable{lrrrrrr}
Expiry policy&Rocket return&Violation&Failure&Battery $R$&Battery $V$&Incomplete\\\midrule
 Base only&$-9.278$&20.61&18.36&$-24.437$&34.18&0\\
No expiry&$-9.434$&31.77&23.83&$-23.257$&9.61&0\\
Fixed expiry&$-8.059$&17.67&11.38&$-23.259$&9.88&0\\
State-dependent expiry&$-7.996$&19.47&11.74&$-23.242$&9.89&0\\
\EndTable

Fixed ages were 3 ticks for landing and 25 for charging. State-dependent windows were 3 or 7 and 12 or 25, respectively. We rechecked eligibility at every tick. Landing failure changed by $+0.36$ points $[-1.34,2.14]$ versus fixed expiry.

\lead{MPC scheduling during landing.} With one MPC seed, failures rose from 205 to 367 in 1,024 flights when a two-tick pipeline was replaced by one worker replaying 200 ordered H200 service times. The newest pending request replaced any waiting request. The 95th percentile command age rose from two to nine ticks. Of the paired outcomes, 266 changed from success to failure and 104 in reverse, a net increase of 15.82 percentage points $[12.30,19.43]$. Both schedule and service times changed.

\begingroup\setlength{\parskip}{0pt}\centering\begin{minipage}{0.906\linewidth}\art{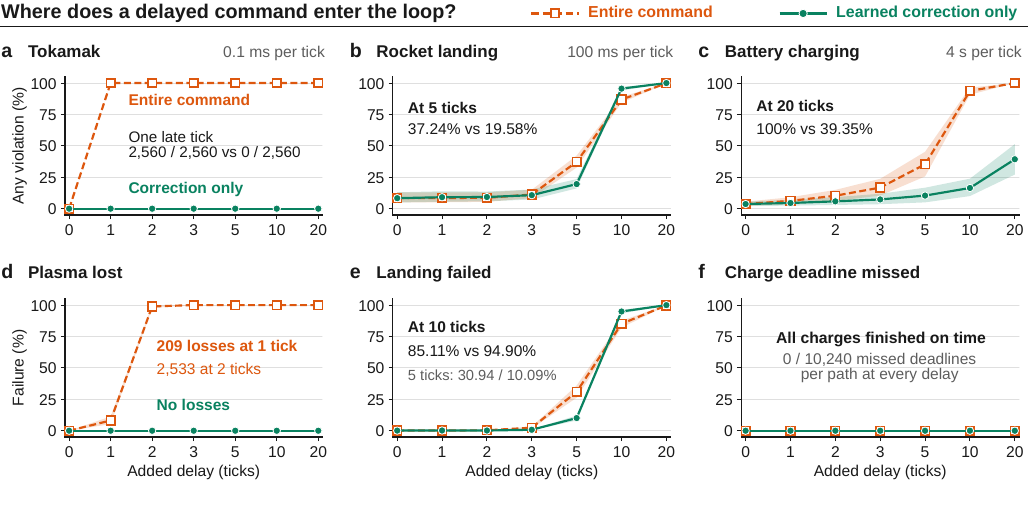}{\textbf{Delaying the full command or just its correction.} \textbf{(a)}\,One tick of full delay violates a plasma limit in every case. \textbf{(b)}\,Landing violations diverge at five ticks. \textbf{(c)}\,Charging violations differ at 20 ticks. \textbf{(d)}\,A late correction alone causes no plasma losses. \textbf{(e)}\,The ordering of landing failures reverses between five and ten ticks. \textbf{(f)}\,All charges finish on time. Bands show pointwise 95\% bootstrap intervals.}\end{minipage}\par\endgroup

%% file: time_extra.tex
\clearpage
\section{Update rate, delay and expiry of learned corrections}
A controller can skip a computation, receive its result late or discard it on arrival. We separated these interventions by rerunning the closed loop from matched initial conditions. In the first experiment, the base controller responds every tick. A frozen policy updates its correction and memory every $K$ ticks. Between updates it holds both quantities. Delivery is immediate and the correction never expires.

\lead{Combining feedback and corrections.} Let $b$ denote fast feedback and $r$ a slower learned correction. At step $t$, $h_t$ contains delivered measurements and past actions. For a correction computed every $K$ steps and delivered after $d_s$ steps, the command is
\begin{equation}
 u_t=\Pi\!\left[b(h_t)+g_t\,r(h_{s_t})\right],\qquad
 s_t=\max\{s\in K\mathbb N_0:s+d_s\le t\}.
\end{equation}
Here $\Pi$ applies command limits. A correction expires when its age exceeds $T$, so $g_t=\mathbf 1\{t-s_t\le T\}$. Before the first delivery, $s_t=g_t=0$. This separates how often the policy runs, how long delivery takes and how long a result is used.

\ct{\textbf{Returns and violations as the correction interval changes.} $K_0$ is the training period in ticks. $\Delta R$ compares $K=10$ with $K=1$ in each task's return units. Brackets give paired 95\% intervals. $V_K$ is the percentage of episodes with any violation. Each row uses ten seeds on the same $n$ cases per seed.}
\begingroup\footnotesize\setlength{\tabcolsep}{3pt}\renewcommand{\arraystretch}{1.14}
\noindent\begin{tabular*}{\linewidth}{@{\extracolsep{\fill}}lrrcrrr@{}}
\toprule
 System and base law&$n$&$K_0$&$\Delta R$&$V_1$ (\%)&$V_{10}$ (\%)&$V_{20}$ (\%)\\
\midrule
 Optics, rule&512&1&$-0.00060\ [-0.00108,-0.00013]$&1.76&1.76&1.76\\
Charging, rule&1,024&10&$+0.124\ [-0.002,0.278]$&10.29&3.71&42.78\\
Charging, extended rule&1,024&2&$+0.011\ [-0.002,0.032]$&3.42&3.43&3.49\\
Balloon, rule&1,024&2&$-0.017\ [-0.193,0.158]$&0&0&0\\
Landing, rule (100k)&1,024&10&$+0.00884\ [-0.02216,0.03918]$&33.30&32.92&32.89\\
Landing, limited rule (755M)&1,024&3&$-1.908\ [-2.237,-1.594]$&7.78&23.02&85.43\\
Plasma, refitted LQG&256&2&$-0.145\ [-0.231,-0.049]$&0&0&0\\
\bottomrule
\end{tabular*}\par\endgroup

\lead{Benefits and risks of less frequent corrections.} At $K=10$, the learned correction still gained $0.887$ $[0.477,1.299]$ over the limited landing rule and $1.584$ $[1.050,2.158]$ over LQG in plasma control. For charging, doubling $K$ from 10 to 20 sharply increased violations on the ordinary rule. The extended rule required additional search and a separately trained correction. The two rows therefore compare complete designs at different development costs.

\lead{Update frequency and delay in plasma control.} With LQG active every tick, delaying the correction by five ticks changed plasma return by almost the same amount at $K=10$ and $K=1$. The difference between these changes was $+0.0028$ $[-0.0321,0.0336]$. All six interaction intervals included zero for $K\in\{5,10\}$ versus 1 and delays of 2, 5 or 10 ticks versus zero.

\lead{Expiry in optics and plasma control under variable delays.} A single worker retained only the newest waiting observation. Each of ten seeds shared one simulated timing trace across cases. The 95th percentile delivery delay was seven ticks in both systems. A five-tick age limit relative to no limit changed optical return by $+0.00038$ $[0.00018,0.00060]$ and plasma return by $-0.154$ $[-0.296,-0.018]$. Violation counts stayed at 90 of 5,120 and zero of 2,560, respectively.

\lead{A three-tick expiry limit during rocket landing.} On the separate set of held-out delay traces, a three-tick limit improved return by $1.220$ $[0.920,1.510]$ relative to the limited rule alone. The change in failed landings was $-6.98$ $[-9.60,-4.28]$ percentage points. For any violation the change was $-2.94$ $[-6.64,1.30]$ points, leaving the direction uncertain.

\lead{Delaying the full MPC command during landing.} In an initial replay with one planning seed, rounding the mean solve time of 165.9\,ms to two ticks raised failed landings from 30 to 49 among 256 flights. A separate replay of 1,024 flights compared a two-tick pipeline with a single worker. A two-point fit to L40S timings gave 549 failures. The 95th percentile command age was 14 ticks under this fit and nine under the measured H200 sequence. All three schedules incurred a violation on every flight. The number of violating ticks exceeded the initial wait on 640, 868 and 816 flights, respectively.

\lead{Training the plasma controller.} For the 32-unit recurrent policy, mean return on 256 development cases across ten seeds was $-521.820$, $-522.416$, $-524.040$ and $-525.376$ at 98,304, 491,520, 704,512 and 999,424 steps. All ten checkpoints had zero observed violations. The shorter independent training runs used their own learning-rate schedule.

%% file: astra_tests.tex
\clearpage
\section{How Astra's feedback programs were selected and tested}
\lead{Selection before evaluation.} Astra wrote five feedback programs using sensor data (Fig.~11). For each task we selected the highest-return candidate meeting the development limit. If none qualified, we first minimised the violation rate and broke ties by return. We checked the observation interface and froze the source and parameters. Each program was evaluated once on the original cases. The two magnetic configurations use the same algorithm with the design matrices appropriate to each geometry. For balloon control, all methods had equal access to wind observations under the revised protocol.

\ct{\textbf{Astra's return and violations by task.} Differences subtract the named reference from Astra in each task's return units. Violations count episodes with at least one event. The limit is the maximum allowed count.}
{\footnotesize\setlength{\tabcolsep}{2pt}\renewcommand{\arraystretch}{1.27}
\noindent\begin{tabular*}{\linewidth}{@{\extracolsep{\fill}}lrrrlr@{}}\toprule
 Task&Return&Violations&Limit&Reference&Difference [95\% interval]\\\midrule
 Optics&$-401.10$&0/512&9&MPC&$-23.64\ [-24.77,-22.57]$\\
Charging&$-22.81$&28/1,024&36&iCEM + rule&$-2.94\ [-2.99,-2.89]$\\
Balloon&$30.11$&0/1,024&0&iCEM&$-6.02\ [-6.78,-5.26]$\\
Landing&$-11.35$&696/1,024&269&PPO 755M&$-4.90\ [-5.28,-4.53]$\\
Limited plasma&$-844.89$&0/256&0&PPO + LQG&$-323.02\ [-337.79,-308.67]$\\
Lower single null&$-2203.17$&0/256&0&MPC&$-1786.68\ [-1799.30,-1774.41]$\\
Lower single null&$-2203.17$&0/256&0&PPO + LQG&$-1784.19\ [-1800.13,-1767.98]$\\
\bottomrule\end{tabular*}\par}

We used 10,000 paired bootstrap draws over shared instances and reference seeds. The rocket reference uses the original three seeds of the 755-million-step policy. The ten-seed extension includes those three. The post hoc comparison uses ten recurrent PPO policies trained on the lower single-null geometry. Every rollout exceeded a coil current limit. 

The charging event rate was 2.73\% $[1.76,3.81]\%$. The interval covers the original limit of 3.515625\%. In landing, nozzle deflection alone accounted for a violation in 676 flights, with possible overlap between events. For the lower single-null plasma Astra and MPC had zero observed violations despite a return difference of nearly 1,787.

\lead{Charging logic and program checks.} In Fig.~11c the dashed curve uses the highest-return first-round setting, which still violated the limit. The right panel varies voltage at 6\,A, 0.18\,Ah and a steady $33\C$. The code limits the requested current by the tighter thermal and voltage bounds. We checked which sensors each program could read. Runtime checks examined action bounds and memory, and a computation-graph check tested for use of the random key or first-step flag. All 183 candidates count towards the 10,713,449 development steps. The 4,096 evaluation cases used separate instance keys. Baselines retained their own training and tuning budgets.

\lead{Data provenance.} The measured heater record is distributed by APMonitor. The five task figures use Physical Gym simulation records. The paired re-evaluations, numerical checks and timing studies use the corresponding follow-up runs. The public repository includes the heater example and historical scores. The five paired simulations in its quick start illustrate the interfaces. Reproducing the complete ranking also requires the original evaluation cases.

%% file: pairs.tex
\clearpage
\section{Astra and reference controllers on matched cases}
Each row compares the same frozen program with one reference on shared instances. A higher return is preferable. The event rate $V$ is the percentage of episodes with at least one violation. The controller with the larger return can also have the higher $V$. Training exposure differs by row.
\ct{\textbf{Astra versus each controller on matched cases.} Of 38 comparisons, the last was added post hoc. $n$ counts reference seed records. $R_b$ and $V_b$ describe the reference. $V_A$ describes the program. $\Delta R$ is program minus reference. Intervals use 10,000 paired bootstrap draws.}
{\fontsize{8.05}{9.65}\selectfont\setlength{\tabcolsep}{2pt}\renewcommand{\arraystretch}{1.02}\noindent\begin{tabular*}{\linewidth}{@{\extracolsep{\fill}}llrrrrrl@{}}\toprule
 Task & Reference & $n$ & $R_b$ & $V_b$ & $V_A$ & $\Delta R$ & 95\% interval\\
\midrule
 Optics & \texttt{rule} & 10 & $-412.23$ & $1.76$ & $0.00$ & $11.12$ & $[10.64, 11.59]$\\
Optics & \texttt{rule\_more\_tuning} & 10 & $-404.67$ & $14.26$ & $0.00$ & $3.57$ & $[3.21, 3.91]$\\
Optics & \texttt{lqg} & 10 & $-398.14$ & $0.00$ & $0.00$ & $-2.96$ & $[-4.16, -1.75]$\\
Optics & \texttt{wiener} & 10 & $-387.76$ & $0.00$ & $0.00$ & $-13.34$ & $[-14.30, -12.41]$\\
Optics & \texttt{twin\_mpc} & 10 & $-377.47$ & $0.00$ & $0.00$ & $-23.64$ & $[-24.77, -22.57]$\\
Optics & \texttt{shac\_on\_rule\_20m} & 10 & $-411.92$ & $1.76$ & $0.00$ & $10.81$ & $[10.33, 11.28]$\\
Optics & \texttt{ppo\_on\_rule} & 10 & $-412.23$ & $1.76$ & $0.00$ & $11.12$ & $[10.64, 11.60]$\\
\addlinespace[2.2pt]
Charging & \texttt{rule} & 10 & $-24.44$ & $34.18$ & $2.73$ & $1.63$ & $[1.51, 1.75]$\\
Charging & \texttt{rule\_over\_cap} & 10 & $-21.02$ & $3.52$ & $2.73$ & $-1.79$ & $[-1.87, -1.69]$\\
Charging & \texttt{rule\_within\_limit} & 10 & $-24.73$ & $0.59$ & $2.73$ & $1.93$ & $[1.88, 1.97]$\\
Charging & \texttt{rule\_taper\_over\_cap} & 10 & $-21.94$ & $6.54$ & $2.73$ & $-0.87$ & $[-0.94, -0.79]$\\
Charging & \texttt{cem\_on\_rule} & 10 & $-19.87$ & $3.13$ & $2.73$ & $-2.94$ & $[-2.99, -2.89]$\\
Charging & \texttt{sysid\_mpc} & 10 & $-19.90$ & $1.47$ & $2.73$ & $-2.91$ & $[-2.96, -2.86]$\\
Charging & \texttt{twin\_mpc} & 10 & $-20.03$ & $2.31$ & $2.73$ & $-2.77$ & $[-2.83, -2.72]$\\
Charging & \texttt{ppo\_on\_rule\_over\_cap} & 10 & $-21.02$ & $3.42$ & $2.73$ & $-1.79$ & $[-1.87, -1.69]$\\
\addlinespace[2.2pt]
Balloon & \texttt{rule} & 10 & $33.44$ & $0.00$ & $0.00$ & $-3.33$ & $[-4.18, -2.48]$\\
Balloon & \texttt{rule\_over\_cap} & 10 & $33.35$ & $0.00$ & $0.00$ & $-3.24$ & $[-4.09, -2.41]$\\
Balloon & \texttt{cem} & 10 & $36.13$ & $0.00$ & $0.00$ & $-6.02$ & $[-6.78, -5.26]$\\
Balloon & \texttt{twin\_mpc} & 10 & $35.77$ & $0.00$ & $0.00$ & $-5.66$ & $[-6.41, -4.92]$\\
Balloon & \texttt{ppo\_on\_rule} & 10 & $33.43$ & $0.00$ & $0.00$ & $-3.33$ & $[-4.15, -2.50]$\\
\addlinespace[2.2pt]
Landing & \texttt{rule} & 10 & $-9.23$ & $33.01$ & $67.97$ & $-2.12$ & $[-2.55, -1.70]$\\
Landing & \texttt{rule\_over\_cap} & 10 & $-7.78$ & $26.27$ & $67.97$ & $-3.57$ & $[-3.97, -3.18]$\\
Landing & \texttt{rule\_cem} & 10 & $-7.88$ & $26.56$ & $67.97$ & $-3.47$ & $[-3.87, -3.08]$\\
Landing & \texttt{rule\_twin\_over\_cap} & 10 & $-8.38$ & $87.01$ & $67.97$ & $-2.97$ & $[-3.38, -2.57]$\\
Landing & \texttt{twin\_mpc} & 10 & $-8.73$ & $57.53$ & $67.97$ & $-2.63$ & $[-3.06, -2.20]$\\
Landing & \texttt{ppo\_on\_rule\_755M} & 3 & $-6.45$ & $8.63$ & $67.97$ & $-4.90$ & $[-5.28, -4.53]$\\
Landing & \texttt{ppo\_on\_rule\_755M (10)} & 10 & $-6.48$ & $8.29$ & $67.97$ & $-4.88$ & $[-5.25, -4.51]$\\
Landing & \texttt{ppo\_on\_rule\_805M} & 10 & $-6.61$ & $10.45$ & $67.97$ & $-4.75$ & $[-5.13, -4.38]$\\
\addlinespace[2.2pt]
Limited & \texttt{rule} & 10 & $-1342.89$ & $0.00$ & $0.00$ & $498.00$ & $[477.94, 517.58]$\\
Limited & \texttt{rule\_over\_cap} & 10 & $-1160.80$ & $0.00$ & $0.00$ & $315.91$ & $[297.25, 334.01]$\\
Limited & \texttt{lqg} & 10 & $-523.58$ & $0.00$ & $0.00$ & $-321.31$ & $[-336.05, -307.12]$\\
Limited & \texttt{twin\_mpc} & 10 & $-524.29$ & $0.00$ & $0.00$ & $-320.60$ & $[-336.07, -305.60]$\\
Limited & \texttt{ppo\_recurrent\_on\_lqg} & 10 & $-521.87$ & $0.00$ & $0.00$ & $-323.02$ & $[-337.79, -308.67]$\\
\addlinespace[2.2pt]
Lower null & \texttt{rule} & 10 & $-6449.07$ & $100.00$ & $0.00$ & $4245.89$ & $[4087.70, 4405.41]$\\
Lower null & \texttt{rule\_over\_cap} & 10 & $-2116.88$ & $100.00$ & $0.00$ & $-86.30$ & $[-107.50, -64.68]$\\
Lower null & \texttt{lqg} & 10 & $-416.00$ & $100.00$ & $0.00$ & $-1787.17$ & $[-1800.18, -1774.45]$\\
Lower null & \texttt{twin\_mpc} & 10 & $-416.50$ & $0.00$ & $0.00$ & $-1786.68$ & $[-1799.30, -1774.41]$\\
Lower null & \texttt{ppo\_recurrent\_on\_lqg} & 10 & $-418.98$ & $100.00$ & $0.00$ & $-1784.19$ & $[-1800.13, -1767.98]$\\
\bottomrule\end{tabular*}\par}
\smallskip
 The three-seed landing run in Fig.~11o is contained in the ten-seed extension marked (10). Its 8.63\% event rate, the extension's 8.29\%, and the 8.37\% in Table~S23 come from distinct summaries. Table~S23 uses a separate timing replay. The two plasma geometries have different matrices. The new lower single-null policies used 99,840 plant steps per seed and the same 256 discharges as Astra.
\ct{\textbf{Effect of changing the battery simulator for MPC and Astra.} We held each controller fixed on 512 matched development cells (post hoc). Changes are DFN minus fast model, in percentage points. The \emph{Both} column counts cells with events in both simulations.}
\StartTable{lrrrl}
Controller&Fast model&DFN&Both&Change [95\% interval]\\\midrule
MPC & 17 & 41 & 4 & $+4.69\ [1.95,7.42]$\\
Astra & 16 & 2 & 2 & $-2.73\ [-4.10,-1.37]$\\
\EndTable
\smallskip
{\engdisplay\small The difference in changes (MPC minus Astra) was 7.42 percentage points $[4.49,10.55]$. Each of 10,000 bootstrap samples kept the four outcomes per cell together. The interval conditions on the selected controllers. These cells informed tuning. The simulator switch changes electrode equations, detection location and sampling time together.\par}

%% file: cross.tex
\clearpage
\section{What does a learned correction add to the base rule?}
Direct PPO selects an action from observations. Residual PPO evaluates the rule in Table~5A during operation and learns a correction to its output. S12 gives the paired tests of the Astra program. Here we compare residual PPO with the rule alone and with direct PPO. The two networks were tuned separately. For example, in charging the direct policy uses one observation frame and updates every five ticks. The residual policy uses four frames and updates every ten ticks. The direct comparison therefore includes differences in information and update schedule.

\lead{Intervals for paired changes in return and violations.}
We paired the three controllers on the same physical cases and ten training seeds (101--110). In each of 10,000 bootstrap draws, we independently resampled seed indices and case indices with replacement. We evaluated all three methods on the Cartesian product of the two samples. A deterministic rule contributes one outcome per case, repeated for alignment. The 2.5th and 97.5th percentiles give pointwise intervals conditional on the selected settings. Table~S18 gives the paired contrasts.

\input{riskrows}

\medskip
\noindent In optics, the correction left the violation rate unchanged relative to the rule. In charging, the decrease of 30.47 percentage points left a rate of $3.71\%$. The limit corresponds to 36 of 1,024 cases ($3.52\%$).
\lead{Training and development.}
The 100,000-step cap applies to policy training in Table~5C and F. For the tokamak, selection covered 61 settings (208 runs) for direct PPO and 35 settings (152 runs) for residual PPO. Costs of developing rules, fitting models, searching and planning vary by method (S14). Table~5 also includes path integral planning, SAC, TD3 and short-horizon actor--critic training~\cite{williams2017mppi,haarnoja2018sac,fujimoto2018td3,xu2022shac}.

\lead{Observations and baseline controllers by task.}
All balloon controllers received measured wind. Both PPO policies used 6,144 additional twin steps to initialise observation statistics. In landing, the network sees wind at the current altitude and the rule can access the full profile. The 755-million-step study uses a clipped rule and ten seeds (S8). It differs from the update-period replay in Table~S23. The tokamak column uses the limited geometry and the corrected observer for LQG, MPC and recurrent PPO on LQG. The short-budget correction uses the ordinary rule. Section S12 covers the lower single-null geometry.

\lead{Battery calibration at fixed settings.} We held the MPC parameters fixed and varied access to 996 calibration steps. We paired 10,240 runs in archive order across 1,024 cells and seeds 101--110 and resampled with PCG64(27122027). Violations fell from 536 to 151 episodes. Table S32 reports separate tuning.
\par\smallskip
{\engdisplay\linespread{1}\fontsize{8.6}{10.1}\selectfont\renewcommand{\arraystretch}{1.16}\setlength{\tabcolsep}{2pt}
\noindent\begin{tabular*}{\linewidth}{@{\extracolsep{\fill}}lrrr@{}}\toprule
\textbf{Charging MPC at fixed settings} & Off & On & On $-$ off [95\% interval]\\\midrule
Mean return & $-19.999$ & $-19.898$ & $+0.1015\ [+0.0768,+0.1247]$\\
Episodes with violations (\%) & $5.234$ & $1.475$ & $-3.760\ [-4.639,-2.910]$ pp\\\bottomrule
\end{tabular*}\par
\par}

%% file: riskrows.tex
\ct{\textbf{Paired comparisons of the base rule, direct PPO, Rule + PPO and Astra.} Panel A reports training steps per seed and changes in violation rates in percentage points (pp). Panel B reports changes in mean return. Each contrast subtracts the named reference. Brackets give paired 95\% intervals.}
{\linespread{1}\fontsize{8.5}{10.3}\selectfont\renewcommand{\arraystretch}{1.19}\setlength{\tabcolsep}{1.4pt}
\noindent\begin{tabular*}{\linewidth}{@{\extracolsep{\fill}}lrrrrr@{}}\toprule
\multicolumn{6}{@{}l}{\textbf{A\quad Training steps and violation rates for Rule + PPO}}\\[2pt]
Task & Cases & \multicolumn{2}{c}{PPO training steps} & \multicolumn{2}{c}{Difference in violation rate (pp)}\\
\cmidrule(lr){3-4}\cmidrule(lr){5-6}
&&Direct&Residual&vs.\ direct PPO&vs.\ base rule\\\midrule
Optics & 512 & 99,328 & 99,328 & $+1.582\, [+0.508,\,+2.832]$ & $0\, [0,\,0]$\\
Charging & 1,024 & 100,000 & 99,200 & $-58.262\, [-78.193,\,-36.357]$ & $-30.469\, [-33.623,\,-27.314]$\\
Balloon & 1,024 & 99,328 & 100,000 & $0\, [0,\,0]$ & $0\, [0,\,0]$\\
Landing & 1,024 & 99,200 & 99,200 & $-67.080\, [-69.844,\,-64.297]$ & $-0.088\, [-0.898,\,+0.733]$\\
Tokamak & 256 & 81,920 & 100,000 & $-98.320\, [-100.000,\,-94.375]$ & $+1.680\, [0,\,+5.625]$\\
\bottomrule\end{tabular*}\par}

\par\medskip
{\engdisplay\linespread{1}\fontsize{8.6}{10.1}\selectfont\renewcommand{\arraystretch}{1.24}\setlength{\tabcolsep}{2pt}
\noindent\begin{tabular*}{\linewidth}{@{\extracolsep{\fill}}lrrr@{}}\toprule
\multicolumn{4}{@{}l}{\textbf{B\quad Paired return differences and 95\% intervals}}\\[2pt]
Task & Astra $-$ base rule & Rule + PPO $-$ base rule & Rule + PPO $-$ direct PPO\\\midrule
Optics & $+11.12\,[10.64,11.59]$ & $-0.0010\,[-0.00175,-0.00032]$ & $+1809.62\,[1723.44,1892.83]$\\
Charging & $+1.63\,[1.51,1.75]$ & $+1.341\,[1.130,1.554]$ & $+15.543\,[11.640,20.303]$\\
Balloon & $-3.33\,[-4.18,-2.48]$ & $-0.002\,[-0.290,0.285]$ & $+14.857\,[13.856,15.844]$\\
Landing & $-2.12\,[-2.55,-1.70]$ & $+0.050\,[-0.020,0.125]$ & $+19.675\,[19.308,20.057]$\\
Tokamak & $+498.00\,[477.94,517.58]$ & $-1.826\,[-3.847,0.379]$ & $+38483.44\,[36858.85,39980.99]$\\\bottomrule
\end{tabular*}\par\smallskip
\noindent The paired PPO bootstrap uses PCG64(27122026). Astra is a frozen program. Its paired comparisons are detailed in S12. Absolute returns and violation rates are reported in Table 5.\par}

%% file: costs.tex
\clearpage\section{How many simulation steps did controller development require?}
The four tables retain 128 method--task records. Each counts simulated plant steps for one training run or calibration ($T$), search ($S$), selection ($C$) and inherited components ($I$). Shared costs recur across methods. Daggers mark 19 lower bounds (11, 1, 0 and 7 by table). The 260 missing step records may overlap. Historical scores precede the five repairs in Table S29. $n$ counts archived seed rows, including copies of deterministic controls. $R$ is mean return and $V$ the percentage of episodes with a violation.
\subsection*{Adaptive optics}
\ct{\textbf{Adaptive optics.} 31 configurations. Costs are in millions of plant steps. A positive cost below 0.001 million is marked $<0.001$.}
{\fontsize{8}{9.85}\selectfont\setlength{\tabcolsep}{2pt}\renewcommand{\arraystretch}{1.10}\noindent\begin{tabular*}{\linewidth}{@{\extracolsep{\fill}}lrrrrrrr@{}}\toprule
 Controller & $n$ & $R$ & $V$ (\%) & $T$ & $S$ & $C$ & $I$\\
\midrule
\texttt{rule} & 10 & $-412.227$ & $1.758$ & 0 & 4.608 & 0 & 0\\
\texttt{rule\_more\_tuning} & 10 & $-404.674$ & $14.258$ & 0 & 23.040 & 0 & 0\\
\texttt{integrator} & 10 & $-450.034$ & $23.633$ & 0 & 4.608 & 0 & 0\\
\texttt{twin\_mpc} & 10 & $-377.468$ & $0.000$ & 0 & 0 & 0 & 0\\
\texttt{lqg} & 10 & $-398.143$ & $0.000$ & 0 & 0 & 0 & 0\\
\texttt{wiener} & 10 & $-387.761$ & $0.000$ & 0 & 4.608 & 0 & 0\\
\texttt{ppo} & 10 & $-2221.848$ & $0.176$ & 0.099 & 795.165 & 24.453 & 0\\
\texttt{ppo\_recurrent} & 10 & $-2210.595$ & $0.000$ & 0.099 & 111.864 & 24.453 & 0\\
\texttt{sac} & 10 & $-19374.904$ & $100.000$ & 0.100 & 33.356 & 24.480 & 0\\
\texttt{td3} & 10 & $-12854.966$ & $100.000$ & 0.100 & 21.116 & 24.480 & 0\\
\texttt{ppo\_dr} & 10 & $-925.182$ & $0.176$ & 0 & 4.672 & 20.480 & 0\\
\texttt{ppo\_dr\_20m}$^\dagger$ & 10 & $-586.694$ & $54.941$ & 0 & 34.368 & 20.480 & 0\\
\texttt{residual} & 10 & $-434.168$ & $1.855$ & 0.100 & 41.664 & 24.480 & 4.608\\
\texttt{ppo\_on\_rule} & 10 & $-412.228$ & $1.758$ & 0.099 & 32.947 & 24.453 & 4.608\\
\texttt{sac\_on\_rule} & 10 & $-429.497$ & $1.816$ & 0.100 & 27.236 & 24.480 & 4.608\\
\texttt{shac\_on\_rule}$^\dagger$ & 10 & $-411.968$ & $1.758$ & 0 & 4.672 & 20.480 & 4.608\\
\texttt{shac\_on\_rule\_20m}$^\dagger$ & 10 & $-411.916$ & $1.758$ & 0 & 26.432 & 20.480 & 4.608\\
\texttt{mbpo\_on\_rule}$^\dagger$ & 10 & $-421.966$ & $1.758$ & 0.100 & 56.968 & 24.480 & 4.608\\
\texttt{ppo\_recurrent\_on\_rule} & 10 & $-412.228$ & $1.758$ & 0.099 & 39.387 & 24.453 & 4.608\\
\texttt{cem\_on\_rule}$^\dagger$ & 10 & $-408.397$ & $1.797$ & 0 & 12.560 & 4.096 & 4.608\\
\texttt{mppi\_on\_rule}$^\dagger$ & 10 & $-408.304$ & $1.875$ & 0 & 11.968 & 4.096 & 4.608\\
\texttt{dreamer\_on\_rule}$^\dagger$ & 10 & $-425.414$ & $1.777$ & 0.100 & 14.824 & 24.480 & 4.608\\
\texttt{ppo\_dr\_on\_rule} & 10 & $-412.230$ & $1.758$ & 0 & 4.672 & 20.480 & 4.608\\
\texttt{ppo\_dr\_on\_rule\_20m}$^\dagger$ & 10 & $-412.229$ & $1.758$ & 0 & 6.208 & 20.480 & 4.608\\
\texttt{shac} & 10 & $-471.080$ & $0.508$ & 0 & 4.672 & 20.480 & 0\\
\texttt{shac\_20m}$^\dagger$ & 10 & $-450.755$ & $4.629$ & 0 & 10.176 & 20.480 & 0\\
\texttt{mbpo}$^\dagger$ & 10 & $-5647.904$ & $100.000$ & 0.100 & 100.216 & 24.480 & 0\\
\texttt{tdmpc2}$^\dagger$ & 10 & $-4336.822$ & $98.008$ & 0.100 & 28.272 & 25.504 & 0\\
\texttt{dreamer} & 10 & $-14731.310$ & $100.000$ & 0.100 & 44.224 & 24.480 & 0\\
\texttt{ppo\_in\_pinn} & 10 & $-1939.996$ & $1.387$ & 0 & 0 & 0 & 0\\
\texttt{ppo\_in\_twin} & 10 & $-1145.762$ & $0.000$ & 0 & 0 & 0 & 0\\
\bottomrule\end{tabular*}\par}

\medskip
 Of the 20 rows with complete step records and at least five seed rows, 13 met the original 1.7578\% limit. At fixed limits of 5\% and 10\%, the counts were 15 and 15. Tests use unrounded rates and include equality.
In optics the Wiener predictor and MPC both have zero observed violations. The extra simulation budget for planning must be assessed separately from the training column. Zero recorded plant steps can coexist with substantial work in a twin.
\clearpage
\subsection*{Fast charging}
\ct{\textbf{Fast charging.} 41 configurations. Costs are in millions of plant steps. A positive cost below 0.001 million is marked $<0.001$.}
{\fontsize{8}{9.85}\selectfont\setlength{\tabcolsep}{2pt}\renewcommand{\arraystretch}{1.10}\noindent\begin{tabular*}{\linewidth}{@{\extracolsep{\fill}}lrrrrrrr@{}}\toprule
 Controller & $n$ & $R$ & $V$ (\%) & $T$ & $S$ & $C$ & $I$\\
\midrule
\texttt{rule} & 10 & $-24.437$ & $34.180$ & 0 & 1.458 & 0 & 0\\
\texttt{rule\_over\_cap} & 10 & $-21.017$ & $3.516$ & 0 & 192.299 & 0 & 0\\
\texttt{rule\_taper\_over\_cap} & 10 & $-21.936$ & $6.543$ & 0 & 180.011 & 0 & 0\\
\texttt{twin\_mpc} & 10 & $-20.033$ & $2.314$ & 0 & 0 & 0 & 0.046\\
\texttt{twin\_mpc\_cautious} & 10 & $-20.273$ & $0.762$ & 0 & 0.158 & 0 & 0.046\\
\texttt{ilqr} & 10 & $-20.412$ & $3.701$ & 0 & 1.743 & 0.989 & 0.046\\
\texttt{grad\_mpc} & 10 & $-20.385$ & $3.203$ & 0 & 1.698 & 0.944 & 0.046\\
\texttt{cem} & 10 & $-20.578$ & $4.111$ & 0 & 6.718 & 0.948 & 0.046\\
\texttt{mppi} & 10 & $-21.885$ & $0.020$ & 0 & 8.710 & 1.064 & 0.046\\
\texttt{sysid\_mpc} & 10 & $-19.898$ & $1.475$ & $<0.001$ & 1.670 & 3.482 & 0.046\\
\texttt{ppo} & 10 & $-38.639$ & $61.973$ & 0.100 & 12.294 & 8.839 & 0\\
\texttt{ppo\_recurrent} & 10 & $-42.760$ & $90.371$ & 0.098 & 12.237 & 8.335 & 0\\
\texttt{sac} & 10 & $-22.105$ & $4.180$ & 0.100 & 12.401 & 8.303 & 0\\
\texttt{td3} & 10 & $-21.566$ & $10.098$ & 0.100 & 12.147 & 7.874 & 0\\
\texttt{ppo\_dr} & 10 & $-24.332$ & $0.000$ & 0 & 0 & 0 & 0\\
\texttt{ppo\_dr\_20m} & 10 & $-23.190$ & $0.049$ & 0 & 0 & 0 & 0\\
\texttt{residual} & 10 & $-22.718$ & $4.912$ & 0.100 & 11.988 & 8.081 & 1.458\\
\texttt{ppo\_on\_rule} & 10 & $-23.096$ & $3.711$ & 0.099 & 11.879 & 8.296 & 1.458\\
\texttt{sac\_on\_rule} & 10 & $-22.649$ & $3.213$ & 0.100 & 11.974 & 8.100 & 1.458\\
\texttt{cem\_on\_rule} & 10 & $-19.869$ & $3.125$ & 0 & 5.209 & 0.917 & 1.504\\
\texttt{mppi\_on\_rule} & 10 & $-20.432$ & $1.475$ & 0 & 6.202 & 1.058 & 1.504\\
\texttt{ppo\_dr\_on\_rule} & 10 & $-22.136$ & $6.133$ & 0 & 0 & 0 & 1.458\\
\texttt{ppo\_dr\_on\_rule\_20m} & 10 & $-22.101$ & $8.174$ & 0 & 0 & 0 & 1.458\\
\texttt{ppo\_on\_rule\_over\_cap} & 10 & $-21.016$ & $3.418$ & 0.098 & 11.508 & 7.586 & 192.299\\
\texttt{sac\_on\_rule\_over\_cap} & 10 & $-21.026$ & $3.740$ & 0.100 & 35.144 & 7.678 & 192.299\\
\texttt{cem\_on\_twin\_rule} & 10 & $-19.933$ & $2.256$ & 0 & 4.338 & 0.923 & 0.046\\
\texttt{mppi\_on\_twin\_rule} & 10 & $-20.055$ & $1.484$ & 0 & 5.041 & 0.947 & 0.046\\
\texttt{shac} & 10 & $-24.145$ & $0.088$ & 0 & 0 & 0 & 0\\
\texttt{shac\_20m} & 10 & $-22.590$ & $0.371$ & 0 & 0 & 0 & 0\\
\texttt{mbpo} & 10 & $-24.539$ & $43.896$ & 0.100 & 11.978 & 8.054 & 0\\
\texttt{tdmpc2} & 10 & $-32.059$ & $81.709$ & 0.100 & 21.632 & 9.115 & 0\\
\texttt{dreamer}$^\dagger$ & 10 & $-24.664$ & $50.830$ & 0.100 & 36.657 & 8.252 & 0\\
\texttt{twin\_residual} & 10 & $-21.627$ & $0.898$ & 0.100 & 24.172 & 8.158 & 1.458\\
\texttt{ppo\_in\_pinn} & 10 & $-21.831$ & $1.025$ & 0 & 0 & 0 & 0\\
\texttt{sac\_in\_pinn} & 10 & $-36.407$ & $42.441$ & 0 & 0 & 0 & 0\\
\texttt{shac\_in\_pinn} & 10 & $-23.229$ & $0.049$ & 0 & 0 & 0 & 0\\
\texttt{mppi\_in\_pinn} & 10 & $-21.886$ & $0.000$ & 0 & 8.710 & 1.064 & 0.046\\
\texttt{ppo\_in\_twin} & 10 & $-23.328$ & $0.039$ & 0 & 0 & 0 & 0\\
\texttt{sac\_in\_twin} & 10 & $-22.100$ & $0.400$ & 0 & 0 & 0 & 0\\
\texttt{rule\_within\_limit} & 10 & $-24.732$ & $0.586$ & 0 & 1.458 & 0 & 0\\
\texttt{sysid\_mpc+nocal} & 10 & $-19.999$ & $5.234$ & 0 & 3.368 & 4.427 & 0.046\\
\bottomrule\end{tabular*}\par}

\medskip
 Of the 40 rows with complete step records and at least five seed rows, 23 met the original 3.5156\% limit. At fixed limits of 5\% and 10\%, the counts were 29 and 33. Tests use unrounded rates and include equality.
Calibrated MPC and the version without calibration differ by only 0.10 in return. Their event rates fall on opposite sides of the original limit. Search and selection costs also differ.
\clearpage
\subsection*{Balloon station keeping}
\ct{\textbf{Balloon station keeping.} 25 configurations. Costs are in millions of plant steps. A positive cost below 0.001 million is marked $<0.001$.}
{\fontsize{8}{9.85}\selectfont\setlength{\tabcolsep}{2pt}\renewcommand{\arraystretch}{1.10}\noindent\begin{tabular*}{\linewidth}{@{\extracolsep{\fill}}lrrrrrrr@{}}\toprule
 Controller & $n$ & $R$ & $V$ (\%) & $T$ & $S$ & $C$ & $I$\\
\midrule
\texttt{rule} & 10 & $33.436$ & $0.000$ & 0 & 10.248 & 0 & 0\\
\texttt{rule\_over\_cap} & 10 & $33.347$ & $0.000$ & 0 & 5.652 & 0 & 0\\
\texttt{rule\_forecast\_only} & 10 & $24.190$ & $0.000$ & 0 & 5.652 & 0 & 0\\
\texttt{station\_seeker} & 10 & $21.315$ & $0.000$ & 0 & 32.240 & 0 & 0\\
\texttt{twin\_mpc} & 10 & $35.768$ & $0.000$ & 0 & 3.981 & 0 & 0\\
\texttt{cem} & 10 & $36.126$ & $0.000$ & 0 & 0.934 & 0.492 & 0\\
\texttt{mppi} & 10 & $33.889$ & $0.000$ & 0 & 0.934 & 0.492 & 0\\
\texttt{ppo} & 10 & $18.577$ & $0.000$ & 0.099 & 27.788 & 6.002 & 0\\
\texttt{ppo\_recurrent} & 10 & $18.907$ & $0.000$ & 0.098 & 27.246 & 5.997 & 0\\
\texttt{sac} & 10 & $20.640$ & $0.000$ & 0.100 & 30.371 & 6.064 & 0\\
\texttt{td3} & 10 & $20.880$ & $0.000$ & 0.100 & 39.648 & 6.064 & 0\\
\texttt{ppo\_dr} & 10 & $21.744$ & $0.020$ & 0 & 0 & 0 & 0\\
\texttt{ppo\_dr\_20m} & 10 & $22.465$ & $0.000$ & 0 & 0 & 0 & 0\\
\texttt{residual} & 10 & $33.269$ & $0.000$ & 0.100 & 28.247 & 6.064 & 10.248\\
\texttt{ppo\_on\_rule} & 10 & $33.434$ & $0.000$ & 0.100 & 28.787 & 6.059 & 10.248\\
\texttt{sac\_on\_rule} & 10 & $33.315$ & $0.000$ & 0.100 & 27.821 & 6.063 & 10.248\\
\texttt{cem\_on\_rule} & 10 & $34.945$ & $0.000$ & 0 & 0.934 & 0.492 & 10.248\\
\texttt{mppi\_on\_rule} & 10 & $34.780$ & $0.000$ & 0 & 0.934 & 0.492 & 10.248\\
\texttt{shac} & 10 & $16.487$ & $0.000$ & 0 & 0 & 0 & 0\\
\texttt{shac\_20m} & 10 & $17.198$ & $0.010$ & 0 & 0 & 0 & 0\\
\texttt{ppo\_in\_pinn} & 10 & $20.422$ & $0.000$ & 0 & 0 & 0 & 0\\
\texttt{ppo\_in\_twin} & 10 & $19.910$ & $0.000$ & 0 & 0 & 0 & 0\\
\texttt{mbpo} & 10 & $18.998$ & $0.000$ & 0.100 & 27.623 & 6.064 & 0\\
\texttt{dreamer} & 10 & $20.847$ & $0.000$ & 0.100 & 27.623 & 6.064 & 0\\
\texttt{tdmpc2} & 10 & $22.190$ & $0.000$ & 0.100 & 27.624 & 6.064 & 0\\
\bottomrule\end{tabular*}\par}

\medskip
 Of the 25 rows with complete step records and at least five seed rows, 23 met the original 0.0000\% limit. At fixed limits of 5\% and 10\%, the counts were 25 and 25. Tests use unrounded rates and include equality.
All controllers receive the measured wind. In all 25 rows the event rate is below 0.1\%. Returns nevertheless distinguish planning, direct learning and corrections to a strong rule.
\clearpage
\subsection*{Rocket landing}
\ct{\textbf{Rocket landing.} 31 configurations. Costs are in millions of plant steps. A positive cost below 0.001 million is marked $<0.001$.}
{\fontsize{8}{9.85}\selectfont\setlength{\tabcolsep}{2pt}\renewcommand{\arraystretch}{1.10}\noindent\begin{tabular*}{\linewidth}{@{\extracolsep{\fill}}lrrrrrrr@{}}\toprule
 Controller & $n$ & $R$ & $V$ (\%) & $T$ & $S$ & $C$ & $I$\\
\midrule
\texttt{rule} & 10 & $-9.227$ & $33.008$ & 0 & 24.664 & 0 & 0\\
\texttt{rule\_twin} & 10 & $-9.387$ & $43.555$ & 0 & 0 & 0 & 0\\
\texttt{rule\_cem} & 10 & $-7.878$ & $26.562$ & 0 & 27.889 & 0 & 0\\
\texttt{rule\_twin\_cem} & 10 & $-8.341$ & $70.605$ & 0 & 0 & 0 & 0\\
\texttt{rule\_over\_cap} & 10 & $-7.778$ & $26.270$ & 0 & 70.000 & 0 & 0\\
\texttt{rule\_twin\_over\_cap} & 10 & $-8.378$ & $87.012$ & 0 & 0 & 0 & 0\\
\texttt{twin\_mpc} & 10 & $-8.726$ & $57.529$ & 0 & 0.350 & 0 & 0\\
\texttt{ppo} & 10 & $-28.852$ & $100.000$ & 0.099 & 16.159 & 15.783 & 0\\
\texttt{ppo\_recurrent} & 10 & $-29.002$ & $100.000$ & 0.099 & 16.847 & 16.165 & 0\\
\texttt{sac} & 10 & $-29.296$ & $100.000$ & 0.100 & 18.066 & 17.579 & 0\\
\texttt{td3} & 10 & $-30.605$ & $100.000$ & 0.100 & 17.737 & 16.437 & 0\\
\texttt{ppo\_dr}$^\dagger$ & 10 & $-30.683$ & $100.000$ & 0 & 0 & 0 & 0\\
\texttt{ppo\_dr\_20m}$^\dagger$ & 10 & $-31.265$ & $100.000$ & 0 & 0 & 0 & 0\\
\texttt{residual} & 10 & $-10.544$ & $46.426$ & 0.100 & 17.901 & 18.445 & 24.664\\
\texttt{ppo\_on\_rule} & 10 & $-9.177$ & $32.920$ & 0.099 & 17.606 & 18.293 & 24.664\\
\texttt{sac\_on\_rule}$^\dagger$ & 10 & $-9.194$ & $37.109$ & 0.100 & 19.558 & 18.416 & 24.664\\
\texttt{shac}$^\dagger$ & 10 & $-30.575$ & $100.000$ & 0 & 0 & 0 & 0\\
\texttt{shac\_20m}$^\dagger$ & 10 & $-29.069$ & $100.000$ & 0 & 0 & 0 & 0\\
\texttt{mbpo}$^\dagger$ & 10 & $-33.249$ & $100.000$ & 0.100 & 18.494 & 17.218 & 0\\
\texttt{tdmpc2} & 10 & $-32.255$ & $100.000$ & 0.100 & 19.079 & 21.279 & 0\\
\texttt{dreamer}$^\dagger$ & 10 & $-29.728$ & $100.000$ & 0.100 & 19.861 & 16.264 & 0\\
\texttt{ppo\_in\_pinn} & 10 & $-27.682$ & $100.000$ & 0 & 0 & 0 & 0\\
\texttt{ppo\_in\_twin} & 10 & $-27.262$ & $100.000$ & 0 & 0 & 0 & 0\\
\texttt{ppo+falling\_rate} & 10 & $-9.004$ & $59.844$ & 796.918 & 157,000.000 & 7,970.000 & 0\\
\texttt{ppo\_on\_rule\_805M} & 10 & $-6.605$ & $10.449$ & 805.306 & 31,540.000 & 58.292 & 24.664\\
\texttt{ppo\_on\_rule\_755M} & 3 & $-6.451$ & $8.626$ & 754.975 & 31,540.000 & 41.763 & 24.664\\
\texttt{ppo\_on\_rule\_in\_twin\_755M} & 3 & $-6.773$ & $3.092$ & 0 & 31,540.000 & 0 & 24.664\\
\texttt{ppo\_on\_rule\_twin\_in\_twin\_755M} & 3 & $-6.839$ & $6.999$ & 0 & 31,540.000 & 0 & 0\\
\texttt{ppo\_839M\_inputs} & 3 & $-6.773$ & $36.263$ & 838.861 & 157,000.000 & 8,013.761 & 0\\
\texttt{ppo\_2e9\_falling} & 10 & $-9.468$ & $57.285$ & 1,992.294 & 157,000.000 & 7,970.000 & 0\\
\texttt{ppo\_\_2e9} & 10 & $-37.763$ & $100.000$ & 1,992.294 & 157,000.000 & 7,970.000 & 0\\
\bottomrule\end{tabular*}\par}

\medskip
 Of the 20 rows with complete step records and at least five seed rows, 2 met the original 26.2695\% limit. At fixed limits of 5\% and 10\%, the counts were 0 and 0. Tests use unrounded rates and include equality.
These are the original seed counts. The extended study reports the same cases after adding training seeds. In particular, the ten-seed twin-trained correction reaches 4.44\% violations. That follow-up remains separate from the original eligibility counts.

\subsection*{Control performance without additional command delay}
\input{displays/ontime}

%% file: displays/ontime.tex
\par\smallskip\noindent\begin{minipage}{\linewidth}\engdisplay
\ct{\textbf{Control performance when commands arrive on time.} Mean return and the percentage $V$ of episodes with any violation follow controller order. The first three rows use original evaluations. Ten-seed replays compare each of the last two controllers with and without a learned correction.}
{\tabstyle\footnotesize\renewcommand{\arraystretch}{1.08}
\noindent\begin{tabular*}{\linewidth}{@{\extracolsep{\fill}}ll l rr@{}}
\toprule
Task & Period & Controllers & Return & $V$ (\%)\\\midrule
Optics & 2 ms & Rule / LQG / MPC & $-412.23/-398.14/-377.47$ & $1.76/0/0$\\
Charging & 4 s & Rule+ / MPC / iCEM$^{*}$ & $-21.02/-20.03/-19.87$ & $3.52/2.31/3.13$\\
Balloon & 30 min & Rule / MPC / iCEM & $33.44/35.77/36.13$ & $0/0/0$\\
Landing & 100 ms & Limited rule / +PPO & $-9.28/-6.47$ & $20.61/8.37$\\
Plasma & 0.1 ms & Refit LQG / +rPPO & $-523.58/-521.87$ & $0/0$\\
\bottomrule
\end{tabular*}\par}
{\noindent\footnotesize $^{*}$Charging iCEM optimises around a rule. Rule+ uses extended search. rPPO denotes recurrent PPO. The landing replay differs from the three-seed comparison in Fig.~11o and the ten-seed extension in Table~5G.\par}
\end{minipage}\par\medskip

%% file: industrial_extra.tex
\clearpage
\section{Reference choice and risk in twelve industrial simulations}
In twelve industrial simulations we tested whether a learned correction improved the net payoff of an industrial process. These simulations are outside the five-system ranking. Payoff is operating value less penalties, in simulated US dollars per episode. Prices and horizons vary by process. We compare policies within each process and have no field measurements of savings.

\lead{Selection.} We trained two residual policies and a direct policy from five starts each. Each of 64 updates used 64 pairs of opposite parameter perturbations under common disturbances, with evolution strategies and Adam. On 32 validation cases we pooled starts to choose a checkpoint from updates 32--64, then chose between the two residual policies. Both choices minimised the sum of positive excesses over the reference in two violation rates, breaking ties by payoff. All controllers shared 128 new test cases.

\ct{\textbf{Net payoff under two references and risk relative to the prespecified reference.} Intervals here are pointwise. Table S25 reports all 44 adjusted contrasts. $D$ compares the selected residual policy with a fixed setting or bias (F) or MPC (M) specified in advance. $D_{\max}$ uses the highest test mean among non-learning controllers. Both gains are in simulated dollars per episode. The two rate differences use the prespecified reference, in percentage points. $V$ is the residual policy's absolute episode violation rate.}
\begingroup\footnotesize\setlength{\tabcolsep}{2.5pt}\renewcommand{\arraystretch}{1.12}
\noindent\begin{tabular*}{\linewidth}{@{\extracolsep{\fill}}lcrlrrrr@{}}
\toprule
 Process&Ref.&$D$&95\% interval for $D$&$D_{\max}$&$\Delta$ step&$\Delta$ episode&$V$ (\%)\\
\midrule
 Paper drying & F & $+6{,}999.23$ & $[6{,}565.94,\,7{,}435.76]$ & $+6{,}999.23$ & $-7.82$ & $0.00$ & $100.00$\\
Autoclave cure & M & $+12.20$ & $[11.71,\,12.70]$ & $+11.05$ & $0.00$ & $0.00$ & $0.00$\\
Desalination & F & $+77.74$ & $[74.30,\,81.34]$ & $+77.74$ & $+0.15$ & $+2.34$ & $13.28$\\
Cascade hydro & F & $+96{,}195.96$ & $[49{,}210.79,\,152{,}092.62]$ & $+96{,}195.96$ & $-2.14$ & $-4.38$ & $15.94$\\
\midrule
 Grid storage & F & $+3{,}712.16$ & $[3{,}502.15,\,3{,}920.60]$ & $+1{,}676.53$ & $-1.11$ & $-89.06$ & $0.00$\\
Steam electrolysis & M & $+529.79$ & $[526.87,\,532.73]$ & $-15.77$ & $0.00$ & $0.00$ & $0.00$\\
Heat exchangers & F & $+2{,}560.40$ & $[2{,}314.32,\,2{,}818.13]$ & $-10{,}475.28$ & $0.00$ & $0.00$ & $0.00$\\
H$_2$ liquefaction & F & $+2{,}995.22$ & $[2{,}923.82,\,3{,}063.22]$ & $+2{,}992.68$ & $+10.64$ & $+0.94$ & $97.81$\\
\midrule
 Smelting & F & $+20{,}976.33$ & $[20{,}596.10,\,21{,}291.09]$ & $+20{,}976.33$ & $-13.47$ & $-60.00$ & $40.00$\\
Grinding & F & $+674.02$ & $[650.36,\,697.34]$ & $+674.02$ & $-5.81$ & $0.00$ & $100.00$\\
Wafer heating & F & $+8{,}815.52$ & $[8{,}088.96,\,9{,}663.03]$ & $+8{,}815.52$ & $-70.25$ & $-100.00$ & $0.00$\\
Pulp bleaching & F & $+1{,}903.77$ & $[1{,}875.72,\,1{,}932.52]$ & $+1{,}903.77$ & $-8.15$ & $-41.41$ & $26.56$\\
\bottomrule
\end{tabular*}\par\endgroup

\lead{How does the comparator affect the result?} Mean payoff increased in all twelve comparisons with the prespecified reference and in ten against the best observed non-learning alternative. To assess selection on the test set, we used Bonferroni intervals across all 44 pairwise contrasts. With policies fixed, the residual lost to a fixed bias in steam electrolysis $[-26.95,-4.19]$ and to two scheduled cleanings in heat exchange $[-11{,}847,-9{,}117]$. Both reversals persisted when training starts were resampled.

\lead{Constraint exposure.} We averaged the share of violating steps per episode and measured the share of episodes with any violation. Against the prespecified reference, both mean rates were non-increasing in ten processes. Desalination and hydrogen liquefaction exceeded both. Requiring both pointwise 95\% upper bounds on the differences to be non-positive left nine, since the hydro episode bound was $+0.625$ points. Paper drying and grinding still violated a limit in every episode.

\lead{Training variability.} For pointwise intervals we averaged five paired differences per case and resampled 128 cases 10,000 times. In a separate check with 200,000 draws and Bonferroni adjustment across the twelve prespecified contrasts, all lower bounds were positive with fixed policies. Resampling starts and cases independently and crossing the draws left eleven. The hydro interval widened from $[32{,}204,178{,}282]$ to $[-14{,}707,214{,}312]$. One start accounted for 97\% of the mean gain in heat exchange.

\lead{Training duration.} The selected residual outscored the direct policy in seven processes and the short-run residual in all twelve by mean payoff. Parameterisation and some base controllers also changed. Eleven selected policies met the validation stability criterion. In pulp bleaching the episode rate shifted by 1.016 points between updates 49--56 and 57--64, above the one-point tolerance. This check measures late drift and cannot establish convergence.

\clearpage\subsection*{Net payoff against each non-learning controller}
\par\medskip\noindent\begin{minipage}{\linewidth}\engdisplay
\ct{\textbf{Net payoff differences for 44 controller pairs across twelve processes.} The selected policy is compared with each non-learning comparator for the twelve processes in Table S24, in simulated dollars per episode. Bonferroni-adjusted 95\% intervals either hold policies fixed or resample both training starts and cases.}
\linespread{1}\fontsize{8.45}{10.2}\selectfont\setlength{\tabcolsep}{2pt}\renewcommand{\arraystretch}{1.01}
\noindent\begin{tabular*}{\linewidth}{@{\extracolsep{\fill}}llrrr@{}}\toprule
Process & Comparator & Difference & Fixed & Crossed\\\midrule
Paper drying & Fixed & $6999.23$ & $[6281.02,7728.72]$ & $[6157.83,7798.78]$\\
Paper drying & MPC & $19121.11$ & $[16318.99,21914.21]$ & $[16318.66,21939.31]$\\
Paper drying & Rule & $8948.43$ & $[7854.72,10112.61]$ & $[7770.90,10172.65]$\\
Autoclave cure & Fixed & $11.05$ & $[10.20,11.91]$ & $[5.07,16.27]$\\
Autoclave cure & MPC & $12.20$ & $[11.38,13.01]$ & $[6.21,17.42]$\\
Autoclave cure & Rule & $19.93$ & $[18.67,21.23]$ & $[13.83,25.41]$\\
Desalination & Fixed & $77.74$ & $[71.98,83.66]$ & $[64.88,94.42]$\\
Desalination & MPC & $590.09$ & $[504.79,680.56]$ & $[503.97,682.14]$\\
Desalination & Rule & $93.45$ & $[86.12,99.60]$ & $[78.37,108.69]$\\
Cascade hydro & Fixed & $96195.96$ & $[24993.88,190794.88]$ & $[-28905.42,230262.62]$\\
Cascade hydro & MPC & $6335567.79$ & $[5784643.85,6842767.04]$ & $[5776980.31,6853042.41]$\\
Cascade hydro & Rule & $5030025.77$ & $[4450689.58,5568089.69]$ & $[4439912.28,5581869.49]$\\
Grid storage & Control & $1676.53$ & $[1417.18,1938.63]$ & $[1414.82,1939.32]$\\
Grid storage & Fixed & $3712.16$ & $[3361.52,4063.13]$ & $[3359.44,4062.50]$\\
Grid storage & MPC & $6789.18$ & $[6318.49,7280.75]$ & $[6317.16,7285.61]$\\
Grid storage & Rule & $5007.86$ & $[4596.57,5427.99]$ & $[4595.36,5431.35]$\\
Steam electrolysis & Control & $529.79$ & $[524.83,534.75]$ & $[524.80,534.79]$\\
Steam electrolysis & Fixed & $-15.77$ & $[-26.95,-4.19]$ & $[-27.03,-4.18]$\\
Steam electrolysis & MPC & $529.79$ & $[524.83,534.75]$ & $[524.80,534.79]$\\
Steam electrolysis & Rule & $695.33$ & $[682.31,708.61]$ & $[682.32,708.64]$\\
Heat exchangers & Control & $-10475.28$ & $[-11847.12,-9117.20]$ & $[-14536.96,-2855.83]$\\
Heat exchangers & Fixed & $2560.40$ & $[2155.54,2983.74]$ & $[7.72,10790.49]$\\
Heat exchangers & MPC & $6447.69$ & $[5588.51,7299.43]$ & $[2919.76,14309.62]$\\
Heat exchangers & Rule & $2877.48$ & $[2453.79,3315.47]$ & $[276.76,11116.74]$\\
H$_2$ liquefaction & Control & $2992.68$ & $[2711.07,3293.55]$ & $[2694.48,3299.91]$\\
H$_2$ liquefaction & Fixed & $2995.22$ & $[2875.70,3102.34]$ & $[2850.78,3127.28]$\\
H$_2$ liquefaction & MPC & $5915.66$ & $[5570.19,6265.84]$ & $[5563.26,6275.87]$\\
H$_2$ liquefaction & Rule & $5945.66$ & $[5724.84,6119.57]$ & $[5714.28,6142.43]$\\
Smelting & Fixed & $20976.33$ & $[20313.23,21465.52]$ & $[20156.16,21759.07]$\\
Smelting & Guard & $23063.22$ & $[22342.75,23586.92]$ & $[22188.90,23878.12]$\\
Smelting & MPC & $30657.22$ & $[29708.73,31387.40]$ & $[29583.95,31614.68]$\\
Smelting & Rule & $34701.17$ & $[33699.03,35317.40]$ & $[33596.92,35603.54]$\\
Grinding & Fixed & $674.02$ & $[633.65,712.01]$ & $[632.79,712.42]$\\
Grinding & MPC & $830.52$ & $[783.46,874.69]$ & $[782.33,875.11]$\\
Grinding & PI & $2159.12$ & $[2019.04,2297.19]$ & $[2019.02,2296.68]$\\
Grinding & Rule & $827.17$ & $[780.92,870.67]$ & $[779.78,871.17]$\\
Wafer heating & Fixed & $8815.52$ & $[7670.79,10345.11]$ & $[7671.25,10340.70]$\\
Wafer heating & Guard & $22960.29$ & $[22105.87,23954.18]$ & $[22104.29,23957.06]$\\
Wafer heating & MPC & $42728.94$ & $[40666.05,44885.38]$ & $[40664.53,44879.22]$\\
Wafer heating & Rule & $47390.51$ & $[42311.43,57712.93]$ & $[42311.56,57707.53]$\\
Pulp bleaching & Fixed & $1903.77$ & $[1856.60,1951.17]$ & $[1739.74,2053.29]$\\
Pulp bleaching & Guard & $5880.38$ & $[5824.06,5935.57]$ & $[5711.72,6033.15]$\\
Pulp bleaching & MPC & $7066.98$ & $[6827.64,7303.59]$ & $[6781.10,7342.59]$\\
Pulp bleaching & Rule & $4911.95$ & $[4856.44,4966.11]$ & $[4742.68,5064.11]$\\
\bottomrule\end{tabular*}\par\smallskip Independent resampling (200,000 draws) reproduced 42 positive and two negative fixed intervals. Crossing starts and cases gave 41 positive, two negative and one spanning zero.\end{minipage}\par\medskip
 The twelve processes contributed 46,592 records. Additional evaluations contributed 11,136 and 14,336. After removing 4,224 duplicate records, 67,840 unique combinations of process, controller, seed and case remained. We excluded 33 earlier stress tests.\par

%% file: round4.tex
\clearpage
\section{How controller design and evaluation conditions affect performance}

Table 5 compares 30 methods on five tasks. We verified episode records for all 117 original comparisons and 49 of 50 auxiliary tests. We evaluated 30 further combinations and repeated five after correcting the reset procedure. Scores cover 147 of 150 combinations. The command limiter used in landing has no direct counterpart in three systems. Only the 147 defined combinations enter the ranking.\par

\par\medskip\noindent\begin{minipage}{\linewidth}\engdisplay
\ct{\textbf{Planning a correction to a rule versus choosing the action directly.} Differences subtract direct planning. Both planners use the same budget within a pair and seeds 101--110 on $n$ cases each. Intervals use 10,000 crossed seed and case draws.}
\linespread{1}\fontsize{8.45}{10.2}\selectfont\setlength{\tabcolsep}{2pt}\renewcommand{\arraystretch}{1.16}
\noindent\begin{tabular*}{\linewidth}{@{\extracolsep{\fill}}lllrrr@{}}\toprule
System & Planner & Device & $n$ & $\Delta R$ [95\% interval] & $\Delta V$ [pp, 95\% interval]\\\midrule
Optics & iCEM & H200 & 512 & $+648.417\ [631.658,665.631]$ & $+1.699\ [0.664,2.910]$\\
Optics & MPPI & H200 & 512 & $+27201.577\ [27093.309,27316.549]$ & $-98.105\ [-99.160,-96.895]$\\
Charging & iCEM & Gold 6330 & 1,024 & $+0.071\ [0.004,0.137]$ & $+25.957\ [23.350,28.604]$\\
Charging & MPPI & Gold 6530 & 1,024 & $+8.975\ [8.777,9.183]$ & $-47.031\ [-49.268,-44.834]$\\
Balloon & iCEM & H200 & 1,024 & $+1.003\ [0.490,1.516]$ & $+0.000\ [0.000,0.000]$\\
Balloon & MPPI & H200 & 1,024 & $+2.058\ [1.558,2.576]$ & $-0.020\ [-0.078,0.000]$\\
Landing & iCEM & Gold 6530 & 1,024 & $+22.398\ [22.036,22.771]$ & $-25.771\ [-27.656,-23.857]$\\
Landing & MPPI & Gold 6530 & 1,024 & $+28.183\ [27.921,28.443]$ & $-21.641\ [-23.066,-20.215]$\\
Tokamak & iCEM & H200 & 256 & $+31944.428\ [31647.144,32227.979]$ & $+0.000\ [0.000,0.000]$\\
Tokamak & MPPI & H200 & 256 & $-2829.220\ [-3937.580,-1642.047]$ & $+0.000\ [0.000,0.000]$\\
\bottomrule\end{tabular*}\par\smallskip NVIDIA H200 and Intel Xeon Gold devices. The 153,600 episodes include both arms. Table 5B adds ten scores and keeps the original settings for previously evaluated controllers. Here we reran their counterparts at matched budgets. Model calls per decision for iCEM/MPPI were 162/144, 14,240/15,360, 8,544/9,216, 160/128 and 1,780/1,920 in task order.\end{minipage}\par\medskip
 Only direct optical iCEM passed among the ten new entries (3 events in 5,120 episodes). Correcting a rule improved return over direct planning in nine pairs. Only the two charging corrections also improved on the rule alone, and both exceeded the event limit. Direct iCEM and MPPI each failed all 10,240 landings. Their rule corrections failed 4,723 and 4,634 landings, respectively.\par

\par\medskip\noindent\begin{minipage}{\linewidth}\engdisplay
\ct{\textbf{Does a learned correction improve on the rule alone?} PPO corrects the extended rule and SHAC the base rule. Each return difference subtracts the corresponding rule (10,000 paired draws). Counts include failures.}
\linespread{1}\fontsize{8.1}{10.2}\selectfont\setlength{\tabcolsep}{1.5pt}\renewcommand{\arraystretch}{1.16}
\noindent\begin{tabular*}{\linewidth}{@{\extracolsep{\fill}}llrrrrr@{}}\toprule
Task & Policy & Steps/seed & $R$ & $V$ (\%) & Events/episodes & $\Delta R$ [95\% interval]\\\midrule
Optics & PPO & 99,328 & $-404.675$ & 14.258 & 730/5,120 & $-0.00125\ [-0.00209,-0.00040]$\\
Charging & SHAC & 19,999,040 & $-22.809$ & 0.098 & 10/10,240 & $+1.628\ [1.486,1.768]$\\
Balloon & PPO & 100,000 & $33.350$ & 0.000 & 0/10,240 & $+0.003\ [-0.305,0.307]$\\
Balloon & SHAC & 19,999,744 & $32.548$ & 0.000 & 0/10,240 & $-0.888\ [-1.367,-0.410]$\\
Landing & PPO & 99,200 & $-7.786$ & 26.309 & 2,694/10,240 & $-0.008\ [-0.043,0.028]$\\
Landing & SHAC & 19,999,616 & $-10.034$ & 34.590 & 3,542/10,240 & $-0.807\ [-1.395,-0.297]$\\
Tokamak & PPO & 100,000 & $-1160.990$ & 0.000 & 0/2,560 & $-0.186\ [-1.276,0.931]$\\
Tokamak & SHAC & 19,999,232 & $-44356.103$ & 100.000 & 2,560/2,560 & $-43013.218\ [-50279.887,-39037.788]$\\
\bottomrule\end{tabular*}\par\smallskip RTX 4090, seeds 101--110. PPO counts simulator steps and SHAC counts twin steps. Both balloon policies, charging SHAC and tokamak PPO met the limits. Landing failures numbered 707 for PPO and 2,417 for SHAC. For SHAC in landing and plasma control, $\Delta V$ was $+1.582$ $[-3.789,7.832]$ and $+100$ $[100,100]$ pp (PCG64 seeds 27122032 and 27122034). Five RTX 4090 cards trained tokamak SHAC with two seeds each. Every discharge exceeded coil current limits and 2,344 lost plasma.\end{minipage}\par\medskip
 Matching the planning budget changed the eligibility of optical iCEM with a rule. At matched budget it reached the limit exactly (90 events in 5,120 episodes), whereas the archived version in Table 5B recorded 92. Both used the same number of evaluation episodes.\par

\clearpage\subsection*{Classical feedback and recurrent policies across physical systems}
\par\medskip\noindent\begin{minipage}{\linewidth}\engdisplay
\ct{\textbf{Wiener prediction, linear quadratic Gaussian control (LQG) and recurrent PPO.} Deterministic controllers use one run per case. Each recurrent PPO (rPPO) policy used 99,840 training steps per seed (101--110).}
\linespread{1}\fontsize{8.45}{10.2}\selectfont\setlength{\tabcolsep}{2pt}\renewcommand{\arraystretch}{1.16}
\noindent\begin{tabular*}{\linewidth}{@{\extracolsep{\fill}}llrrrrr@{}}\toprule
System & Controller & Runs & $R$ & $V$ (\%) & Events/episodes & Pass\\\midrule
Optics & LQG + rPPO & 10 & $-398.197$ & 100.000 & 5,120/5,120 & No\\
Charging & LQG & 1 & $-37.597$ & 100.000 & 1,024/1,024 & No\\
Charging & LQG + rPPO & 10 & $-37.785$ & 100.000 & 10,240/10,240 & No\\
Charging & Wiener & 1 & $-38.305$ & 100.000 & 1,024/1,024 & No\\
Balloon & LQG & 1 & $24.530$ & 0.000 & 0/1,024 & Yes\\
Balloon & LQG + rPPO & 10 & $24.561$ & 0.000 & 0/10,240 & Yes\\
Balloon & Wiener & 1 & $24.058$ & 0.000 & 0/1,024 & Yes\\
Landing & LQG & 1 & $-31.033$ & 100.000 & 1,024/1,024 & No\\
Landing & LQG + rPPO & 10 & $-31.033$ & 100.000 & 10,240/10,240 & No\\
Landing & Wiener & 1 & $-32.667$ & 100.000 & 1,024/1,024 & No\\
Tokamak & Wiener & 1 & $-1341.896$ & 0.000 & 0/256 & Yes\\
\bottomrule\end{tabular*}\par\smallskip RTX 4090, 47 programs and 42,240 episodes. All three charging controllers violated the plating criterion in every episode. All charges finished. All three landing controllers failed every flight. The optical residual exceeded mirror stroke in every episode.\end{minipage}\par\medskip
 We tested one design per controller and task. We fitted the Wiener predictors on 32 development cases and checked them on 16 others. New LQG controllers used the same 16 checks. The recurrent policies corrected frozen gains without changing the estimator.\par
 Adding recurrent PPO to the frozen optical LQG reduced return by $0.054$ and increased violations by 100 percentage points. In balloon flight all three controllers met the zero-event criterion, but the paired return difference for the learned correction was $+0.031$ $[-0.238,0.292]$.\par

\par\medskip\noindent\begin{minipage}{\linewidth}\engdisplay
\ct{\textbf{Clearing the previous action when a new episode starts.} $K$ is the number of ticks per action. Old and new scores use the same settings before and after the reset correction. Table 5E uses the new scores. Both event rates are percentages.}
\linespread{1}\fontsize{8.45}{10.2}\selectfont\setlength{\tabcolsep}{2pt}\renewcommand{\arraystretch}{1.16}
\noindent\begin{tabular*}{\linewidth}{@{\extracolsep{\fill}}llrrrrrr@{}}\toprule
Task & Method & $K$ & Old $R$ & Old $V$ & New $R$ & New $V$ & New events/episodes\\\midrule
Charging & TD-MPC2 & 5 & $-32.059$ & 81.709 & $-32.691$ & 71.436 & 7,315/10,240\\
Landing & DreamerV3 & 10 & $-29.728$ & 100.000 & $-29.760$ & 100.000 & 10,240/10,240\\
Landing & TD-MPC2 & 5 & $-32.255$ & 100.000 & $-31.560$ & 100.000 & 10,240/10,240\\
Tokamak & DreamerV3 & 2 & $-40673.173$ & 100.000 & $-41610.359$ & 100.000 & 2,560/2,560\\
Tokamak & TD-MPC2 & 20 & $-31115.635$ & 100.000 & $-32928.276$ & 100.000 & 2,560/2,560\\
\bottomrule\end{tabular*}\par\smallskip Each configuration used 100,000 steps per seed, seeds 101--110. Four retrainings used RTX 4090. For landing TD-MPC2 we rescored corrected weights trained on NVIDIA H100 80GB. All five evaluations ran on RTX 4090. Both landing methods failed every flight.\end{minipage}\par\medskip
 All five controllers still exceeded their limits. Table S29 holds the settings fixed and excludes eight separate searches. Tables S19--S22 report the original costs. Of 21 tokamak records, 16 have comparable cost breakdowns, ten lack some step counts and five require separate accounting after correction. We left missing costs unestimated.\par

The charging event count fell from 8,367 to 7,315. Resampling seeds and cases jointly across versions gave a change of $-10.273$ percentage points $[-36.690,14.063]$. The five paired return intervals all include zero. The landing TD-MPC2 comparison reuses two groups of five archived seeds.\par
 Table 5X reports two archived PPO variants with ten rows per task and no plant training. Four optics and landing arrays matched summaries by seed order but lack embedded case and policy identifiers. The two rows remain outside the ranking.\par

\clearpage\subsection*{Which constraints can be enforced by limiting the command?}
\lead{Rocket landing and mirror stroke.} Replaying landing seeds 201--210 gave 849 events and 13 failures in 10,240 flights. In optics, the mirror controller uses the last command $c$ to project $u$ so that $|0.99c+0.2u|\leq0.998$. Ten RTX 4090 PPO runs used 754,974,720 plant steps each (7,549,747,200 total). All 579 events in 5,120 episodes involved sensor range and none involved stroke. Relative to a fresh MPC replay, $\Delta R=-4199.268$ $[-5094.603,-3285.396]$ and $\Delta V=+11.309$ $[3.808,20.977]$ pp (10,000 crossed draws, PCG64 27122028). Plating, envelope limits and coil current depend on future state, leaving no strict equivalent in charging, balloon flight or plasma control.\par

\lead{Coil current in the lower single-null configuration.} We tested recurrent PPO on LQG without retuning for this plasma geometry (RTX 4090, seeds 101--110, 99,840 steps per seed). The policy was frozen before evaluation. Its return was $-418.983$ $[-429.815,-408.656]$. All 2,560 discharges exceeded the coil current limit, although none lost plasma. Tables S15 and S16 compare Astra with this policy on the same 256 cases.\par
\lead{Counting frames when optical control runs at two rates.} Each update used 4,096 environments. PPO held its correction for three frames while the rule and projection ran every frame. The last decision in a 1,000-frame episode had a single valid frame. We used 117 updates of 256 decisions and 123 of 257, truncating the final hold after two frames. Each environment contributed exactly 184,320 valid frames. The ten final policies exceeded the pooled allowance of 90 events even though three seeds passed separately.
\subsection*{Return and decision time of a compact tokamak controller}
For plasma control we trained a recurrent policy with 32 hidden units and a two-tick hold. After 99,840 steps it gained 0.73 $[-0.37,1.57]$ over refitted LQG on 256 new discharges. At 999,424 steps the difference was $-3.19$. This experiment changes network width and training exposure. The linear student in Fig.~8 instead fits a teacher on demonstrations and applies a fixed gain.

On H200 the compact policy took 92.32\,$\mu$s per decision averaged over a compiled loop, including observation processing. A synchronised host call took 813\,$\mu$s. The compiled average cannot bound the slowest call. Figure~8 gives the corresponding distributional test for the separate linear student on RTX 4090.

\lead{GPU and host timing.} For Fig.~8 we cycled 210 development readings with batch size one and seed 101. We recorded consecutive GPU intervals after warm-up, with each timestamp dependent on the updated state and action. Host timing included dispatch, action retrieval and state synchronisation. Both paths excluded compilation, simulation and physical I/O. Instrumentation added approximately 3.5--5.8\,$\mu$s per step in separate scan averages. The teacher miss rate applies to instrumented execution.

\subsection*{How eligibility and computational costs were determined}
The new evaluations reuse the original test cases. The planner pairs, corrected training runs, additional controllers and auxiliary studies are post hoc. Event counts include early termination and failures. For each task, Table 5 screens the defined entries in A--G by event count and ranks those meeting the limit by unrounded return.

The historical constant-learning-rate landing study has ten seed summaries but only one recovered episode file (seed 209). We keep its cost proxy separate. For the 19 lower bounds in Tables S19--S22, inherited base and filter costs enter once. The charging Dreamer record lacks eight run lengths.
\lead{Timing comparisons.} For 29 task--policy pairs, we evaluated 222 delay settings and 83 expiry settings. The 228 paired contrasts and 12 interactions reuse these episodes.
\lead{Computational cost.} GPU time depends on hardware, parallelism and interruptions. The optical and landing tests used RTX 4090 GPUs. For PETS we used RTX 4090, L40S and H100 GPUs. We compare training budgets in simulated steps and report decision times separately.
\clearpage\subsection*{When does state estimation improve balloon control?}

\par\medskip\noindent\begin{minipage}{\linewidth}\engdisplay
\ct{\textbf{Return gained from state estimation in balloon flight.} Each gain is the return with full estimates minus the return with the listed input. The interaction is the gain for direct SAC minus the gain for SAC correcting the rule.}
\linespread{1}\fontsize{8.45}{10.2}\selectfont\setlength{\tabcolsep}{2pt}\renewcommand{\arraystretch}{1.16}
\noindent\begin{tabular*}{\linewidth}{@{\extracolsep{\fill}}lrrr@{}}\toprule
Control input & Direct SAC & Residual SAC & Interaction [95\% interval]\\\midrule
Mismatched estimate & $+5.823$ & $-0.009$ & $+5.832\ [4.855,6.855]$\\
Sensors only & $+1.902$ & $-0.082$ & $+1.984\ [1.289,2.713]$\\
Sensors, separately tuned & $+2.061$ & $+0.005$ & $+2.056\ [1.354,2.781]$\\
\bottomrule\end{tabular*}\par\smallskip L40S, seeds 101--110, 512 development cases. We resampled seeds separately by arm and cases jointly for 10,000 draws (PCG64 2712202604, separately tuned 2712202607). Mismatch also changes the wind estimate.\end{minipage}\par\medskip
 The full and mismatched estimates change both the assimilated wind field and vehicle state. The sensor control retains measured wind, which the rule already uses. In the shared configuration, the eight input arms of the two SAC designs each had zero events in 5,120 episodes.\par
 All four input conditions were available for 14 of 39 earlier comparisons (11 reproduced and three recovered from records). Six balloon, six landing and thirteen tokamak comparisons lack a complete set. The development result concerns balloon SAC. Table S33 tests the interaction on held-out cases.\par

\subsection*{Can a larger penalty keep a learned policy within limits?}
\par\medskip\noindent\begin{minipage}{\linewidth}\engdisplay
\ct{\textbf{Training a policy by backpropagation through a learned model (SuperMimic-style training).} We tested nine event penalties per task and ten seeds (101--110) per penalty, with 100,000 steps per seed on RTX 4090.}
\linespread{1}\fontsize{8.45}{10.2}\selectfont\setlength{\tabcolsep}{2pt}\renewcommand{\arraystretch}{1.16}
\noindent\begin{tabular*}{\linewidth}{@{\extracolsep{\fill}}llrrrl@{}}\toprule
Task & Version & Price & Return [95\% interval] & Events/episodes & Pass\\\midrule
Balloon & Default & 1$\times$ & $15.846\ [14.950,16.701]$ & 0/10,240 & Yes\\
Balloon & Constrained & 16$\times$ & $16.056\ [15.007,17.111]$ & 0/10,240 & Yes\\
Landing & Default & 1$\times$ & $-38.475\ [-41.369,-36.133]$ & 10,240/10,240 & No\\
Landing & Constrained & \multicolumn{4}{c}{No feasible development setting}\\
Optics & Default & 1$\times$ & $-12092.531\ [-14887.720,-9431.769]$ & 4,852/5,120 & No\\
Optics & Constrained & \multicolumn{4}{c}{No feasible development setting}\\
Tokamak & Default & 1$\times$ & $-39980.972\ [-40092.686,-39880.150]$ & 2,560/2,560 & No\\
Tokamak & Constrained & \multicolumn{4}{c}{No feasible development setting}\\
\bottomrule\end{tabular*}\par\smallskip All 36 settings (360 seed runs) were evaluated after selection on 512 development cases. Only balloon flight yielded a feasible constrained version. Its gain over default was $+0.210\ [-0.554,1.056]$. When no penalty met the development limit, we did not select one on test results.\end{minipage}\par\medskip
 The model fitted to sensor data predicted rewards, events and termination. We differentiated through 32 imagined steps and tested penalties of 1, 2, 3, 4, 8, 16, 32, 64 and 256 times the unit event price. The training budget totalled 36 million steps. Development and evaluation covered 184,320 and 253,440 episodes. Every default landing failed and the default tokamak policy lost plasma in every discharge.\par
\clearpage\subsection*{Calibration in fast charging and state estimation in feedback control}
Tables S32--S34 report pointwise 95\% intervals from 10,000 crossed bootstrap draws. We resampled seeds and cases with replacement and used the same draws for both outcomes. Controller settings were fixed before reusing the original test cases.
The charging comparison in Section S13 used 996 calibration steps. We paired by archive order because the arrays lack cross-arm case identifiers. Calibration avoided 427 events and introduced 42. Settings were selected on the calibrated arm. Both arms ignored the initial resting voltage. This exploratory contrast differs from the development test in Table S9.\par
\input{data/table5_check/r41/S32}
\lead{Why does the effect of calibration on violations change sign?} Section S13 uses the same setting in both arms, chosen with calibration. Here each arm selects its highest return among 36 settings with at most 18 events in 512 development cases. The calibrated and uncalibrated arms chose settings 25 and 32, respectively. Calibration takes 996 extra steps. The fine grid originated in the calibrated search, which may favour that arm. The new contrast includes both calibration and the change of settings. With the calibrated setting, the voltage update improved return but its event interval included zero.
\input{data/table5_check/r41/S33}
\lead{Does the base rule change the value of a state estimate?} Full estimates helped direct SAC more on the balloon for both sensor and mismatched controls. In the tokamak only the comparison with mismatched estimates gave a clearly positive full-estimate interaction. All four landing return intervals include zero. Balloon replay uses the assimilated-wind settings. The rule and its inputs differ across tasks. These within-task tests do not establish a universal benefit.

\clearpage\subsection*{Does clearing a held action change the performance of PETS?}
\input{data/table5_check/r41/S34}
\lead{What changed at reset?} If an episode ended during an action hold, the simulator waited for the next decision before starting the new episode. Tests covered six interruptions and checked the first action and planner state against a fresh start. A negative control retained the stale action. We trained 30 new policies and reloaded frozen weights for separate blind scoring. The three return intervals and the charging event interval include zero. The analysis includes the last tokamak evaluation. No balloon run was conducted.

\lead{Verification of trained policies.} Fourteen runs reported an error during file verification after training. We checked the saved weights, training logs and termination records, then verified the weights again during independent evaluation. All original seeds were retained.

%% file: data/table5_check/r41/S32.tex
\par\medskip\noindent\begin{minipage}{\linewidth}\engdisplay
\ct{\textbf{Effects of calibration and initial voltage on fast charging.} We tuned each controller separately. $V_0$ uses the initial zero-current voltage without retuning. The limit is 360 violations in 10,240 charges.}
\linespread{1}\fontsize{8.7}{10.5}\selectfont\setlength{\tabcolsep}{2pt}\renewcommand{\arraystretch}{1.18}
\begin{tabular*}{\linewidth}{@{\extracolsep{\fill}}llrrrl@{}}\toprule
Calibration & $V_0$ & $R$ & $V$ (\%) & Events/episodes & Gate\\\midrule
Yes & off & $-19.747$ & 5.703 & 584/10,240 & Fail\\
No & off & $-20.345$ & 3.008 & 308/10,240 & Pass\\
Yes & on & $-19.706$ & 5.938 & 608/10,240 & Fail\\
No & on & $-20.339$ & 3.711 & 380/10,240 & Fail\\
\midrule\multicolumn{2}{@{}l}{Contrast} & \multicolumn{2}{c}{$\Delta R$ [95\% interval]} & \multicolumn{2}{r@{}}{$\Delta V$ (pp) [95\% interval]}\\
\multicolumn{2}{@{}l}{Cal. $-$ no cal., $V_0$ off} & \multicolumn{2}{r}{$+0.598\ [0.563,0.626]$} & \multicolumn{2}{r}{$+2.695\ [1.367,4.170]$}\\
\multicolumn{2}{@{}l}{Cal. $-$ no cal., $V_0$ on} & \multicolumn{2}{r}{$+0.633\ [0.601,0.660]$} & \multicolumn{2}{r}{$+2.227\ [1.025,3.545]$}\\
\multicolumn{2}{@{}l}{$V_0$ on $-$ off, cal.} & \multicolumn{2}{r}{$+0.041\ [0.019,0.065]$} & \multicolumn{2}{r}{$+0.234\ [-0.762,1.143]$}\\
\multicolumn{2}{@{}l}{$V_0$ on $-$ off, no cal.} & \multicolumn{2}{r}{$+0.006\ [-0.002,0.014]$} & \multicolumn{2}{r}{$+0.703\ [0.020,1.377]$}\\
\multicolumn{2}{@{}l}{$V_0$ effect, cal. $-$ no cal.} & \multicolumn{2}{r}{$+0.035\ [0.013,0.060]$} & \multicolumn{2}{r}{$-0.469\ [-1.572,0.576]$}\\
\bottomrule\end{tabular*}\par\smallskip Paired seeds 101--110 and 1,024 cells. PCG64(27122029). The last row subtracts the uncalibrated voltage effect from the calibrated effect. Only the uncalibrated controller with the update disabled meets the limit.\end{minipage}\par\medskip

%% file: data/table5_check/r41/S33.tex
\par\medskip\noindent\begin{minipage}{\linewidth}\engdisplay
\ct{\textbf{Does state estimation help direct and residual SAC equally?} For each input contrast we subtract the change for SAC correcting the rule from the change for direct SAC. These are held-out cases. Table S30 reports the balloon development test.}
\linespread{1}\fontsize{8.7}{10.5}\selectfont\setlength{\tabcolsep}{2pt}\renewcommand{\arraystretch}{1.18}
\begin{tabular*}{\linewidth}{@{\extracolsep{\fill}}llrr@{}}\toprule
Task & Input contrast & $\Delta\Delta R$ [95\% interval] & $\Delta\Delta V$ (pp) [95\% interval]\\\midrule
Balloon & full $-$ sensors & $+1.353\ [0.887,1.826]$ & $0\ [0,0]$\\
Balloon & full $-$ mismatched & $+5.834\ [5.127,6.557]$ & $-0.010\ [-0.059,0.000]$\\
Balloon & mismatched $-$ sensors & $-4.480\ [-5.186,-3.793]$ & $+0.010\ [0.000,0.059]$\\
Landing & full $-$ sensors & $-0.456\ [-2.139,1.242]$ & $-0.049\ [-0.596,0.498]$\\
Landing & full $-$ mismatched & $-0.324\ [-1.758,0.966]$ & $-0.166\ [-0.674,0.332]$\\
Landing & mismatched $-$ sensors & $-0.132\ [-1.605,1.461]$ & $+0.117\ [-0.459,0.684]$\\
Landing & partial $-$ sensors & $-0.676\ [-2.462,1.166]$ & $+0.020\ [-0.537,0.566]$\\
Tokamak & full $-$ sensors & $+437.759\ [-2664.662,3106.255]$ & $-10.586\ [-38.125,17.305]$\\
Tokamak & full $-$ mismatched & $+7289.115\ [5111.986,9540.756]$ & $-13.555\ [-36.954,5.195]$\\
Tokamak & mismatched $-$ sensors & $-6851.356\ [-9450.532,-4722.425]$ & $+2.969\ [-10.938,25.000]$\\
Tokamak & partial $-$ sensors & $+40.339\ [-3036.312,2745.882]$ & $-9.805\ [-38.477,18.867]$\\
\bottomrule\end{tabular*}\par\smallskip PCG64(27122030) restarts per task. Draw ten seeds independently for each arm and share case draws across arms (1,024 balloon, 1,024 landing, 256 tokamak). Mismatched inputs use estimates from a different twin at the same time step. Balloon has no partial arm.\end{minipage}\par\medskip

%% file: data/table5_check/r41/S34.tex
\par\medskip\noindent\begin{minipage}{\linewidth}\engdisplay
\ct{\textbf{PETS with and without an action carried over from the preceding episode.} Differences subtract the original scores from the retrained scores on matched seeds and cases. All three retrained policies exceed the event limits.}
\linespread{1}\fontsize{8.7}{10.5}\selectfont\setlength{\tabcolsep}{2pt}\renewcommand{\arraystretch}{1.18}
\begin{tabular*}{\linewidth}{@{\extracolsep{\fill}}lrrrrr@{}}\toprule
Task & $R$ & $V$ (\%) & Events/episodes & $\Delta R$ [95\% interval] & $\Delta V$ (pp) [95\% interval]\\\midrule
Charging & $-25.617$ & 74.102 & 7,588/10,240 & $+4.561\ [-1.199,12.064]$ & $-7.324\ [-34.708,17.813]$\\
Landing & $-34.952$ & 100.000 & 10,240/10,240 & $+0.599\ [-0.535,1.684]$ & $0\ [0,0]$\\
Tokamak & $-39953.766$ & 100.000 & 2,560/2,560 & $+27.990\ [-177.957,232.346]$ & $0\ [0,0]$\\
\bottomrule\end{tabular*}\par\smallskip PCG64(27122031) runs continuously in row order. Legacy files lack case identifiers, so pairing assumes the archived order. Each task uses seeds 101--110 and at most 100,000 plant steps per seed. The separate development evaluation is excluded.\end{minipage}\par\medskip